\documentclass{article}

\usepackage{iclr2027_conference,times}
\usepackage{titletoc}
\usepackage[utf8]{inputenc} 
\usepackage[T1]{fontenc}    
\usepackage{hyperref}       
\usepackage{url}            
\usepackage{booktabs}       
\usepackage{amsfonts}       
\usepackage{nicefrac}       
\usepackage{amsmath}
\usepackage{mwe} 
\usepackage{subcaption} 
\usepackage{enumitem}
\usepackage{multirow}
\usepackage{pifont}
\usepackage{array}
\usepackage{pgf}
\usepackage{tikz}
\usepackage[table]{xcolor}
\usepackage{nicematrix}
\usepackage{wrapfig}

\title{Close encounters: \\decentralized multi-agent policy learning for contact-rich embodied interaction}

\author{Robin Courant$^{1}$
\quad
Vicky Kalogeiton$^{1}$
\quad
Iasonas Kokkinos$^{2}$\\
$^1$LIX, École Polytechnique, CNRS, IPP \quad
$^2$Imperial College London}

\newcommand{\cmark}{\ding{51}}%

\newcommand{\handToHead}{hand-to-head}
\newcommand{\handToBack}{hand-to-back}
\newcommand{\hugTwoLow}{2-contact low}
\newcommand{\hugTwoMid}{2-contact mid}
\newcommand{\hugTwoUp}{2-contact up}
\newcommand{\hugTwoCross}{2-contact cross}
\newcommand{\hugFourLM}{4-contact low}
\newcommand{\hugFourUM}{4-contact up}
\newcommand{\hugFourCross}{4-contact cross}

\newcommand{\state}{\mathbf{s}}
\newcommand{\action}{\mathbf{z}}
\newcommand{\obs}{\mathbf{o}}
\newcommand{\pobs}{\mathbf{\tilde{o}}}

\newcommand{\reffig}[1]{Fig.~\ref{#1}}
\newcommand{\refeq}[1]{Eq.~\ref{#1}}
\newcommand{\reftab}[1]{Tab.~\ref{#1}}
\newcommand{\refsec}[1]{Sec.~\ref{#1}}
\newcommand{\reals}{\mathbb{R}}
\newcommand{\mesh}{S}
\newcommand{\meshcontext}{\mathbf{S}}

\definecolor{plannergrey}{gray}{0.45}
\definecolor{olive}{RGB}{128,128,0}
\definecolor{magenta}{RGB}{255,0,255}
\definecolor{red}{RGB}{255,0,0}
\definecolor{purple}{RGB}{150,0,255}

\usepackage{enumitem}
\setlist[enumerate]{leftmargin=*}

\iclrfinalcopy 
\begin{document}
\maketitle

\begin{abstract}
Contact-rich interaction is central to physical assistance and close cooperation, yet poses a challenging coordination problem: agents must make intentional contact, avoid interpenetration, and continually adapt to one another while using only partial, egocentric observations. 
We formulate this problem as a decentralized  multi-agent control task involving two virtual human agents. Each agent has access to partial egocentric observations and fine-grained contact goals specified by body-surface marker pairs. Collaboration emerges through online multi-agent reinforcement learning (MARL) of a single policy that serves both agents across all tasks. 
We learn this coordination without captured two-person interaction data by introducing a shared latent action space for planning and control. Both agents operate in this space, which is learned from single-human motion data.
The same representation enables us to
generate synthetic interaction demonstrations through centralized trajectory optimization in the joint latent action space of the two agents, and use these demonstrations to bootstrap online RL.
Across nine tasks with variation in body shape and initial pose, this combination increases success over online RL  from 40\% to 82\% on two-contact tasks and from 20\% to 69\% on four-contact tasks.
\end{abstract}

\begin{figure}[h]
\centering
\includegraphics[width=\linewidth]{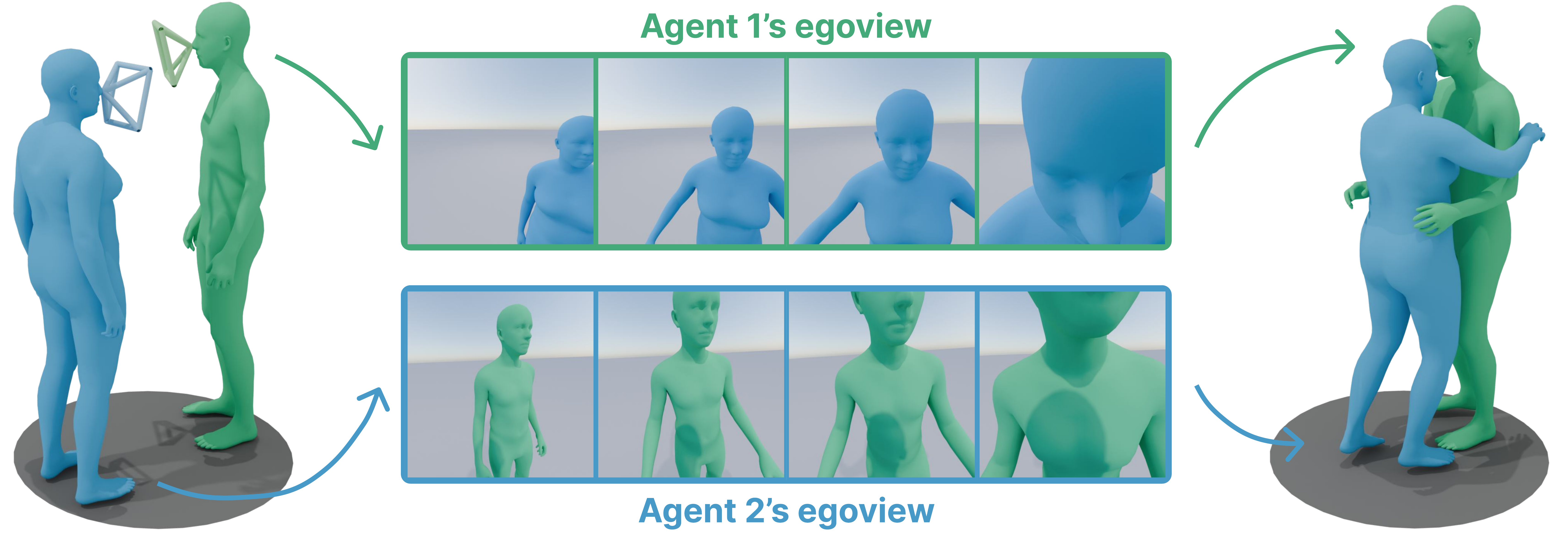}
\caption{
\textbf{Problem overview.} We study contact-rich  interactions between agents with different embodiments. We learn perception–action policies where each agent acts based on egocentric  observations and adapts online to its partner in order to achieve shared contact goals.
}
\label{fig:teaser}
\end{figure}

\section{Introduction}
Contact-rich interaction poses a challenging coordination problem for embodied agents. 
Establishing contact without penetration requires each agent to adjust its movement to a partner whose actions also depend on the ongoing interaction. Multiple simultaneous contact goals, differences in body shape, and partial observations of the partner compound these challenges. Assistive care illustrates this challenge: a carer must continuously monitor and react to a patient's motion in real time, using only partial egocentric perception while making intentional and penetration-free contact.

Existing approaches to HHI modeling are not well-suited to the embodied interaction setting.
Generative approaches can synthesize coordinated motion for multiple participants~\citep{sui2025surveyinteractionmotion}, however, jointly generating both trajectories does not by itself provide a closed-loop controller that acts on one participant from partial observations of the others. At the same time, learning interaction policies directly from demonstration data is severely constrained by data availability.
Datasets involving close bodily contact are scarce~\citep{harmony4d,hi4d}, difficult to scale~\citep{fieraru2020chi3d,interx,saadatnejad2025hhiassist}, and typically provide skeleton-level rather than mesh-level supervision despite the importance of surface contact and penetration. More fundamentally, a general interaction policy must handle variations in body shape, initial pose, and coordination strategy. As we show experimentally, behavior cloning fails even when trained with multiple synthetic demonstrations, as closed-loop execution suffers from covariate shift and compounding errors~\citep{ross2011reduction}.

In our work, we formulate contact-rich embodied interaction  as a cooperative decentralized multi-agent control problem. We develop a single contact-conditioned policy shared across both agents and all interaction tasks, with each agent acting from partial egocentric marker observations and its specified contact pairs.
We learn this policy with online Multi-Agent Reinforcement Learning, and use shared rewards to encourage the specified contacts while penalizing interpenetration, and per-agent rewards to encourage plausible motion.

We study the control and coordination challenges of real-world embodied interaction through the proxy of kinematic simulation of virtual human interaction \refsec{sub:mesh}. This provides a practical and scalable setting for training and evaluating closed-loop interaction policies without the safety and data-collection barriers of real embodied interaction. Closed-loop evaluation is essential because small errors at individual time steps can compound as the interaction unfolds. Virtual humans also enable controlled variation in body shape and initial pose, while vertex-level contact goals provide fine-grained task specifications for diverse body-contact interactions. Despite its abstraction from real-world dynamics, this setting preserves the core algorithmic structure of embodied interactions such as human-robot assistance: decentralized coordination, body-surface contact, partial observability, and mesh-level collision avoidance. 

To learn this policy without captured two-person interaction data, in \refsec{sub:interaction} we use a latent action space learned from single-human motion. A causal VAE decoder supports both online policy execution by individual agents and centralized optimization of two-agent trajectories, allowing us to generate demonstrations directly in the policy's action space through trajectory optimization. Behavior cloning of these demonstrations initializes both the actor and critic, providing structured interaction behavior before online MARL exposes the policy to errors and states encountered during closed-loop execution.

Across nine tasks, demonstration-based initialization substantially
improves online learning: success increases from 40\% to 82\% on
two-contact tasks and from 20\% to 69\% on four-contact tasks compared with PPO from scratch. We further analyze training configuration, visibility, and variation in body shape and initial pose (\refsec{sec:experiments}).
Together, these results demonstrate that a shared motion latent space can bridge centralized planning and decentralized control, enabling
agents to learn coordinated body-surface contact from partial
observations without captured two-person interaction demonstrations.
\footnote{Videos are available on the 
\href{https://www.lix.polytechnique.fr/vista/projects/2026_closeencounters_courant/}{paper webpage}.
All training and evaluation code, synthetic demonstrations, and
checkpoints will be made publicly available.}

\section{Related work}
\textbf{Human-human interaction datasets} support data-driven modeling of two-person motion~\citep{fieraru2020chi3d,interx,harmony4d,hi4d,liang2024intergen}. Close-contact datasets with mesh-level geometry remain comparatively small: Hi4D contains 20 subject pairs and 100 sequences~\citep{hi4d}, while Harmony4D contains 24 subjects and 208 video sequences~\citep{harmony4d}. Chi3D~\citep{fieraru2020chi3d} and Inter-X~\citep{interx} provide motion-capture trajectories, and HHI Assist~\citep{saadatnejad2025hhiassist} focuses on physical assistance. These resources provide valuable interaction examples, but limited coverage of the body shapes, poses, and surface-contact goals considered here. We instead combine single-human motion data with synthetic interaction demonstrations.

\textbf{Human-human interaction synthesis} is well studied~\citep{sui2025surveyinteractionmotion}. Actor--reactor methods generate one person's motion conditioned on a partner~\citep{men2022gan,xu2024regennet,ghosh2024remos,chopin2023interaction,ye2026remogen}. Other methods jointly generate interactions from class or text conditions~\citep{goel2022mixmatch,tanaka2023role,xu2023actformer,maheshwari2022mugl,interx,liang2024intergen,shafir2024priormdm,fan2024freemotion,lei2026physigen,manjotho2026coshmdm}. Autoregressive approaches support temporally extended generation~\citep{javed2025intermask,interact2ar,jiang2025arflow,diffusionforcing,li2024duolando,ghosh2025duetgen}. Two methods are particularly relevant. InterControl~\citep{wang2024intercontrol} uses single-human motion data and joint-distance constraints to synthesize interaction sequences, but its coupled sequence generation does not directly implement control from each agent's partial observations. Ready-to-React~\citep{cen2025ready} already supports online per-agent reactions with a shared policy, but learns from paired interaction motions and conditions on motion histories of both, fully-observed agents. Adapting either to our benchmark would require changes to its observation and goal interface, including body-surface contact specifications. We focus on learning these goal-conditioned behaviors from synthetic demonstrations and online interaction.

\textbf{Contact-rich multi-character simulation} includes trajectory optimization~\citep{Liu06,mordatch2012contactinvariant} and multi-agent RL for coordinated humanoid behavior~\citep{Bansal2017,Won2021ControlStrategies,haarnoja2024learning}. Recent work studies humanoid interaction, retargeting, and reusable skills~\citep{zhang2023simulation,liu2025ittakestwo,chen2026rhythm,ase,huang2025modskill}. \citet{zhang2023simulation} reproduce a reference interaction with simulated characters and retarget it to other bodies, which needs a two-person reference per interaction; we use none and only specify which surface points should touch. AssistMimic~\citep{shibata2026learning} learns interacting policies to track assistive motion demonstrations in a physics simulator. Its reference-tracking objective  and dynamics differ from our kinematic, contact-goal benchmark, so its reported results are not directly comparable. Our experiments instead compare learning strategies under a common environment, observation model, and action space.

\textbf{Egocentric control and imitation learning.} EgoGen~\citep{li2024egogen} and CLOPS~\citep{diomataris2025clops} explore perception-based control for individual virtual humans. We consider two agents whose actions jointly determine the contact geometry and future observations. Diffusion Policy~\citep{chi2023diffusionpolicy} offers expressive, multimodal imitation policies and is a relevant direction for adapting our demonstration learner. It is not an existing solution to this benchmark: a comparison would require training a contact-conditioned, decentralized variant on the same demonstrations. Our present comparisons isolate demonstration-based training and online refinement within a common policy.

\section{Method}
\label{sec:method}
\begin{figure}[t]
\centering
\includegraphics[width=\textwidth]{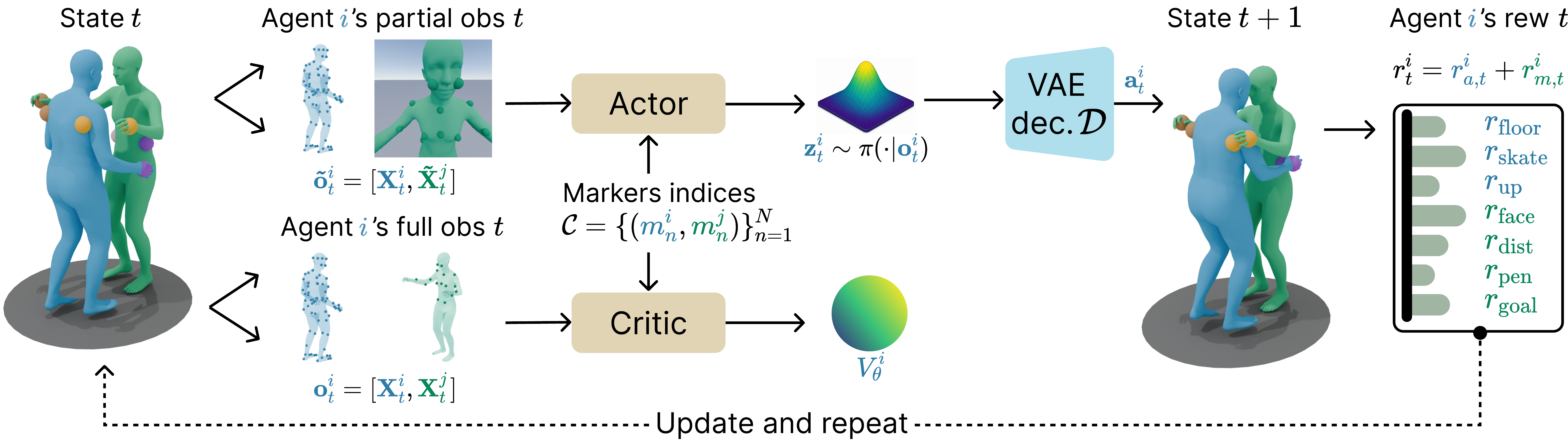}
\caption{\textbf{Decentralized execution with centralized training.} Both agents share the same contact-conditioned actor network, predicting latent actions from partial egocentric marker observations. A causal motion decoder updates each body. During training, a privileged critic and shared contact rewards support cooperative policy learning.}
\label{fig:main}
\end{figure}

\textbf{Problem formulation.}
We consider two agents that must establish specified body-surface contacts while avoiding interpenetration. Each controls its own body and acts from a partial observation of its partner, making the task a cooperative multi-agent control problem. In \reffig{fig:main}, agent $i\in\{1,2\}$ observes $\pobs_t^i=f^i(\state_t)$ and samples $\action_t^i\sim\pi_\theta(\cdot\mid\pobs_t^i,\mathcal{C}^i)$, where $\mathcal{C}^i$ specifies the desired contact pairs from its perspective. The joint action $\action_t=[\action_t^1,\action_t^2]$ advances the environment to $\state_{t+1}$.

During training the agents receive a shared centralized reward $r^c(\state_{t+1},\action^1_t,\action^2_t)$  for their interaction quality, alongside with individual rewards $r^i(\state_{t+1},\action_t^i), ~ i \in \{1,2\}$ for their motion quality.
The objective of policy learning is to maximize the cumulative expected reward of the two agents:
\begin{equation}
(\pi_1^*,\pi_2^*)
=
\arg\max_{\pi_1,\pi_2}\;
\mathbb{E}\!\left[
\sum_{t=1}^{T} \gamma^{t-1}(r_t^c + r_t^1 + r_t^2)
\right] .\label{eq:objective}
\end{equation}

We follow MAPPO~\citep{MAPPO}, sharing the policy parameters across agents $\pi_1=\pi_2=\pi_\theta$, while maintaining decentralized execution.
The episode's contact specification $\mathcal{C}$ contains marker identities on the agent's own body and its partner's body. Different observations and contact goals allow this shared network to produce complementary behaviors, including asymmetric interactions.
We use Proximal Policy Optimization (PPO)~\citep{schulman2017ppo} for online policy learning, with the objective:
$
	\mathcal{L}_{\text{PPO}}  = \mathcal{L}_{\text{CLIP}} + c_1 \mathcal{L}_{\text{VF}} + c_2 S_{\pi},
$
where $\mathcal{L}_{\text{CLIP}}$ is the policy surrogate loss, $\mathcal{L}_{\text{VF}}$ the value function loss, and $S_{\pi}$ the entropy bonus. 
The actor and critic use separate observation encoders. During training, following~\citep{pinto2018asymmetric}, the critic receives a privileged full observation $\obs_t^i$, including the partner's full body markers, while the actor receives partial egocentric observations $\pobs_t^i$. Only the actor is used at execution time.

We next describe the mesh-based interaction environment and rewards (\refsec{sub:mesh}), the causal motion action space (\refsec{sub:interaction}), and demonstration-based initialization (\refsec{sub:synthetic}).

\subsection{Mesh-based interaction environment}
\label{sub:mesh}

\textbf{Mesh-based environment.}
We describe every agent by their body mesh, which allows us to define fine-grained vertex-to-vertex scenarios and helps us measure and eventually avoid agent collisions and penetrations. For this, we use the  SMPL model~\citep{loper2015smpl} which uses
body shape $\boldsymbol{\beta}$, articulated pose $\boldsymbol{\theta}$,  and global translation $\mathbf{T}$ parameters to synthesize a high-resolution mesh $\mesh =  \mathrm{SMPL}(\boldsymbol{\beta}, \boldsymbol{\theta}, \mathbf{T}) \in \reals^{6890\times 3}$.
We randomly sample each agent's body shape $\boldsymbol{\beta}$, root orientation $\boldsymbol{\theta}_{\text{root}}$, and arm angles $\boldsymbol{\theta}_{\text{arms}}$ in order to model realistic conditions and train robust policies.
We  express agent interaction through the relationship  of their meshes $\mesh^1, \mesh^2$, while adding a temporal context of $F$ frames that provides kinematic information per-agent: $\meshcontext^i_t  = \left[\mesh^i_{t-F+1}, \ldots, \mesh^i_t \right]$.
The fully-observed environment state:
$
	\state_t = 	\{\meshcontext^1_t,\meshcontext^2_t\},
$
is used internally for simulation, reward computation, and planning, but is not directly accessible to the agents.
In order to obtain a compact input to the policy network, we first reduce the high-resolution mesh $\mesh$ to a sparse semantic marker set by applying a fixed marker-selection operator:
$\mathbf{m} = \Pi_{\mathcal{M}}(\mesh)	\in \reals^{M \times 3}$, using the $M=69$ markers used in ~\citep{zhang2021ssm2}.
As shown in \reffig{fig:main}, the policy input consists of two components: the agent's own body markers $\mathbf{X}^i$ (blue) and the partner's markers, expressed in the agent's local coordinate frame, $\mathbf{\tilde{X}}^j$ (green). 
The actor has only access to egocentric partial observations through the visible partner markers $\pobs^i = f^i(\state)$. 
The critic, only used at training time, has access to privileged information consisting of the partner's full marker set $\obs^i$.

\textbf{Marker visibility.} We attach a virtual pinhole camera to the head of agent $i$, aligned with its gaze direction and with a $90^\circ$ field of view.
A partner marker $m_k^j$ is considered visible if (i) it lies in front of the camera, within its viewing frustum, and (ii) it faces the camera.
Specifically for (ii), if $\mathbf{p}_k$ is the marker position in camera coordinates and $\mathbf{n}_k$ is the surface normal at the marker, we require $\mathbf{n}_k^\top \mathbf{p}_k < 0$, which ensures that the surface normal points toward the camera.

\textbf{Interaction scenario and rewards.}
An interaction task is defined by a set of target marker pairs $\mathcal{C}=\{(m_n^1,m_n^2)\}_{n=1}^{N}$, where $N=1$ denotes simple contact and larger $N$ corresponds to multi-contact interactions such as embraces. An episode is successful if all target contacts are simultaneously satisfied (within a distance threshold \(\tau\)) and no penetration occurs (within a tolerance \(\delta\)) throughout the episode. Episodes terminate if the task is not completed within the maximum number of timesteps.
We decompose the training reward into common interaction $r^c_t$ and per-agent motion $r^i_t$ rewards:
\begin{equation}
R^i_t
=
\underbrace{
\lambda_{\mathrm{goal}} r_{\mathrm{goal},t}
+ \lambda_{\mathrm{pen}} r_{\mathrm{pen},t}
+ \lambda_{\mathrm{dist}} r_{\mathrm{dist},t}
+ \lambda_{\mathrm{face}} r^i_{\mathrm{face},t}
}_{r^c_t}
+
\underbrace{
\lambda_{\mathrm{floor}} r^i_{\mathrm{floor},t}
+ \lambda_{\mathrm{skate}} r^i_{\mathrm{skate},t}
+ \lambda_{\mathrm{up}} r^i_{\mathrm{up},t}
}_{r^i_t} .
\label{eq:rewards}
\end{equation}
The interaction reward $r^c_t$ in~\refeq{eq:rewards} captures the task-specific structure of our setting, depending on the joint state and actions of both agents, $r^c_t=r^c(\state_{t+1},\action_t^1,\action_t^2)$.
The completion reward $r_{\mathrm{goal}}$ is a sparse reward delivered upon episode success, while $r_{\mathrm{dist}}$ is a dense reward, measuring the rate of decrease of  distance  between target marker pairs at every step. $r_{\mathrm{face}}$ encourages agents to face each other.
The interpenetration reward $r_{\mathrm{pen}}$ promotes mesh-level collision avoidance, based on the signed distance \(\phi^{j}\) of agent $i$ to the partner body: 
$r_{\mathrm{pen}}
=
-\sum_{i \neq j \in \{1,2\}} \sum_{k=1}^{M}
\mathrm{softplus}\!\left(\alpha \big(\delta - \phi^i(m_k^j)\big)\right),
$
where  \(m_k^j\) is a marker of agent \(j\), \(\delta\) is the penetration tolerance margin, and \(\alpha\) sets the sharpness. This gives a differentiable penetration loss that later enables gradient-based trajectory optimization.

The per-agent $r^i_t$ rewards in~\refeq{eq:rewards} depend only on agent's state and action $r^c_t=r^c(\state_{t+1},\action_t^i)$, and are generic terms to regularize and encourage physically plausible motion where $r_{\text{floor}}$ penalizes floor penetration and floating to enforce physical grounding, $r_{\text{skate}}$ discourages foot sliding, and $r_{\text{up}}$ encourages the agent to stand upright.
We provide thorough descriptions of the reward terms in the supplementary material.

\subsection{A Shared Latent Space for Control and Demonstration Generation}
\label{sub:interaction}

\textbf{Action space design}
We design the action space of our policies to reflect prior knowledge about human motion available in single-human motion capture datasets.
This  encourages plausible local motions and acts as a good preconditioner for policy learning and trajectory optimization.
For this, we train a 1D convolutional VAE~\citep{jiang2023motiongpt,zhang2023t2mgpt} on the HumanML3D dataset~\citep{guo2022humanml3d}. This provides us with a single-human motion decoder $\mathcal{D}$ that maps latents to realistic SMPL parameters.

Instead of predicting SMPL parameters directly, and following EgoGen~\citep{li2024egogen}, ASE~\citep{ase}, and PULSE~\citep{luo2024universal}, the policy acts in the VAE latent space: at each time step, agent~$i$ samples $\mathbf{z}_t^i \sim \pi^i(\cdot \mid \pobs_t^i)$, which is decoded into SMPL parameters via $\mathbf{a}_t = \mathcal{D}(\mathbf{z}_t)$.
ASE and PULSE learn such a space from single-person motion to make RL tractable for one physically simulated humanoid, with no second agent, and roll out through a non-differentiable simulator. Ours is kinematic and differentiable from latents to posed meshes and contact and penetration costs, so the same space also serves centralized trajectory optimization to generate two-person demonstrations.

Since execution is online, agents cannot condition on future latent codes or revise previously decoded poses. We therefore use \emph{causal} 1D convolutions in the decoder, ensuring that only current and past latent actions influence the next SMPL parameter command. This enables online generation while preserving previously decoded poses and maintaining temporal consistency.

\textbf{Synthetic demonstration data from trajectory optimization}
\label{sub:synthetic}

PPO can perform well on simple interactions but may struggle on more complex multi-contact tasks such as hugging. This motivates using planning-based demonstrations for difficult interaction cases.

\paragraph{Trajectory optimization.}

We generate interaction demonstrations by jointly optimizing both agents' latent trajectories. Gradients propagate through the motion decoder, mesh construction, and geometric contact and penetration costs.

For a horizon $T$, we collect both agent actions in
$\mathbf{Z} = \{(\mathbf{z}^1_t, \mathbf{z}^2_t)\}_{t=1}^T$
and optimize
$    J(\mathbf{Z}) = -\sum_{t=1}^{T} \left( r^c(\state_{t+1},\mathbf{z}_t) + \sum_{i=1}^{2} r^i_t(\state_{t+1},\mathbf{z}_t) \right)$
with respect to $\mathbf{Z}$ (see~\refeq{eq:rewards}).  We update the latent trajectory using  BFGS \citep{nocedal}, computing gradients by differentiating through the full rollout. 

We make optimization more robust with a continuation strategy on the $\alpha$ parameter of the penetration reward expression: early iterations use a softer penalty to find coarse approach trajectories, while later iterations sharpen the penalty to enforce penetration-free contact. This is  useful for close-range interactions, where the agents must first reach a collision-free configuration before satisfying all target contacts. The resulting optimized latent-action sequences are executed in the environment and recorded as expert demonstrations.

\paragraph{Behavior cloning pretraining and PPO fine-tuning.}
Since large-scale human-human interaction demonstrations are not readily available for our setting, the optimized trajectories form our demonstration dataset $\mathcal{B}$. We use this dataset to pretrain both the actor and critic before online PPO fine-tuning~\citep{ramrakhya2023pirlnav,kernbach2026actor}. Actor pretraining uses partial observations and contact specifications; critic pretraining uses privileged observations.

For the actor, we regress the policy mean to the demonstrated latent action:
\begin{equation}
\mathcal{L}_{\mathrm{BC}}^{\mathrm{actor}}
= \mathbb{E}_{(\pobs_t,\mathbf{z}_t) \sim \mathcal{B}}
\left[\left\|\mu_{\pi}(\pobs_t) - \mathbf{z}_t\right\|^2\right],
\end{equation}
where $\mu_{\pi}(\pobs_t)$ denotes the mean of the stochastic policy $\pi(\cdot \mid \pobs_t)$. During pretraining, we optimize only the policy mean, since negative-log-likelihood training can lead to variance collapse. For the ensuing RL training we initialize the variance to a smaller value than in training from scratch so that early fine-tuning remains close to the pretrained behavior.
\newline
For the critic $V^i$ of agent $i$ we regress values to Monte Carlo returns from the demonstration rollouts (the critic reads the full observation $\obs_t$):
\begin{equation}
\mathcal{L}_{\mathrm{BC}}^{\mathrm{critic}}
= \mathbb{E}_{(\obs_t,R_t) \sim \mathcal{B}}
\left[\left(V^{i}_{\theta}(\obs_t)-R^i_t\right)^2\right],
\end{equation}
where
$R^i_t = \sum_{k=0}^{T-t}\gamma^k \left( r^c_{t+k} + r^i_{t+k} \right)$
is the discounted return (\refeq{eq:rewards}). After behavior cloning, we fine-tune the decentralized policies with PPO using online rollouts. Overall, the final policy is decentralized and reactive, but benefits from centralized trajectory optimization during training.

\section{Experiments}
\label{sec:xps}
\label{sec:experiments}
\subsection{Experimental setup}
\label{sec:xp-setup}

\paragraph{Environments.}
We study human–human interaction tasks of increasing complexity, with tasks with 1, 2, and 4 contact points. Single-contact tasks include hand-to-head (H2H) and hand-to-back (H2B), while multi-contact settings consist of 2- and 4-contact hugging scenarios with multiple variations (e.g., low, up, mid, cross) that capture increasingly complex and coordinated interactions. We show examples in \reffig{fig:quals}, with additional illustrations and videos in the supplementary material.

\paragraph{Methods.}
We compare three policy-training strategies under a common observation and action interface: behavior cloning (\emph{BC}) from planner demonstrations, \emph{PPO} from random initialization, and demonstration-based initialization followed by PPO (\emph{BC+PPO}). Each uses one contact-conditioned policy across both agents and all nine tasks. The demonstration planner provides a centralized reference with full-state access and joint trajectory optimization. BC-based methods use $500$ demonstrations per task ($4{,}500$ total).

We evaluate success over $500$ episodes, requiring all target pairs to be within $10$~cm simultaneously and penetration to remain within $2.6$~cm throughout the episode. We provide further details in the supplementary material.

\subsection{Baseline comparison}
\label{sec:sota}

\begin{figure}[t]
  \centering
  \begin{minipage}[c]{\textwidth}
    \centering
    \small{
\resizebox{\textwidth}{!}{
\setlength{\tabcolsep}{4pt}

\begin{NiceTabular}{ll@{\hspace{5mm}} *{3}{c} c@{\hspace{2mm}} *{5}{c} c@{\hspace{2mm}} *{4}{c}}[colortbl-like]
\toprule
\multicolumn{2}{c}{\multirow{3}{*}{\textbf{Method}}}
& \multicolumn{3}{c}{\textbf{1-contact}} &
& \multicolumn{5}{c}{\textbf{2-contacts}} &
& \multicolumn{4}{c}{\textbf{4-contacts}} \\
\cmidrule(lr){3-5}
\cmidrule(lr){7-11}
\cmidrule(lr){13-16}
&
& \makebox[20pt]{H2H}
& \makebox[20pt]{H2B}
& \makebox[20pt]{\textbf{Avg.}}
&
& \makebox[20pt]{Low}
& \makebox[20pt]{Mid}
& \makebox[20pt]{Up}
& \makebox[20pt]{Cross}
& \makebox[20pt]{\textbf{Avg.}}
&
& \makebox[20pt]{Low}
& \makebox[20pt]{Up}
& \makebox[20pt]{Cross}
& \makebox[20pt]{\textbf{Avg.}} \\

\midrule

 & \rowcolor{gray!20}Planner
& 0.98 & 0.76 & 0.87 &
& 0.31 & 0.73 & 0.94 & 0.50 & 0.62 &
& 0.69 & 0.59 & 0.55 & 0.61 \\

& BC
& 0.28$^{\pm 0.04}$ & 0.05$^{\pm 0.03}$ & 0.17$^{\pm 0.03}$ &
& 0.00$^{\pm 0.00}$ & 0.00$^{\pm 0.00}$ & 0.00$^{\pm 0.00}$ & 0.00$^{\pm 0.00}$ & 0.00$^{\pm 0.00}$ &
& 0.00$^{\pm 0.00}$ & 0.00$^{\pm 0.00}$ & 0.00$^{\pm 0.00}$ & 0.00$^{\pm 0.00}$ \\

& PPO
& 0.84$^{\pm 0.01}$ & 0.86$^{\pm 0.03}$ & 0.85$^{\pm 0.01}$ &
& 0.01$^{\pm 0.01}$ & 0.69$^{\pm 0.04}$ & 0.73$^{\pm 0.05}$ & 0.18$^{\pm 0.23}$ & 0.40$^{\pm 0.07}$ &
& 0.23$^{\pm 0.01}$ & 0.00$^{\pm 0.00}$ & 0.39$^{\pm 0.08}$ & 0.20$^{\pm 0.03}$ \\

\multirow{-4}{*}{\textbf{\rotatebox[origin=c]{90}{\small Success}}}
& BC+PPO
& 0.95$^{\pm 0.01}$ & 0.94$^{\pm 0.01}$ & 0.94$^{\pm 0.01}$ &
& 0.78$^{\pm 0.04}$ & 0.87$^{\pm 0.01}$ & 0.87$^{\pm 0.05}$ & 0.76$^{\pm 0.02}$ & 0.82$^{\pm 0.02}$ &
& 0.71$^{\pm 0.04}$ & 0.60$^{\pm 0.16}$ & 0.76$^{\pm 0.02}$ & 0.69$^{\pm 0.07}$ \\

\addlinespace
\midrule
\addlinespace

 & \rowcolor{gray!20}Planner
& 3.39 & 2.44 & 2.92 &
& 1.23 & 2.58 & 3.76 & 1.83 & 2.35 &
& 1.89 & 1.85 & 1.58 & 1.77 \\

& BC
& 2.99$^{\pm 0.18}$ & 2.10$^{\pm 0.19}$ & 2.54$^{\pm 0.14}$ &
& 1.50$^{\pm 0.04}$ & 1.72$^{\pm 0.03}$ & 1.77$^{\pm 0.07}$ & 1.63$^{\pm 0.04}$ & 1.65$^{\pm 0.03}$ &
& 1.55$^{\pm 0.03}$ & 1.67$^{\pm 0.05}$ & 1.52$^{\pm 0.05}$ & 1.58$^{\pm 0.04}$ \\

& PPO
& 4.97$^{\pm 0.06}$ & 5.09$^{\pm 0.12}$ & 5.03$^{\pm 0.07}$ &
& 2.21$^{\pm 0.01}$ & 4.61$^{\pm 0.15}$ & 4.77$^{\pm 0.18}$ & 2.86$^{\pm 0.74}$ & 3.61$^{\pm 0.24}$ &
& 2.94$^{\pm 0.04}$ & 2.35$^{\pm 0.01}$ & 3.50$^{\pm 0.27}$ & 2.93$^{\pm 0.10}$ \\

\multirow{-4}{*}{\textbf{\rotatebox[origin=c]{90}{\small Returns}}}
& BC+PPO
& 5.34$^{\pm 0.03}$ & 5.36$^{\pm 0.04}$ & 5.35$^{\pm 0.01}$ &
& 4.70$^{\pm 0.13}$ & 5.18$^{\pm 0.04}$ & 5.24$^{\pm 0.17}$ & 4.71$^{\pm 0.06}$ & 4.96$^{\pm 0.08}$ &
& 4.49$^{\pm 0.11}$ & 4.32$^{\pm 0.51}$ & 4.69$^{\pm 0.07}$ & 4.50$^{\pm 0.23}$ \\

\bottomrule
\end{NiceTabular}}
\captionof{table}{\textbf{Performance comparison across baselines and environments.} We report the results over $500$ evaluation episodes. Mean$^{\pm\text{std}}$ over 3 training seeds (the planner is not seeded).}
\label{tab:results}
}
  \end{minipage}
\end{figure}

\paragraph{Quantitative results.}
\reftab{tab:results} shows how success and return vary as the number of required contacts increases.
The \emph{planner} achieves a high success on 1-contact tasks, with an average of $0.87$, while maintaining robust performance on 2- and 4-contact tasks, with average success of $0.62$ and $0.61$, respectively. 
However, its returns are lower than those of BC+PPO, e.g., $2.92$ compared with $5.35$ on 1-contact tasks. It suggests that the planner may exploit the cost function in ways that achieve the task objectives but result in suboptimal behaviors.
Also, the \emph{planner} jointly optimizes both trajectories with full-state access, providing a centralized reference for the decentralized policies, but requiring significant computational cost due to the optimization.
\emph{BC} achieves $0.28$ success on hand-to-head and $0.05$ on hand-to-back, averaging $0.17$ across 1-contact tasks, and records almost no successful episodes on multi-contact tasks.
The relatively higher performance on hand-to-head may be attributed to the relative simplicity of this task, which requires less complex behavior. 
However, the small number of demonstrations provides limited coverage of the random initializations, making the learned policy non-robust to different initial conditions and leading to poor performance on more complex tasks.
\emph{PPO} learns only through exploration, achieving average success rates of $0.85$, $0.40$, and $0.20$ on 1-, 2-, and 4-contact tasks, respectively.
\begin{wrapfigure}{r}{0.32\textwidth} 
  \centering
  \includegraphics[width=\linewidth]{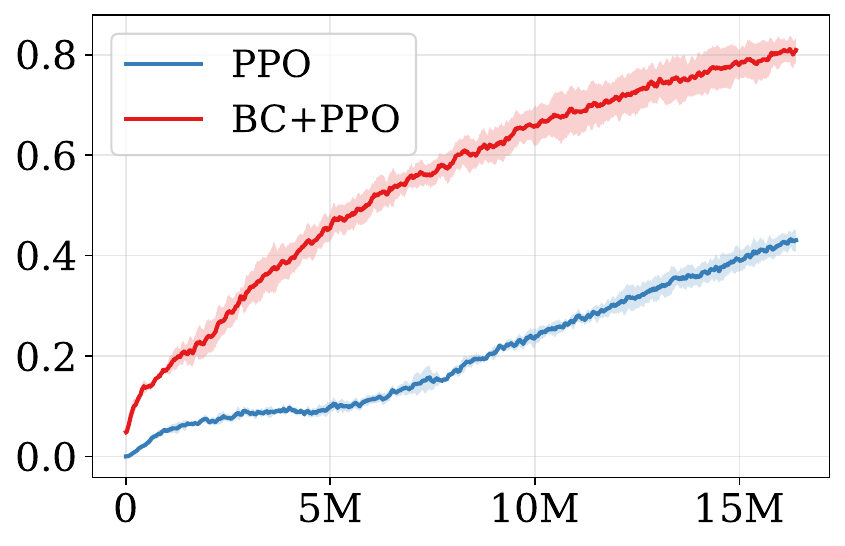}
  \caption{\textbf{Success vs training} averaged over the 9 tasks and 3 training seeds.}
  \label{fig:returns}
\end{wrapfigure}
The comparison with BC+PPO measures the benefit of demonstration-based initialization, with gains in average success of $9$, $42$, and $48$ pp, respectively.
\emph{BC+PPO} achieves $0.94$, $0.82$, and $0.69$ average success across the three contact groups. It improves over BC and exceeds the planner's average success in each group, despite acting from partial observations. 
On 4-contact tasks, for example, success increases from the planner's $0.61$ to $0.69$. 
Its corresponding returns are $5.35$, $4.96$, and $4.50$. 
These show the value of combining synthetic demos with online refinement for multi-contact coordination.

The learning curves in \reffig{fig:returns} complement the final scores by comparing learning progress. Demonstration-based initialization improves both sample efficiency and final performance. \emph{BC+PPO} starts from a higher initial success rate (${\sim}0.05$ versus $0$ for \emph{PPO}), reaches the final training success of \emph{PPO} (${\sim}0.30$) after about $3.3$M environment steps, roughly $5\times$ fewer than the full $16.4$M-step budget, and at that same budget it reaches ${\sim}0.80$ versus ${\sim}0.30$ for \emph{PPO}.

\ifcsname c@subsubfigure\endcsname\else\newcounter{subsubfigure}[subfigure]\fi

\providecommand{\subsubcaption}{}\renewcommand{\subsubcaption}[1]{%
  \refstepcounter{subsubfigure}%
  \vspace{0.5mm}%
  {\scriptsize\centering(\roman{subsubfigure}) #1\par}%
}

\makeatletter
\renewcommand{\thesubsubfigure}{\roman{subsubfigure}}

\renewcommand{\p@subsubfigure}{\thefigure.\thesubfigure.}
\makeatother

\begin{figure}[!t]
  \centering
  \setlength{\textfloatsep}{1pt}

  \begin{subfigure}[b]{0.32\linewidth}
    \centering
    \phantomcaption 

    \begin{minipage}[b]{0.32\linewidth}
      \centering
      \includegraphics[width=\linewidth]{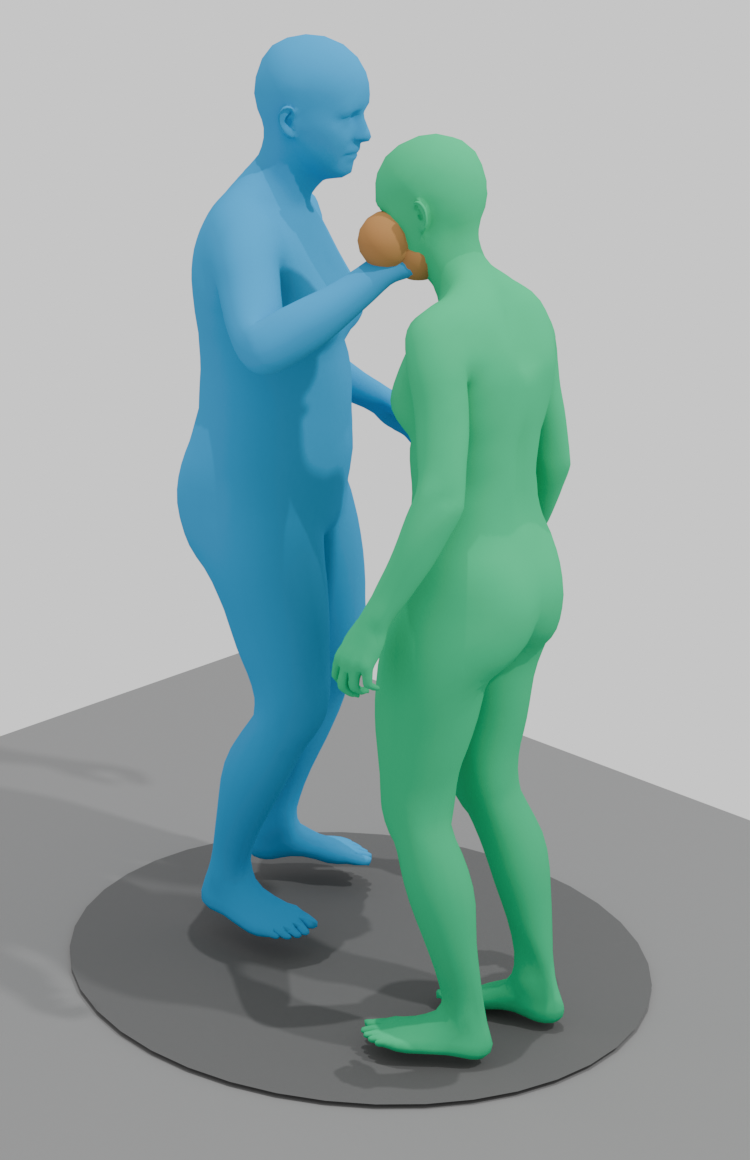}
      \subsubcaption{BC} \label{subfig:hand_to_head_bc}
    \end{minipage}\hfill
    \begin{minipage}[b]{0.32\linewidth}
      \centering
      \includegraphics[width=\linewidth]{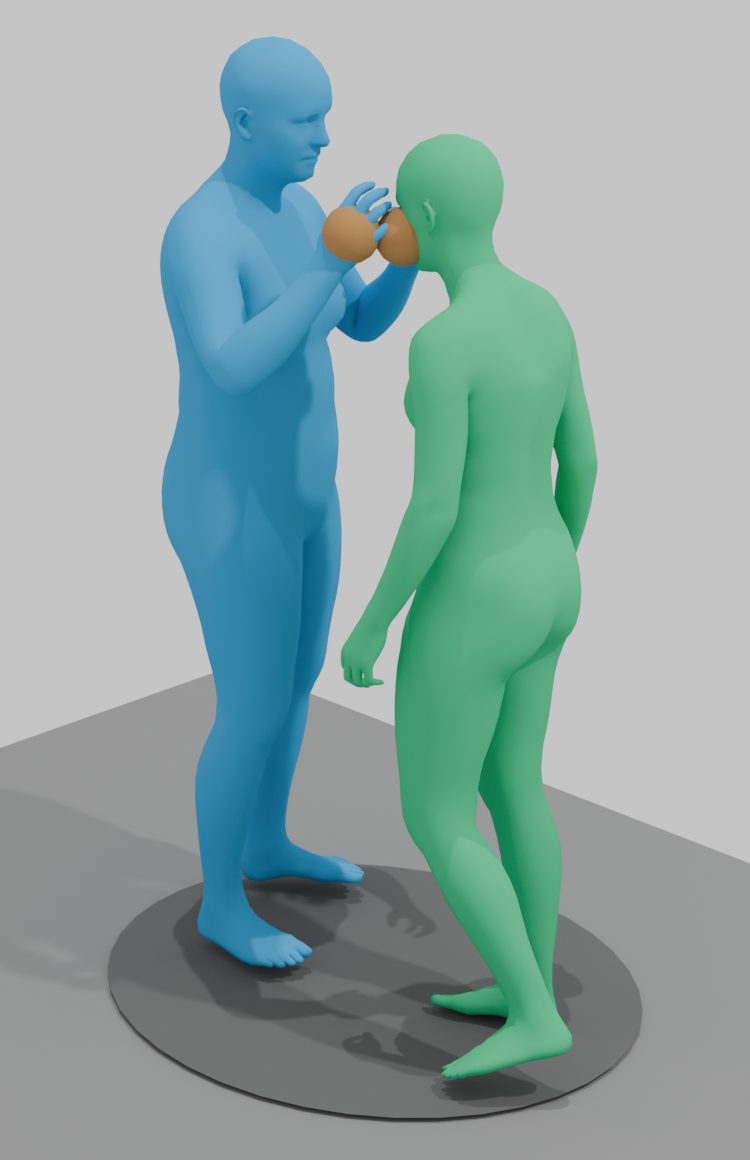}
      \subsubcaption{PPO} \label{subfig:hand_to_head_ppo}
    \end{minipage}\hfill
    \begin{minipage}[b]{0.32\linewidth}
      \centering
      \includegraphics[width=\linewidth]{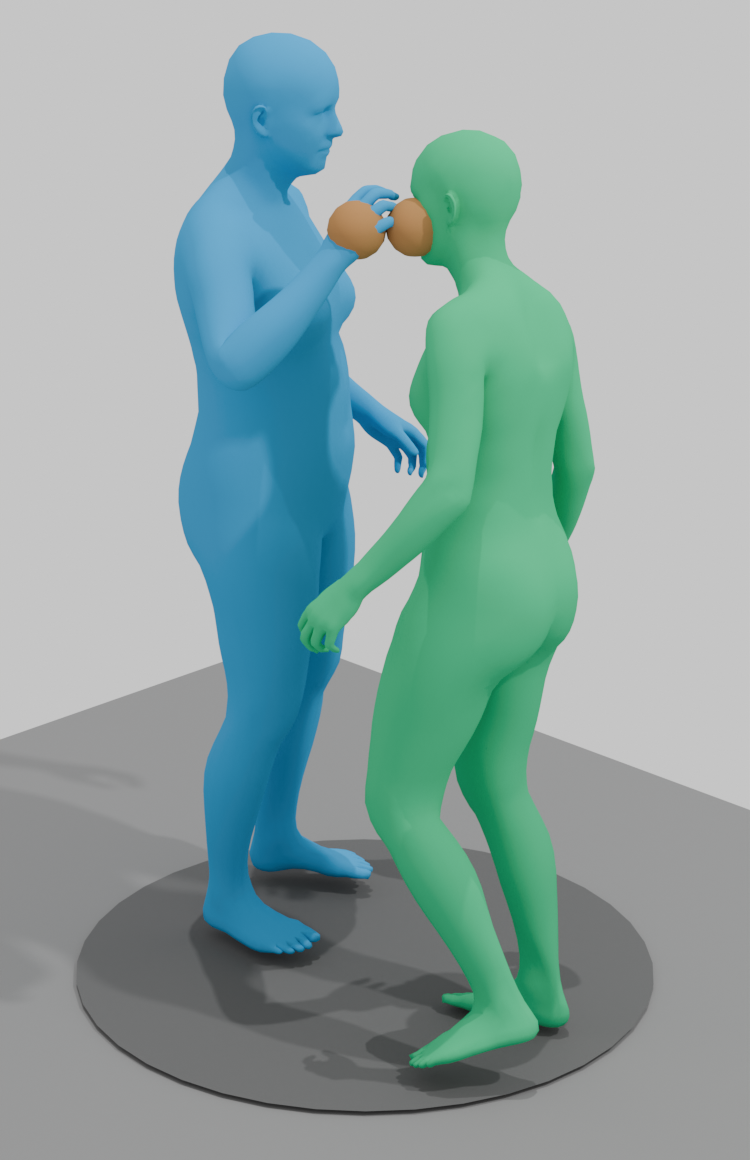}
      \subsubcaption{BC+PPO} \label{subfig:hand_to_head_bcppo}
    \end{minipage}
    \vspace{-1.5mm}
    \caption*{(a) \handToHead{} environment} 
    \label{fig:env_hand_to_head}
  \end{subfigure}
  \hfill
  \begin{subfigure}[b]{0.32\linewidth}
    \centering
    \phantomcaption 

    \begin{minipage}[b]{0.32\linewidth}
      \centering
      \includegraphics[width=\linewidth]{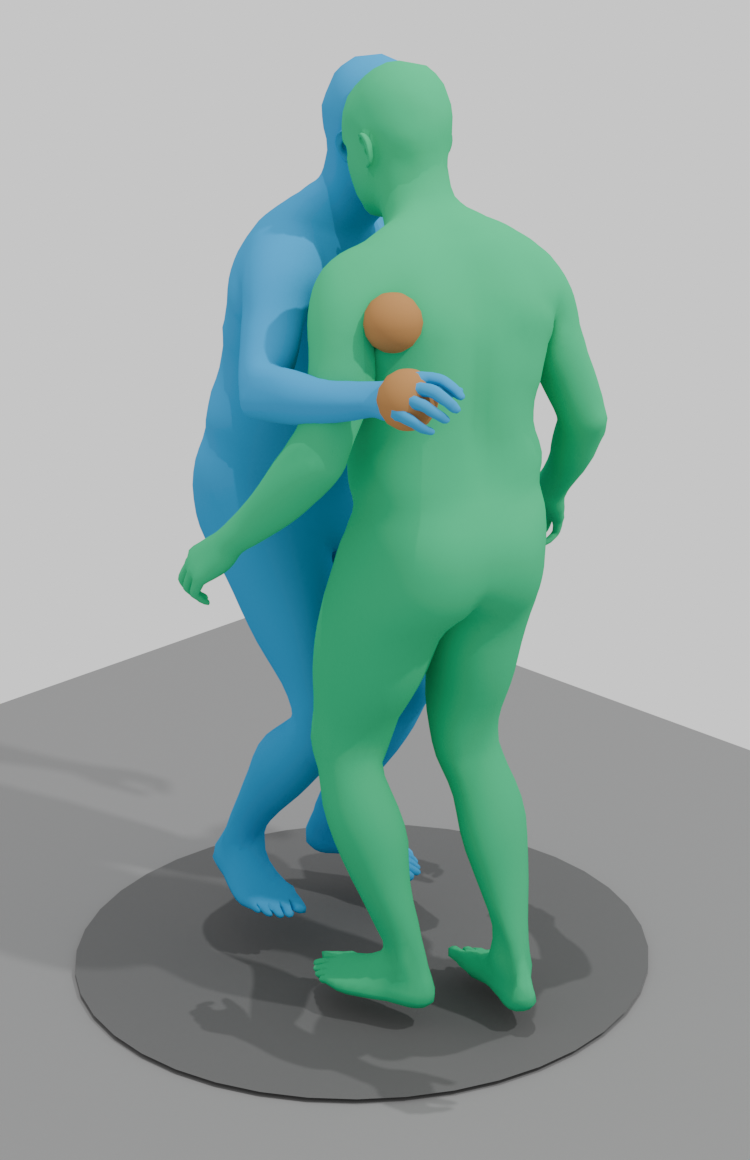}
      \subsubcaption{BC} \label{subfig:hand_to_back_bc}
    \end{minipage}\hfill
    \begin{minipage}[b]{0.32\linewidth}
      \centering
      \includegraphics[width=\linewidth]{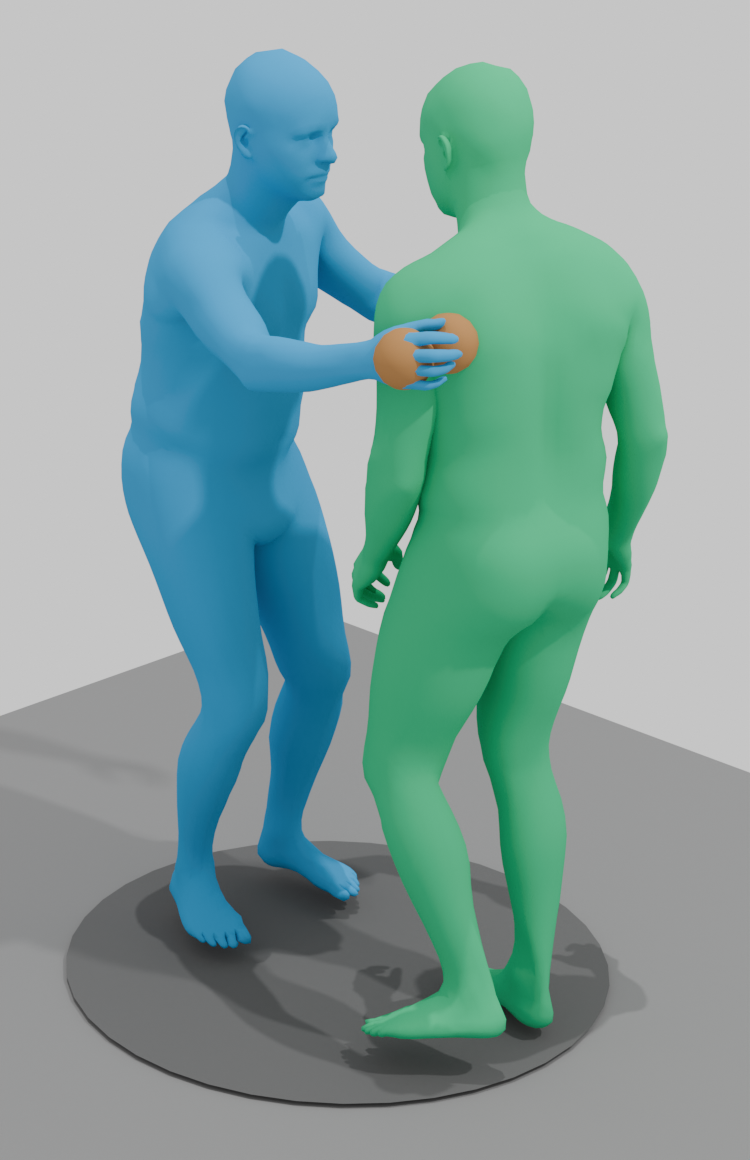}
      \subsubcaption{PPO} \label{subfig:hand_to_back_ppo}
    \end{minipage}\hfill
    \begin{minipage}[b]{0.32\linewidth}
      \centering
      \includegraphics[width=\linewidth]{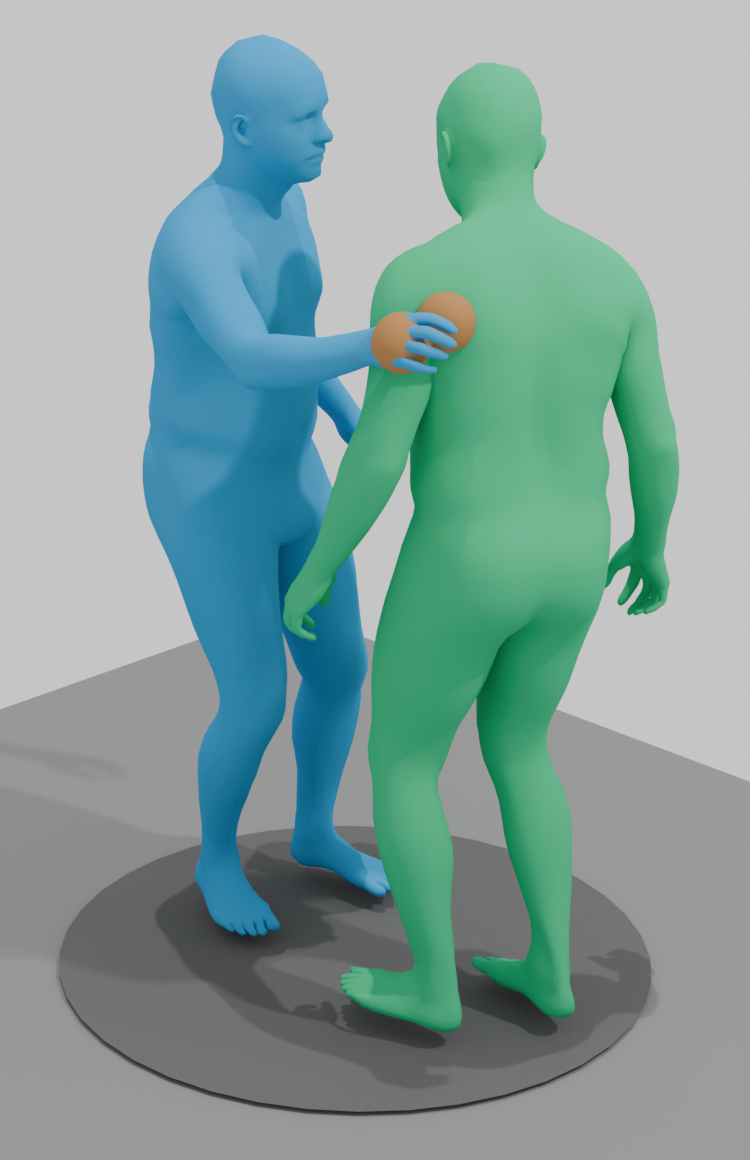}
      \subsubcaption{BC+PPO} \label{subfig:hand_to_back_bcppo}
    \end{minipage}
    \vspace{-1.5mm}
    \caption*{(b) \handToBack{} environment} 
    \label{fig:env_hand_to_back}
  \end{subfigure}
  \hfill
  \begin{subfigure}[b]{0.32\linewidth}
    \centering
    \phantomcaption 

    \begin{minipage}[b]{0.32\linewidth}
      \centering
      \includegraphics[width=\linewidth]{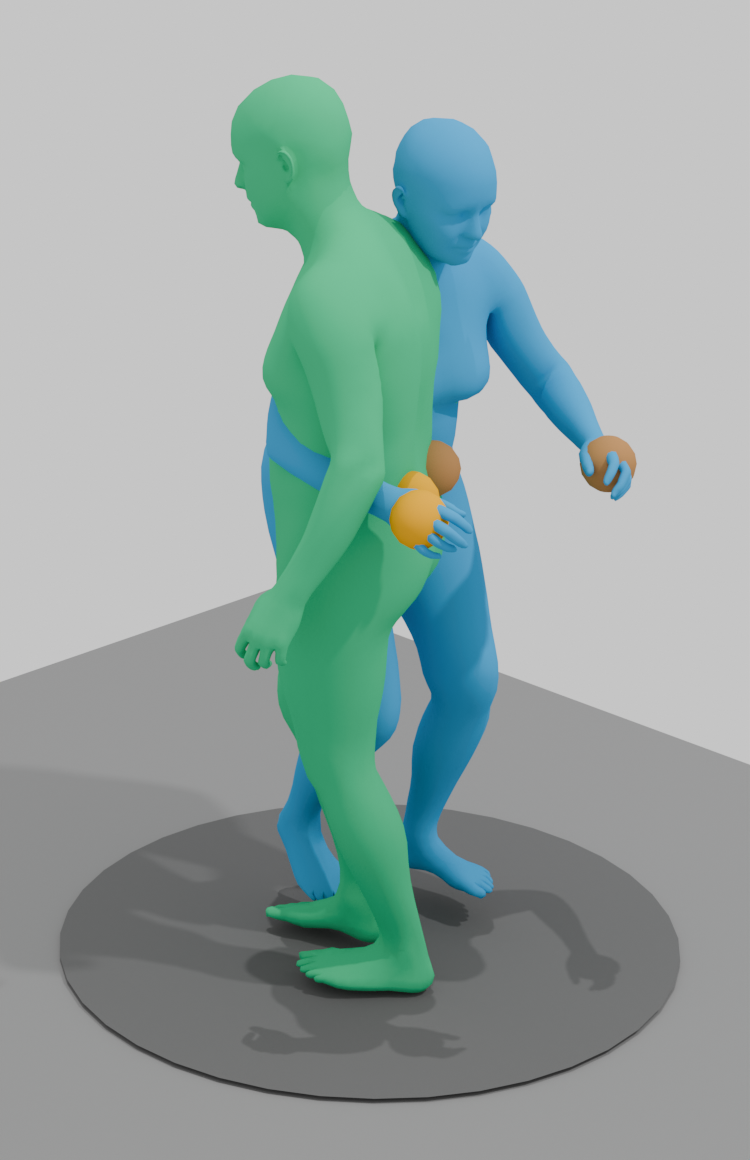}
      \subsubcaption{BC} \label{subfig:hug2_low_bc}
    \end{minipage}\hfill
    \begin{minipage}[b]{0.32\linewidth}
      \centering
      \includegraphics[width=\linewidth]{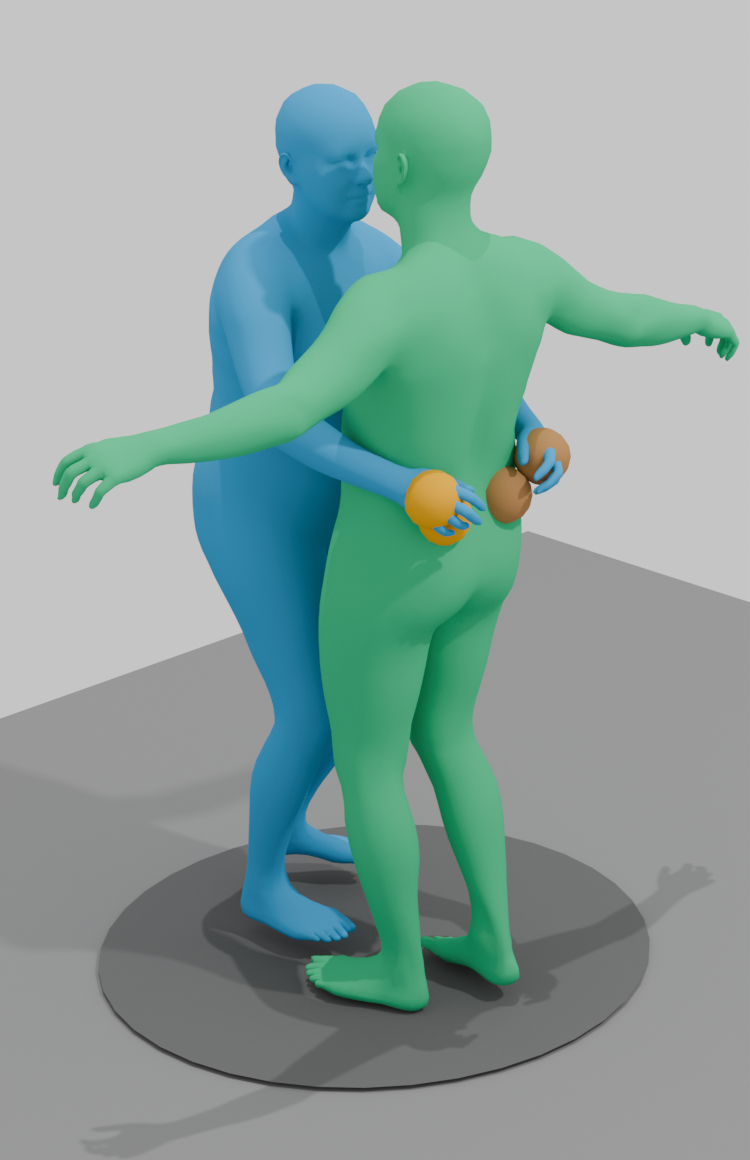}
      \subsubcaption{PPO} \label{subfig:hug2_low_ppo}
    \end{minipage}\hfill
    \begin{minipage}[b]{0.32\linewidth}
      \centering
      \includegraphics[width=\linewidth]{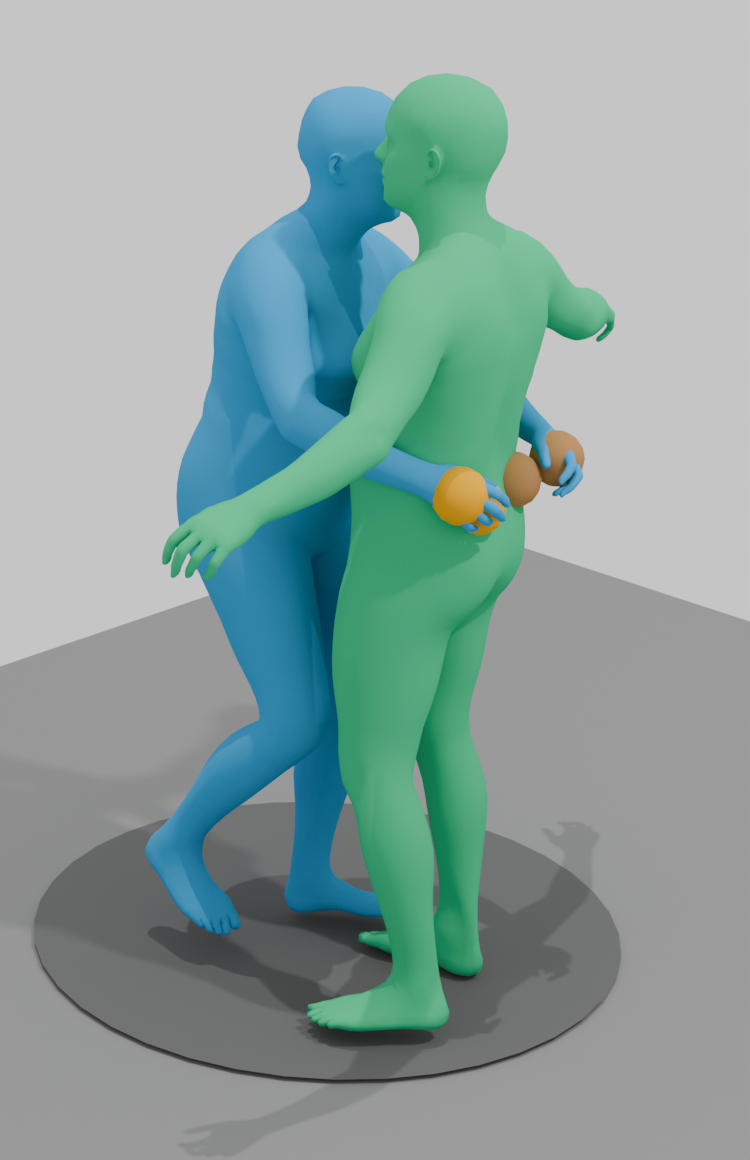}
      \subsubcaption{BC+PPO} \label{subfig:hug2_low_bcppo}
    \end{minipage}
    \vspace{-1.5mm}
    \caption*{(c) \hugTwoLow{} environment} 
    \label{fig:env_hug2_low}
  \end{subfigure}

  \vspace{1mm}

  \begin{subfigure}[b]{0.32\linewidth}
    \centering
    \phantomcaption 

    \begin{minipage}[b]{0.32\linewidth}
      \centering
      \includegraphics[width=\linewidth]{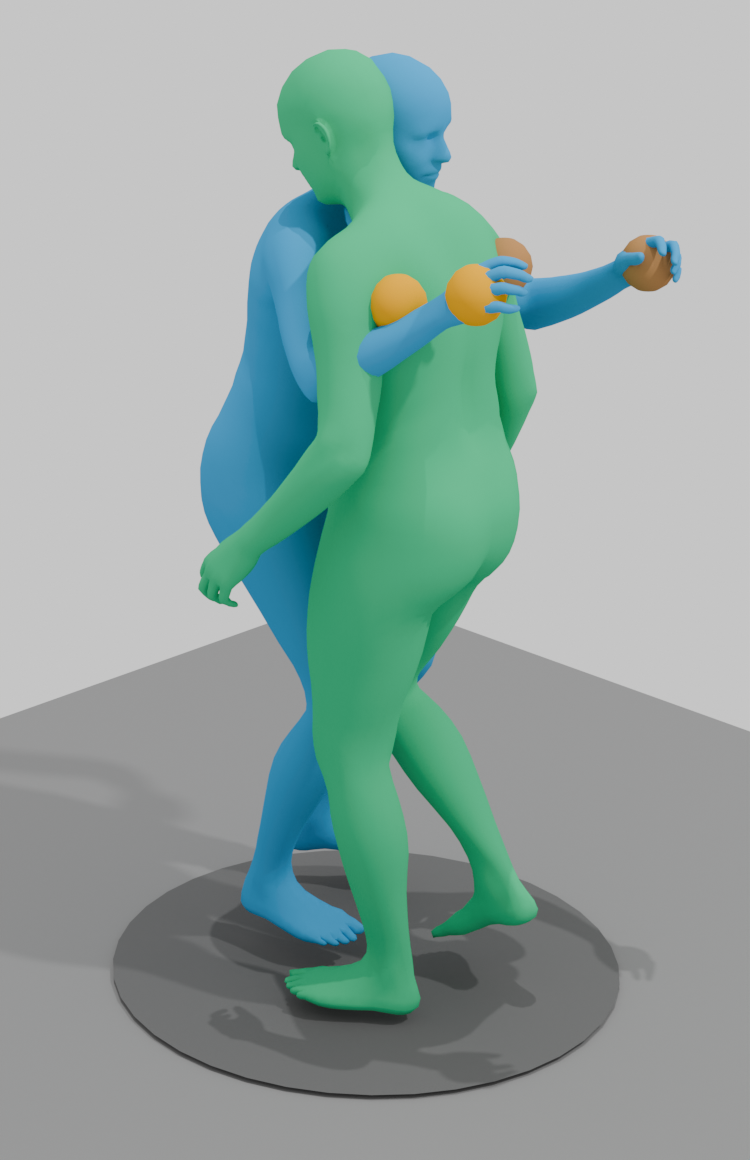}
      \subsubcaption{BC} \label{subfig:hug2_mid_bc}
    \end{minipage}\hfill
    \begin{minipage}[b]{0.32\linewidth}
      \centering
      \includegraphics[width=\linewidth]{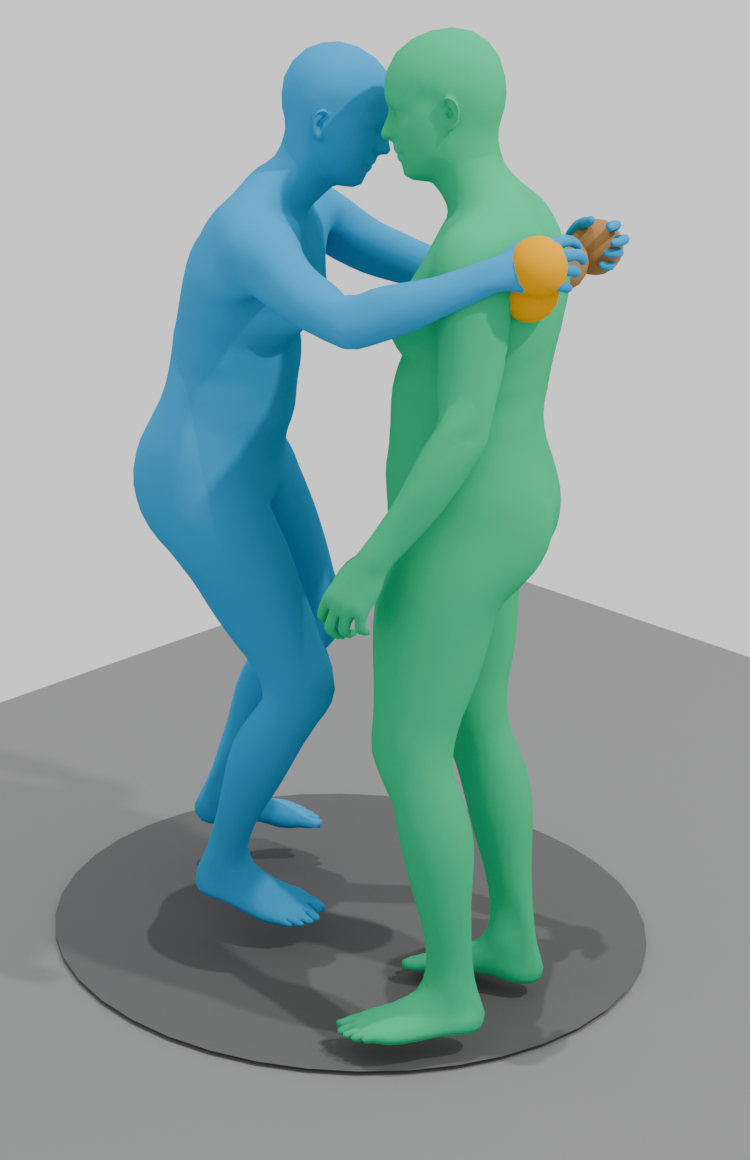}
      \subsubcaption{PPO} \label{subfig:hug2_mid_ppo}
    \end{minipage}\hfill
    \begin{minipage}[b]{0.32\linewidth}
      \centering
      \includegraphics[width=\linewidth]{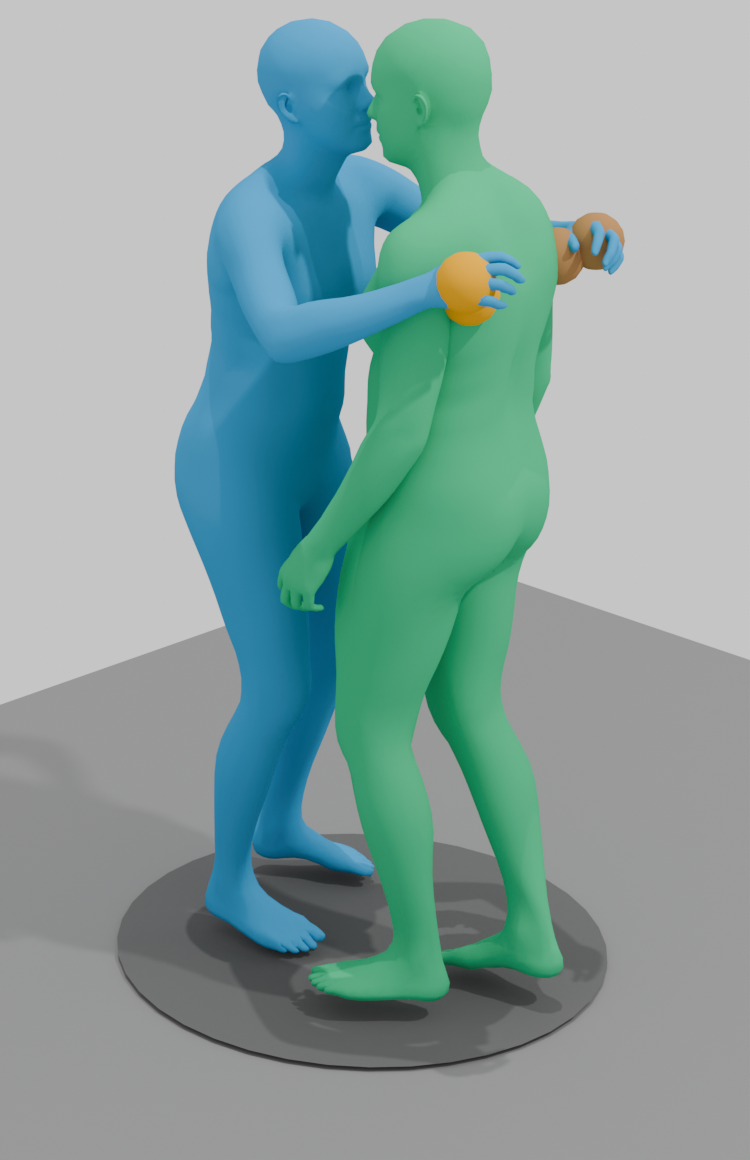}
      \subsubcaption{BC+PPO} \label{subfig:hug2_mid_bcppo}
    \end{minipage}
    \vspace{-1.5mm}
    \caption*{(d) \hugTwoMid{} environment} 
    \label{fig:env_hug2_mid}
  \end{subfigure}
  \hfill
  \begin{subfigure}[b]{0.32\linewidth}
    \centering
    \phantomcaption 

    \begin{minipage}[b]{0.32\linewidth}
      \centering
      \includegraphics[width=\linewidth]{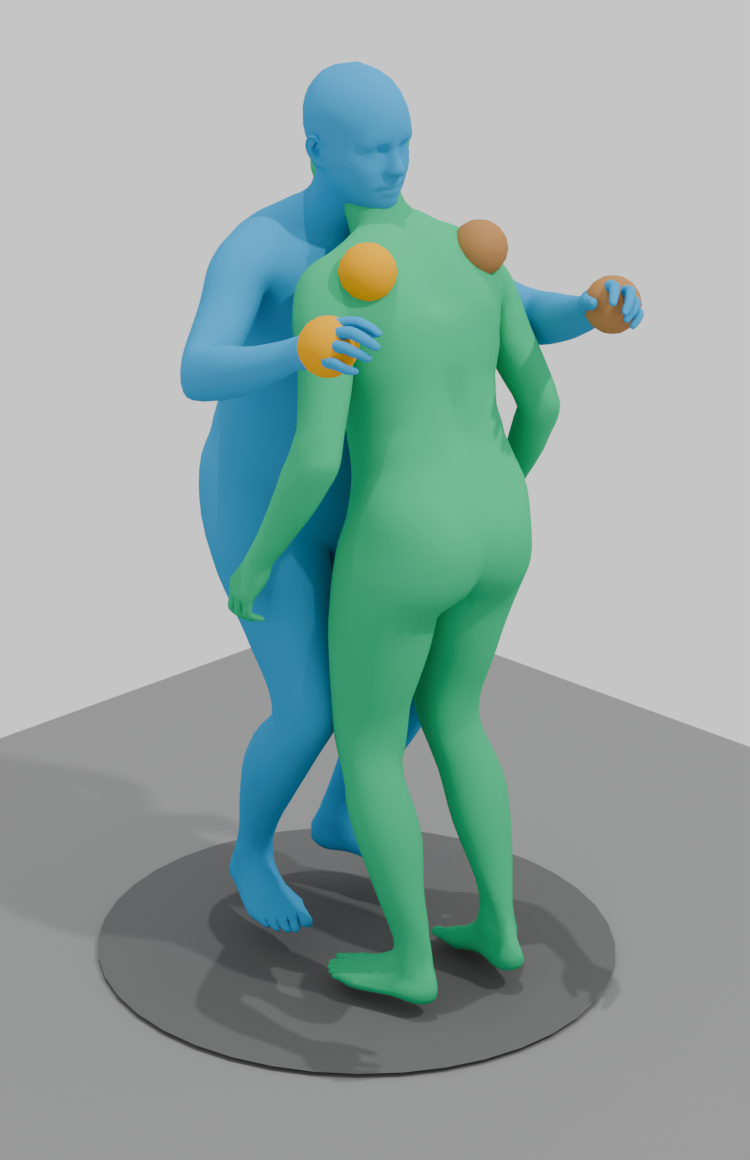}
      \subsubcaption{BC} \label{subfig:hug2_up_bc}
    \end{minipage}\hfill
    \begin{minipage}[b]{0.32\linewidth}
      \centering
      \includegraphics[width=\linewidth]{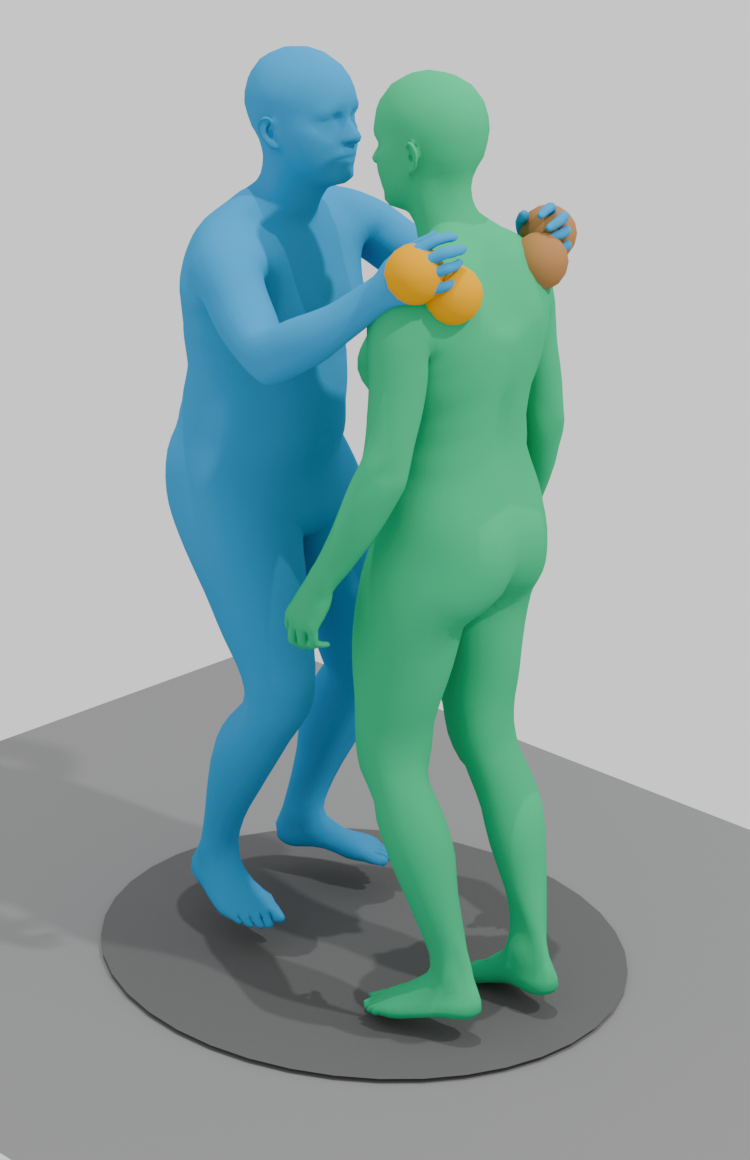}
      \subsubcaption{PPO} \label{subfig:hug2_up_ppo}
    \end{minipage}\hfill
    \begin{minipage}[b]{0.32\linewidth}
      \centering
      \includegraphics[width=\linewidth]{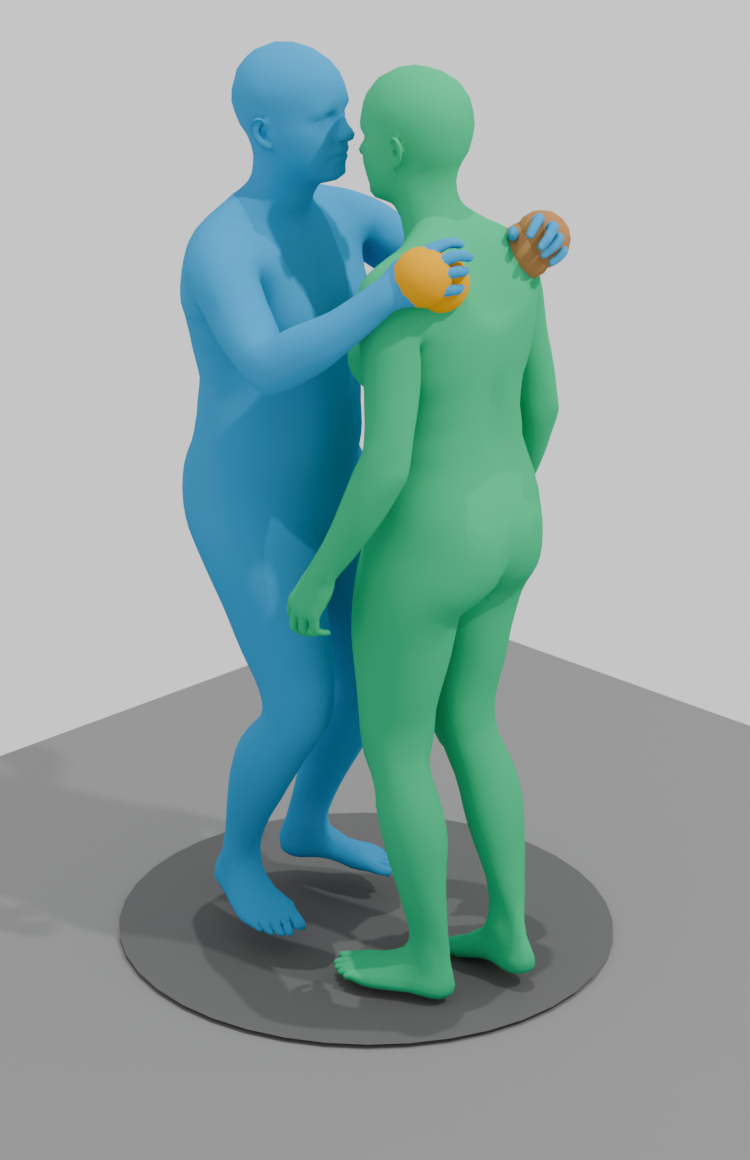}
      \subsubcaption{BC+PPO} \label{subfig:hug2_up_bcppo}
    \end{minipage}
    \vspace{-1.5mm}
    \caption*{(e) \hugTwoUp{} environment} 
    \label{fig:env_hug2_up}
  \end{subfigure}
  \hfill
  \begin{subfigure}[b]{0.32\linewidth}
    \centering
    \phantomcaption 

    \begin{minipage}[b]{0.32\linewidth}
      \centering
      \includegraphics[width=\linewidth]{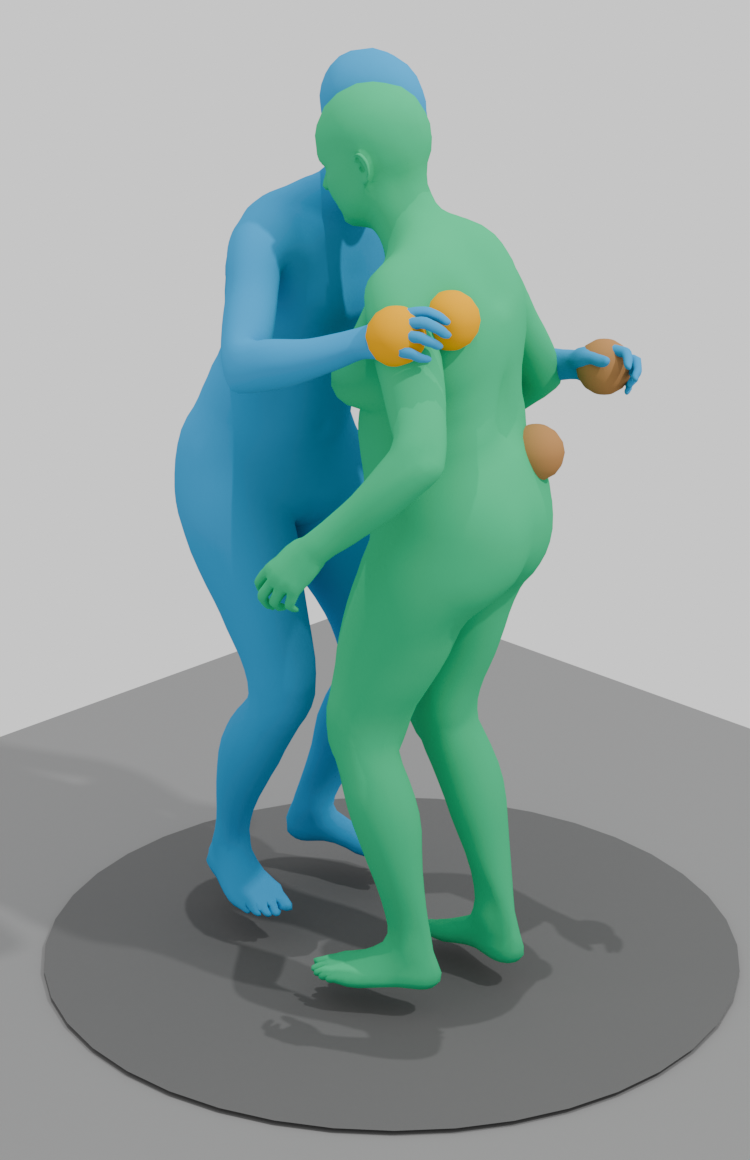}
      \subsubcaption{BC} \label{subfig:hug2_cross_bc}
    \end{minipage}\hfill
    \begin{minipage}[b]{0.32\linewidth}
      \centering
      \includegraphics[width=\linewidth]{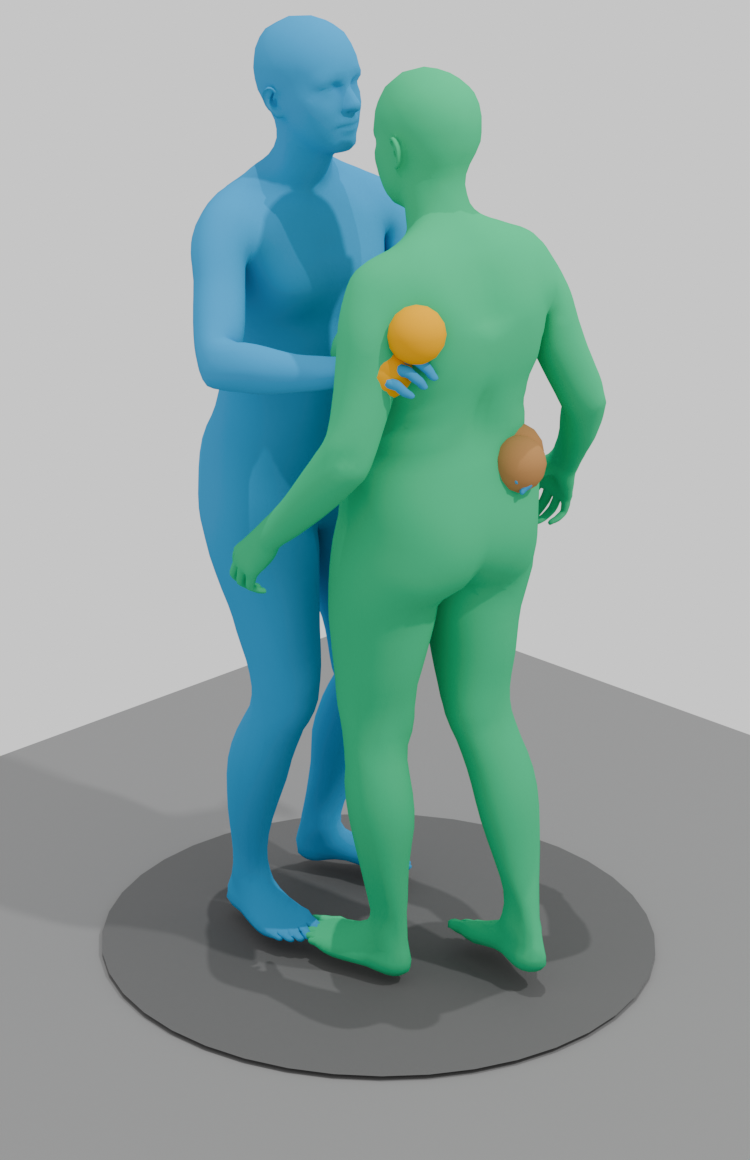}
      \subsubcaption{PPO} \label{subfig:hug2_cross_ppo}
    \end{minipage}\hfill
    \begin{minipage}[b]{0.32\linewidth}
      \centering
      \includegraphics[width=\linewidth]{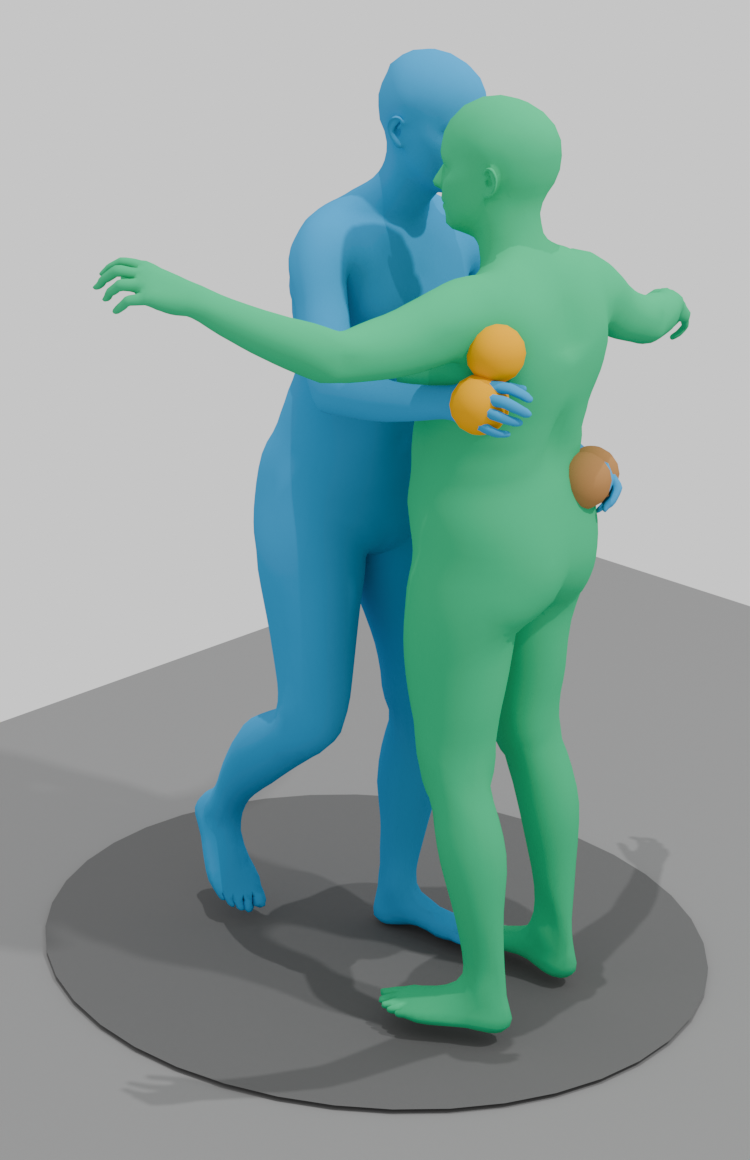}
      \subsubcaption{BC+PPO} \label{subfig:hug2_cross_bcppo}
    \end{minipage}
    \vspace{-1.5mm}
    \caption*{(f) \hugTwoCross{} environment} 
    \label{fig:env_hug2_cross}
  \end{subfigure}

  \vspace{1mm}

  \begin{subfigure}[b]{0.32\linewidth}
    \centering
    \phantomcaption 

    \begin{minipage}[b]{0.32\linewidth}
      \centering
      \includegraphics[width=\linewidth]{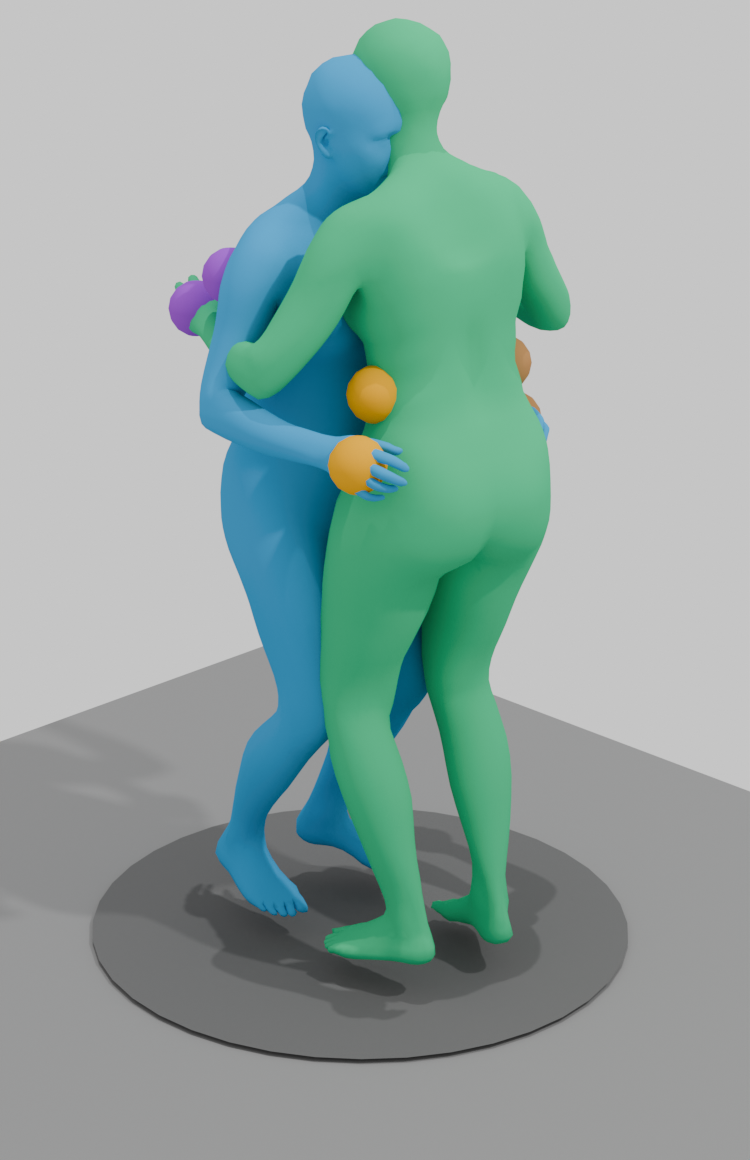}
      \subsubcaption{BC} \label{subfig:hug4_low_mid_bc}
    \end{minipage}\hfill
    \begin{minipage}[b]{0.32\linewidth}
      \centering
      \includegraphics[width=\linewidth]{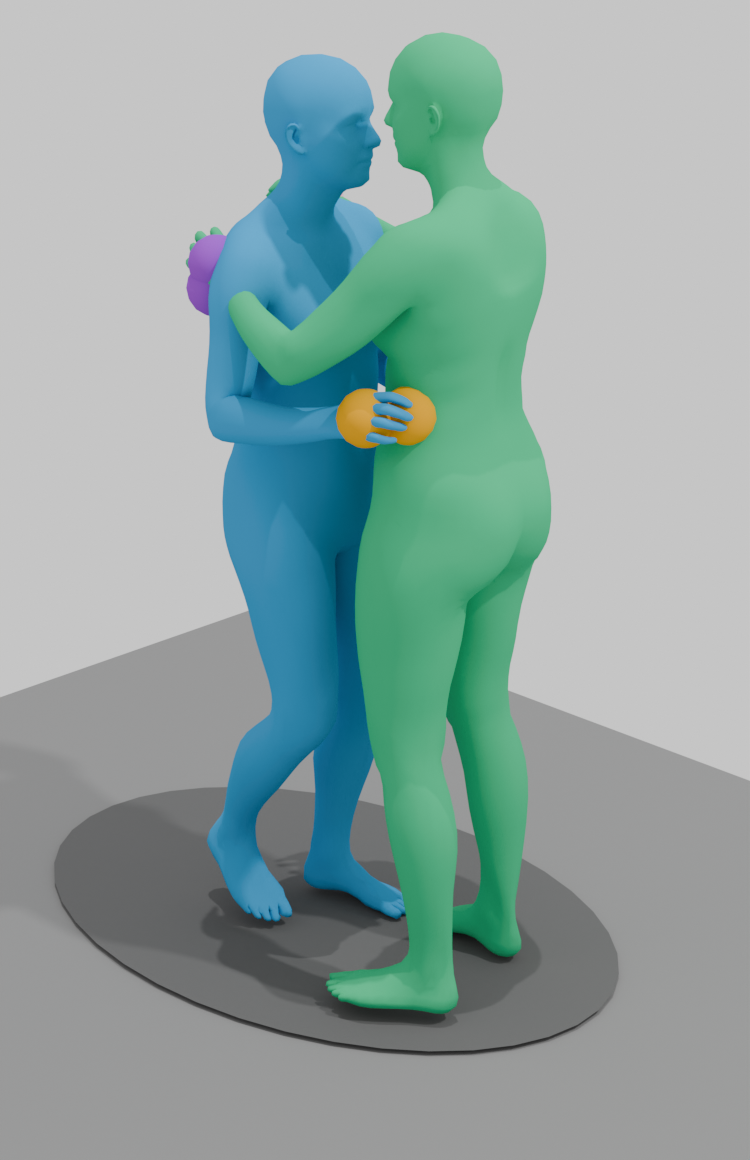}
      \subsubcaption{PPO} \label{subfig:hug4_low_mid_ppo}
    \end{minipage}\hfill
    \begin{minipage}[b]{0.32\linewidth}
      \centering
      \includegraphics[width=\linewidth]{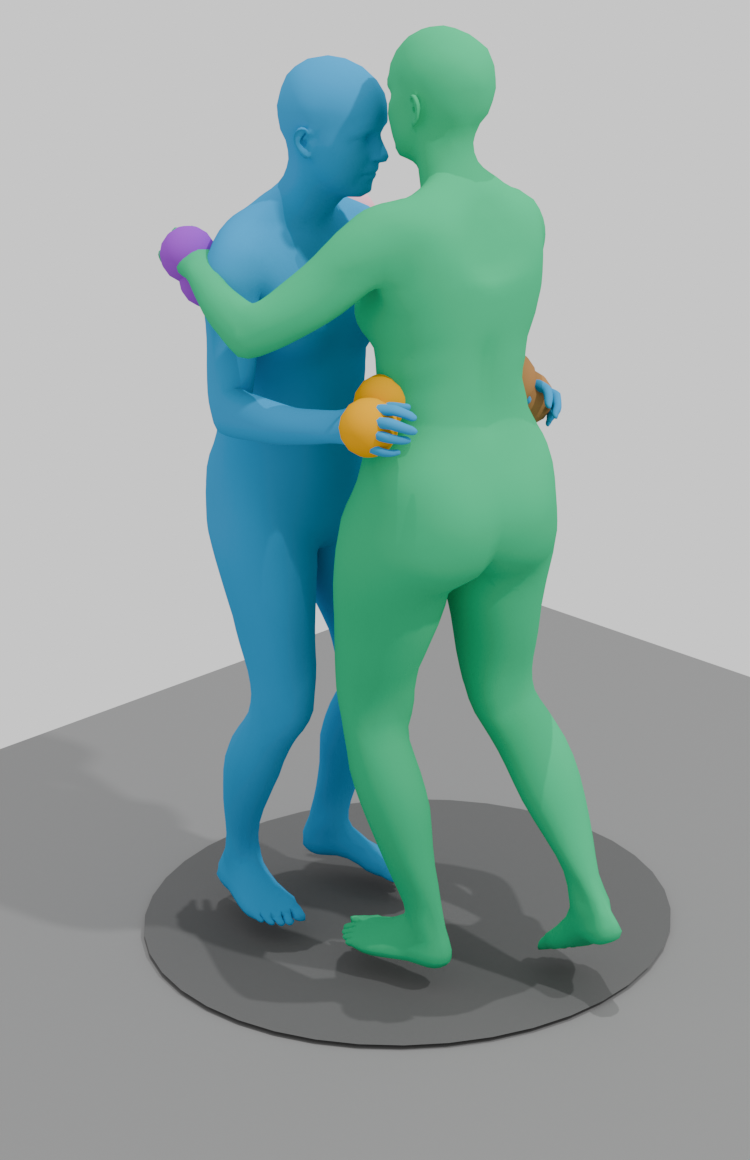}
      \subsubcaption{BC+PPO} \label{subfig:hug4_low_mid_bcppo}
    \end{minipage}
    \vspace{-1.5mm}
    \caption*{(g) \hugFourLM{} environment} 
    \label{fig:env_hug4_low_mid}
  \end{subfigure}
  \hfill
  \begin{subfigure}[b]{0.32\linewidth}
    \centering
    \phantomcaption 

    \begin{minipage}[b]{0.32\linewidth}
      \centering
      \includegraphics[width=\linewidth]{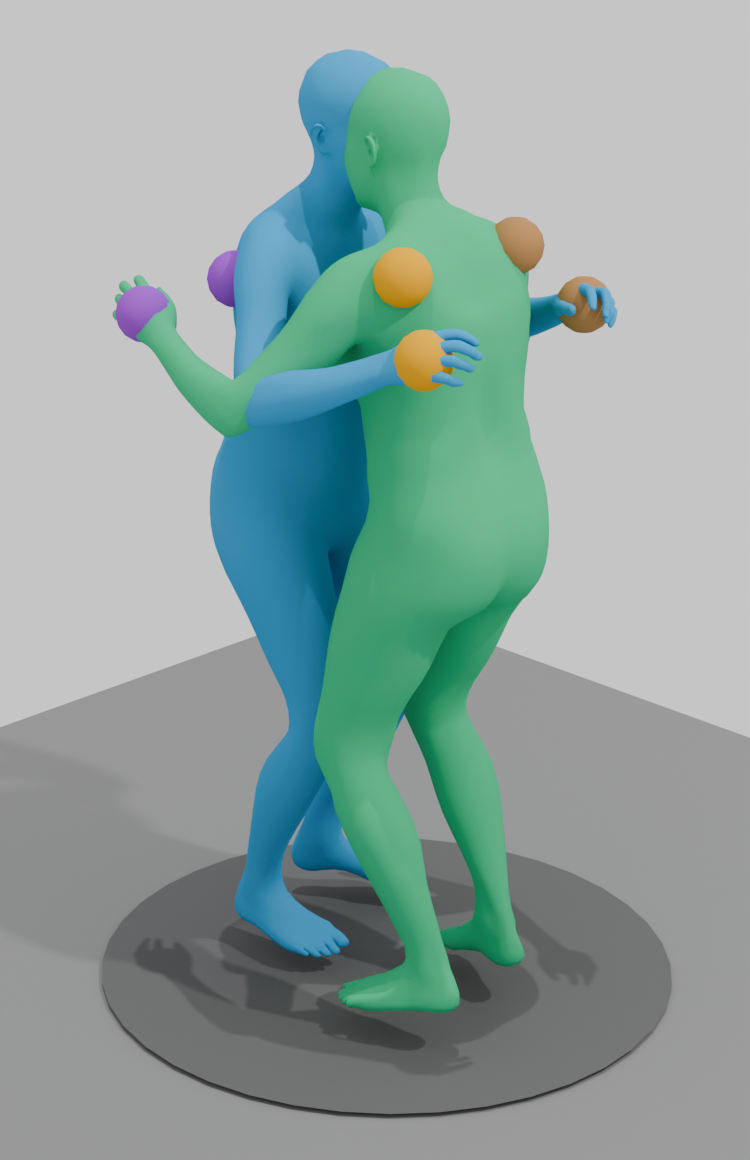}
      \subsubcaption{BC} \label{subfig:hug4_up_mid_bc}
    \end{minipage}\hfill
    \begin{minipage}[b]{0.32\linewidth}
      \centering
      \includegraphics[width=\linewidth]{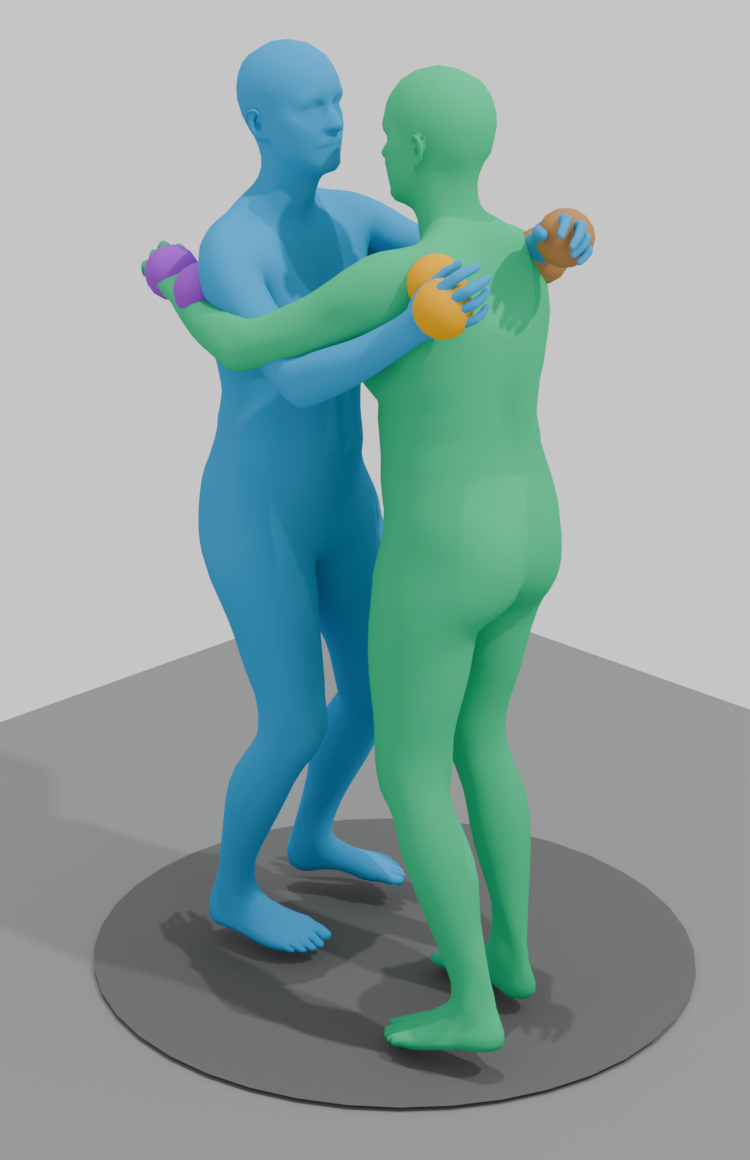}
      \subsubcaption{PPO} \label{subfig:hug4_up_mid_ppo}
    \end{minipage}\hfill
    \begin{minipage}[b]{0.32\linewidth}
      \centering
      \includegraphics[width=\linewidth]{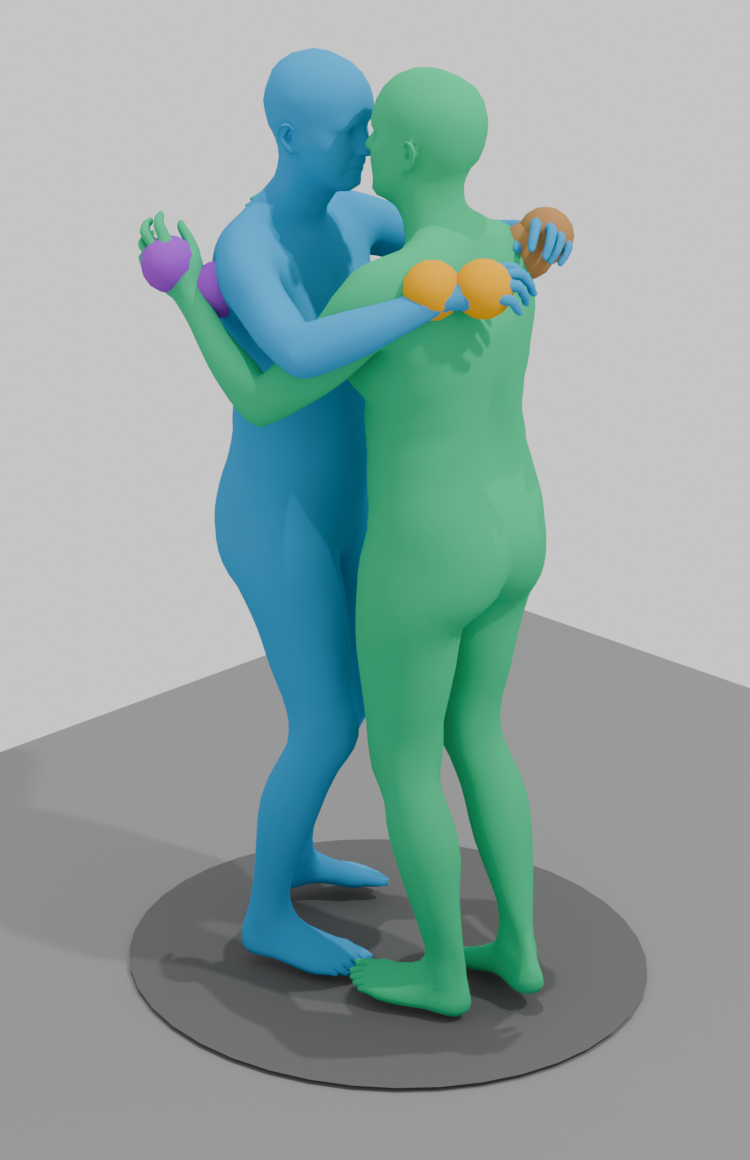}
      \subsubcaption{BC+PPO} \label{subfig:hug4_up_mid_bcppo}
    \end{minipage}
    \vspace{-1.5mm}
    \caption*{(h) \hugFourUM{} environment} 
    \label{fig:env_hug4_up_mid}
  \end{subfigure}
  \hfill
  \begin{subfigure}[b]{0.32\linewidth}
    \centering
    \phantomcaption 

    \begin{minipage}[b]{0.32\linewidth}
      \centering
      \includegraphics[width=\linewidth]{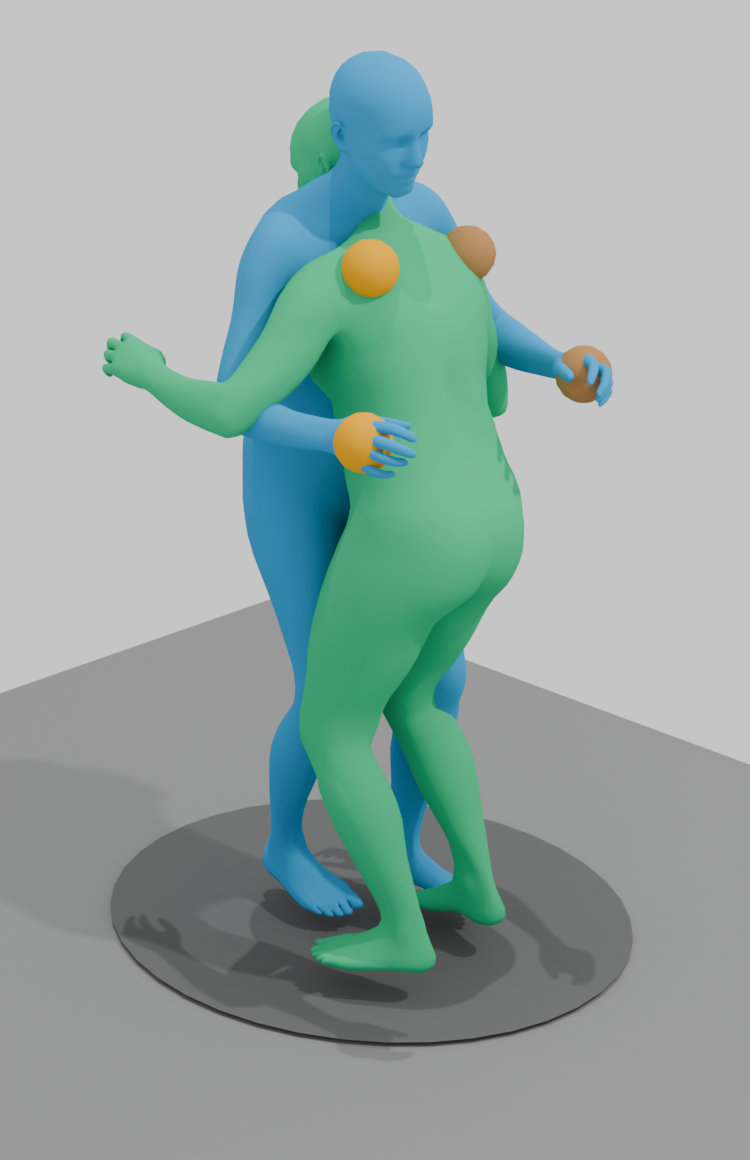}
      \subsubcaption{BC} \label{subfig:hug4_cross_bc}
    \end{minipage}\hfill
    \begin{minipage}[b]{0.32\linewidth}
      \centering
      \includegraphics[width=\linewidth]{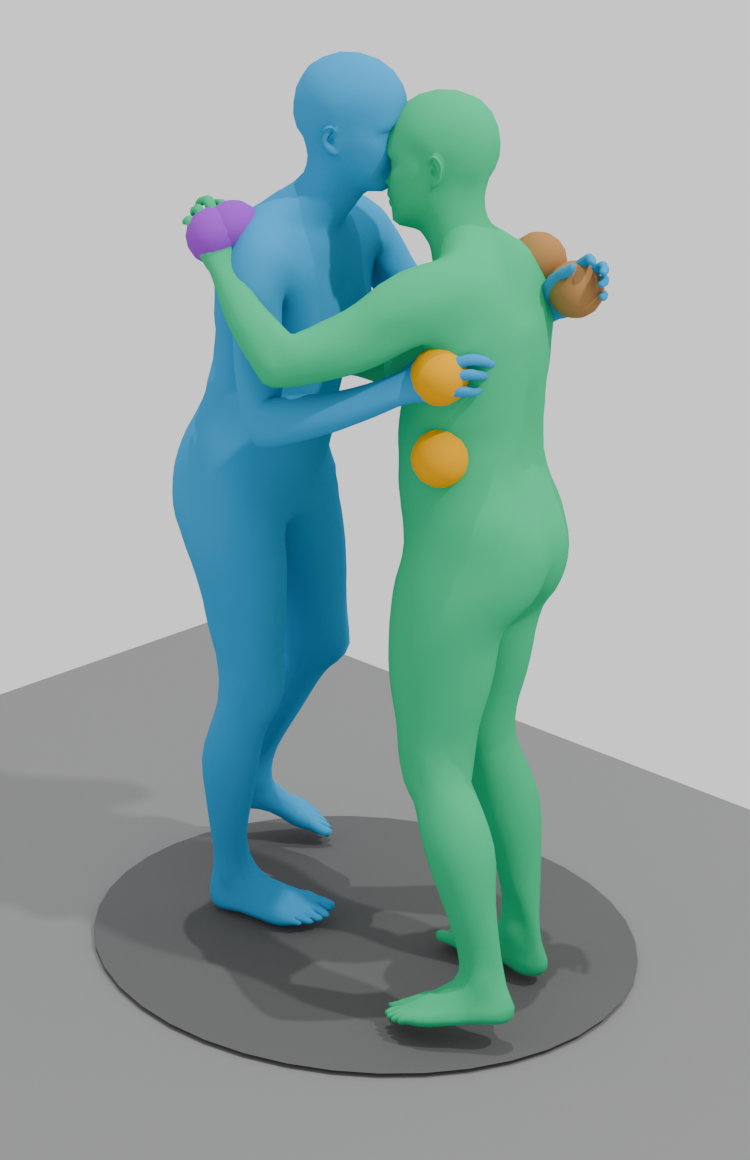}
      \subsubcaption{PPO} \label{subfig:hug4_cross_ppo}
    \end{minipage}\hfill
    \begin{minipage}[b]{0.32\linewidth}
      \centering
      \includegraphics[width=\linewidth]{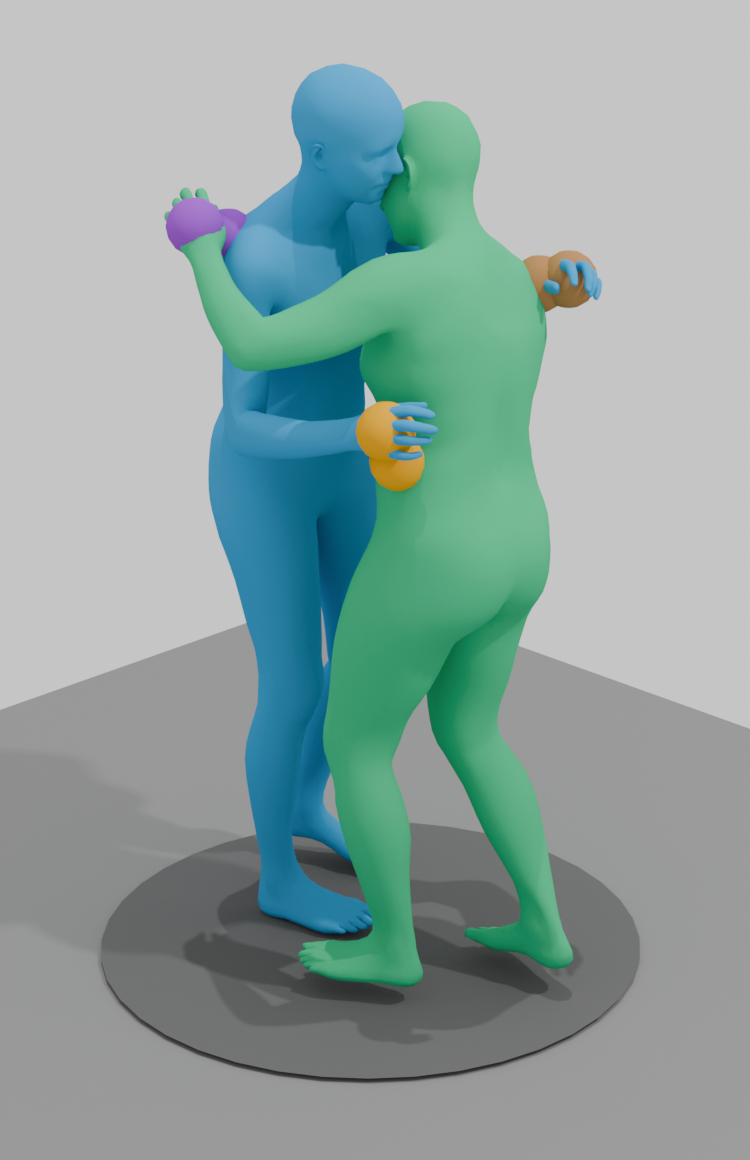}
      \subsubcaption{BC+PPO} \label{subfig:hug4_cross_bcppo}
    \end{minipage}
    \vspace{-1.5mm}
    \caption*{(i) \hugFourCross{} environment} 
    \label{fig:env_hug4_cross}
  \end{subfigure}

  \caption{\textbf{Qualitative comparison of baselines.} We compare the final poses for the three baselines (BC, PPO, BC+PPO) across all nine environments.}
  \label{fig:quals}
\end{figure}

\paragraph{Qualitative results.}
\reffig{fig:quals} illustrates contact alignment and body configurations across the nine tasks. 
BC rollouts exhibit inaccurate contacts and inter-agent penetration (e.g., \reffig{subfig:hug2_mid_bc}). 
The PPO examples include penetration and awkward poses (\reffig{subfig:hug4_low_mid_ppo}, \reffig{subfig:hug4_cross_ppo}), while BC+PPO produces coordinated contact configurations (\reffig{subfig:hug4_cross_bcppo}). 
In back-target tasks, the receiving agent raises its arms to let the partner pass underneath (\reffig{subfig:hug2_low_bcppo}, \reffig{subfig:hug2_cross_bcppo}). 
Videos of successful and failed interactions are available on our \href{https://www.lix.polytechnique.fr/vista/projects/2026_closeencounters_courant/}{webpage}\footnote{\url{https://www.lix.polytechnique.fr/vista/projects/2026_closeencounters_courant/}}, and analysis in appendix.


\subsection{Ablation study and sensitivity analysis}

\begin{figure}[t]
  \centering
  \begin{minipage}[t]{0.49\textwidth}
    \centering
    \setcounter{subfigure}{0}
      \begin{subfigure}[b]{0.48\textwidth}
        \centering
        \includegraphics[width=\textwidth]{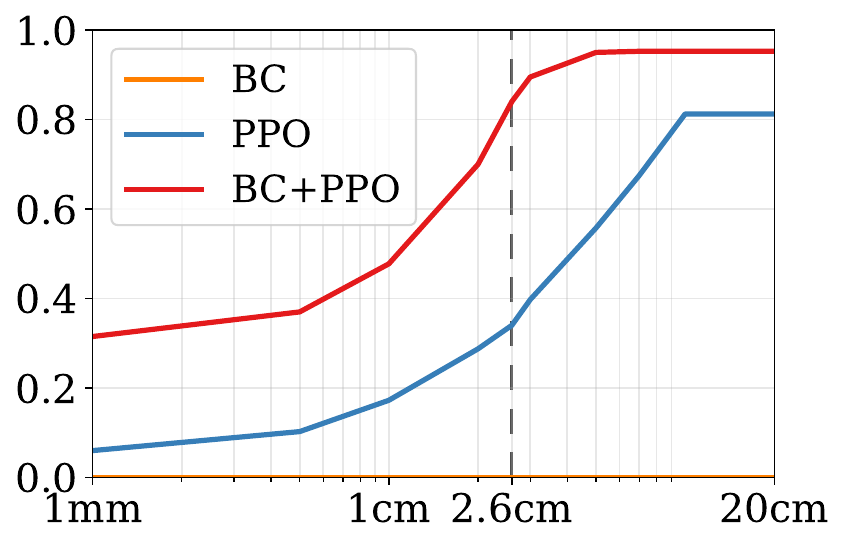}
        \caption{2-contacts}
        \label{fig:hug2_mid_margin}
      \end{subfigure}
      \hfill
      \begin{subfigure}[b]{0.48\textwidth}
        \centering
        \includegraphics[width=\textwidth]{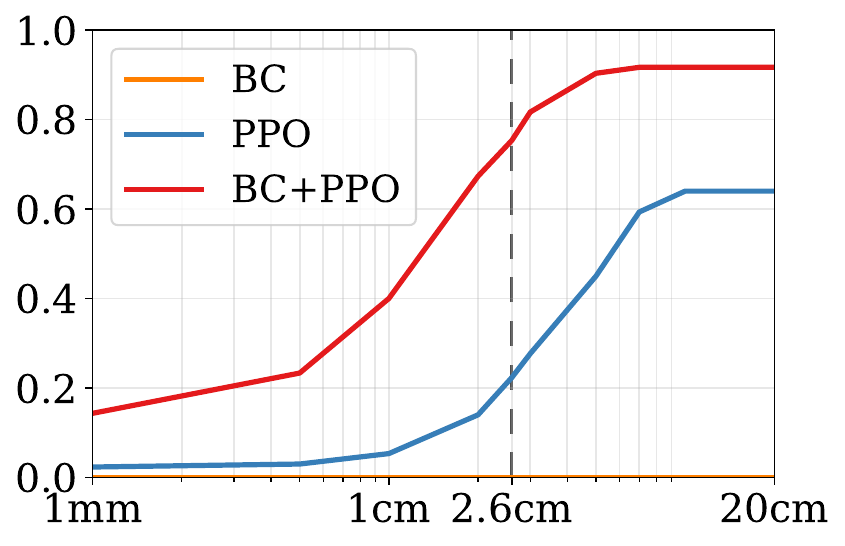}
        \caption{4-contacts}
        \label{fig:hug4_uplow_cross}
      \end{subfigure}
    \caption{{\textbf{Penetration tolerance \(\delta\) sensitivity.}}}
    \label{fig:margin}
  \end{minipage}
  \hfill
  \begin{minipage}[t]{0.49\textwidth}
    \centering
    \setcounter{subfigure}{0}
      \begin{subfigure}[b]{0.48\textwidth}
        \centering
        \includegraphics[width=\textwidth]{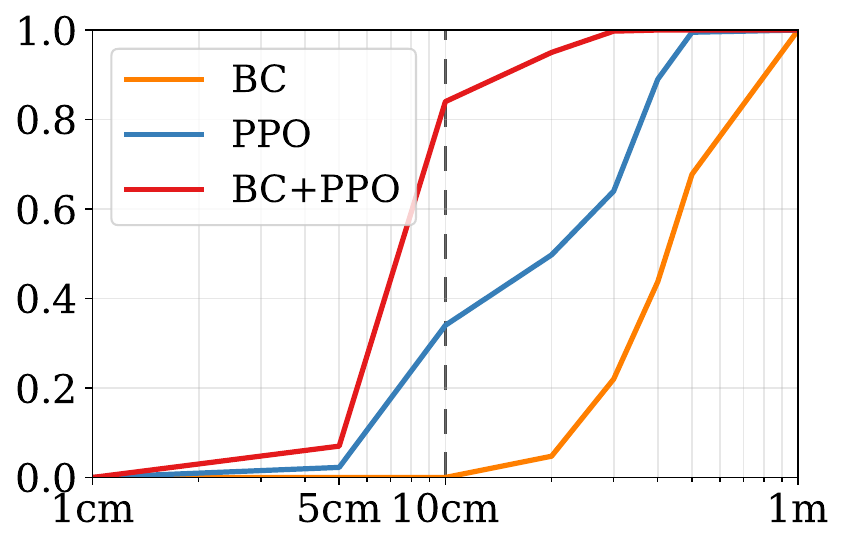}
        \caption{2-contacts}
        \label{fig:hug2_mid_threshold}
      \end{subfigure}
      \hfill
      \begin{subfigure}[b]{0.48\textwidth}
        \centering
        \includegraphics[width=\textwidth]{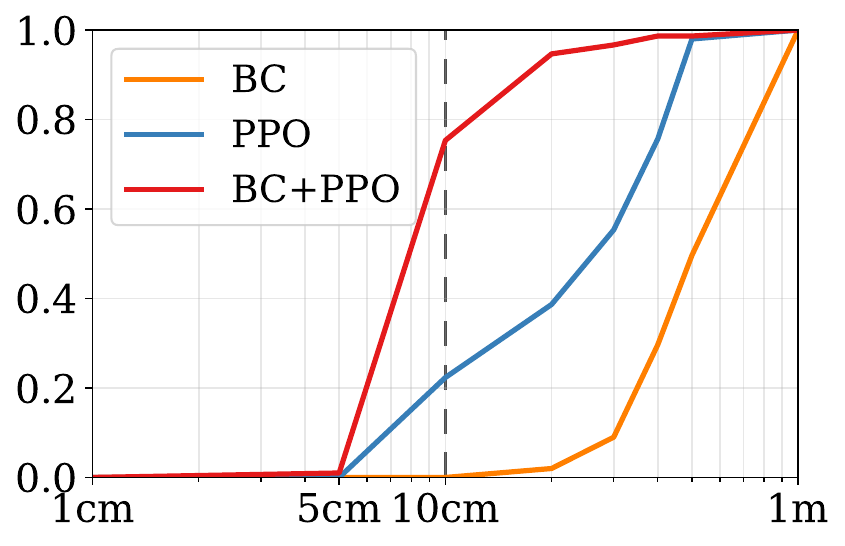}
        \caption{4-contacts}
        \label{fig:hug4_uplow_threshold}
      \end{subfigure}
    \caption{{\textbf{Distance threshold \(\tau\) sensitivity.}}}
    \label{fig:threshold}
  \end{minipage}
\end{figure}

We study the effects of the training configuration (\reftab{tab:unified}), partial visibility (\reftab{tab:sensors}), random initialization (\reftab{tab:inits}), as well as the sensitivity to penetration and distance tolerances (\reffig{fig:margin}, \reffig{fig:threshold}). 
Unless stated otherwise, these experiments use the unified BC+PPO policy.

\begin{table}[t]
\centering
\begin{minipage}[t]{\textwidth}
  \centering
  \raisebox{-\height}{\resizebox{\textwidth}{!}{\setlength{\tabcolsep}{4pt}
\begin{NiceTabular}{ll@{\hspace{5mm}} *{3}{c} c@{\hspace{2mm}} *{5}{c} c@{\hspace{2mm}} *{4}{c}}[colortbl-like]
\toprule
\multicolumn{2}{c}{\multirow{3}{*}{\textbf{Training}}}
& \multicolumn{3}{c}{\textbf{1-contact}} &
& \multicolumn{5}{c}{\textbf{2-contacts}} &
& \multicolumn{4}{c}{\textbf{4-contacts}} \\
\cmidrule(lr){3-5}
\cmidrule(lr){7-11}
\cmidrule(lr){13-16}
&
& \makebox[20pt]{H2H}
& \makebox[20pt]{H2B}
& \makebox[20pt]{\textbf{Avg.}}
&
& \makebox[20pt]{Low}
& \makebox[20pt]{Mid}
& \makebox[20pt]{Up}
& \makebox[20pt]{Cross}
& \makebox[20pt]{\textbf{Avg.}}
&
& \makebox[20pt]{Low}
& \makebox[20pt]{Up}
& \makebox[20pt]{Cross}
& \makebox[20pt]{\textbf{Avg.}} \\

\midrule

& Per-task
& 0.98$^{\pm 0.00}$ & 0.96$^{\pm 0.02}$ & 0.97$^{\pm 0.01}$ &
& 0.91$^{\pm 0.02}$ & 0.92$^{\pm 0.01}$ & 0.96$^{\pm 0.01}$ & 0.91$^{\pm 0.01}$ & 0.92$^{\pm 0.01}$ &
& 0.84$^{\pm 0.01}$ & 0.85$^{\pm 0.04}$ & 0.93$^{\pm 0.03}$ & 0.87$^{\pm 0.02}$ \\

& Independent
& 0.96$^{\pm 0.01}$ & 0.93$^{\pm 0.02}$ & 0.95$^{\pm 0.01}$ &
& 0.75$^{\pm 0.04}$ & 0.86$^{\pm 0.00}$ & 0.83$^{\pm 0.02}$ & 0.77$^{\pm 0.04}$ & 0.80$^{\pm 0.03}$ &
& 0.33$^{\pm 0.22}$ & 0.59$^{\pm 0.05}$ & 0.15$^{\pm 0.05}$ & 0.36$^{\pm 0.08}$ \\

\multirow{-4}{*}{\textbf{\rotatebox[origin=c]{90}{\small Success}}}
& Unified (ours)
& 0.95$^{\pm 0.01}$ & 0.94$^{\pm 0.01}$ & 0.94$^{\pm 0.01}$ &
& 0.78$^{\pm 0.04}$ & 0.87$^{\pm 0.01}$ & 0.87$^{\pm 0.05}$ & 0.76$^{\pm 0.02}$ & 0.82$^{\pm 0.02}$ &
& 0.71$^{\pm 0.04}$ & 0.60$^{\pm 0.16}$ & 0.76$^{\pm 0.02}$ & 0.69$^{\pm 0.07}$ \\

\addlinespace
\midrule
\addlinespace

& Per-task
& 5.58$^{\pm 0.01}$ & 5.47$^{\pm 0.09}$ & 5.53$^{\pm 0.05}$ &
& 5.12$^{\pm 0.05}$ & 5.35$^{\pm 0.05}$ & 5.63$^{\pm 0.04}$ & 5.21$^{\pm 0.04}$ & 5.33$^{\pm 0.03}$ &
& 4.92$^{\pm 0.02}$ & 5.15$^{\pm 0.13}$ & 5.26$^{\pm 0.10}$ & 5.11$^{\pm 0.06}$ \\

& Independent
& 5.37$^{\pm 0.07}$ & 5.34$^{\pm 0.04}$ & 5.35$^{\pm 0.04}$ &
& 4.61$^{\pm 0.14}$ & 5.15$^{\pm 0.01}$ & 5.12$^{\pm 0.08}$ & 4.75$^{\pm 0.15}$ & 4.91$^{\pm 0.09}$ &
& 3.26$^{\pm 0.70}$ & 4.31$^{\pm 0.17}$ & 2.72$^{\pm 0.14}$ & 3.43$^{\pm 0.24}$ \\

\multirow{-4}{*}{\textbf{\rotatebox[origin=c]{90}{\small Returns}}}
& Unified (ours)
& 5.34$^{\pm 0.03}$ & 5.36$^{\pm 0.04}$ & 5.35$^{\pm 0.01}$ &
& 4.70$^{\pm 0.13}$ & 5.18$^{\pm 0.04}$ & 5.24$^{\pm 0.17}$ & 4.71$^{\pm 0.06}$ & 4.96$^{\pm 0.08}$ &
& 4.49$^{\pm 0.11}$ & 4.32$^{\pm 0.51}$ & 4.69$^{\pm 0.07}$ & 4.50$^{\pm 0.23}$ \\

\bottomrule
\end{NiceTabular}

}}
\end{minipage}
\hfill
\begin{minipage}[t]{\textwidth}
  \vspace{4pt}
    \captionof{table}{\textbf{Influence of training config}.
    \emph{Per-task}: one policy per task;  \emph{Independent}: no parameter sharing~\citep{MAPPO}; \emph{Unified (ours)}: single shared policy. Mean$^{\pm\text{std}}$ over 3 training seeds.
    }
  \label{tab:unified}
\end{minipage}

  \vspace{2pt}
  \begin{minipage}[c]{0.72\textwidth}
    \centering
    \scriptsize
\setlength{\tabcolsep}{2.5pt}
\begin{tabular}{@{}l@{\hskip 6pt}rrrrrr@{}}
\toprule
\multirow{2}{*}{\textbf{Visibility}}
& \multicolumn{2}{c}{\textbf{1-contact}} & \multicolumn{2}{c}{\textbf{2-contacts}} & \multicolumn{2}{c}{\textbf{4-contacts}} \\
\cmidrule(lr){2-3} \cmidrule(lr){4-5} \cmidrule(l){6-7}
& Succ. & Ret. & Succ. & Ret. & Succ. & Ret. \\
\midrule
Full    & 0.97$^{\pm 0.01}$ & 5.42$^{\pm 0.02}$ & 0.87$^{\pm 0.02}$ & 5.13$^{\pm 0.08}$ & 0.74$^{\pm 0.14}$ & 4.67$^{\pm 0.44}$ \\
Partial (ours) & 0.94$^{\pm 0.01}$ & 5.35$^{\pm 0.01}$ & 0.82$^{\pm 0.02}$ & 4.96$^{\pm 0.08}$ & 0.69$^{\pm 0.07}$ & 4.50$^{\pm 0.23}$ \\
\bottomrule
\end{tabular}

  \end{minipage}
  \hfill
  \begin{minipage}[c]{0.26\textwidth}
    \raggedright\captionof{table}{\textbf{Influence of partial visibility.} Mean$^{\pm\text{std}}$ over 3 seeds.}
    \label{tab:sensors}
  \end{minipage}

  \vspace{6pt}
  \begin{minipage}[c]{0.72\textwidth}
    \centering
    \scriptsize
\setlength{\tabcolsep}{2.5pt}
\begin{tabular}{@{}c@{\hskip 3pt}c@{\hskip 3pt}c@{\hskip 6pt}rrrrrr@{}}
\toprule
\multirow{2}{*}{\textbf{Arms}} & \multirow{2}{*}{\textbf{Orient.}} & \multirow{2}{*}{\textbf{Shapes}}
& \multicolumn{2}{c}{\textbf{1-contact}} & \multicolumn{2}{c}{\textbf{2-contacts}} & \multicolumn{2}{c}{\textbf{4-contacts}} \\
\cmidrule(lr){4-5} \cmidrule(lr){6-7} \cmidrule(l){8-9}
& & & Succ. & Ret. & Succ. & Ret. & Succ. & Ret. \\
\midrule
   - & - & - & 0.99$^{\pm 0.01}$ & 5.58$^{\pm 0.03}$ & 0.96$^{\pm 0.01}$ & 5.51$^{\pm 0.04}$ & 0.95$^{\pm 0.02}$ & 5.42 $^{\pm 0.07}$ \\
\cmark & - & - & 0.98$^{\pm 0.01}$ & 5.57$^{\pm 0.04}$ & 0.95$^{\pm 0.01}$ & 5.46$^{\pm 0.06}$ & 0.93$^{\pm 0.02}$ & 5.35$^{\pm 0.04}$ \\
   - & \cmark & - & 0.99$^{\pm 0.01}$ & 5.58$^{\pm 0.01}$ & 0.95$^{\pm 0.01}$ & 	5.47$^{\pm 0.04}$ & 0.74$^{\pm 0.07}$ & 4.74$^{\pm 0.27}$ \\
   - & - & \cmark & 0.96$^{\pm 0.04}$ & 5.44$^{\pm 0.11}$ & 0.89$^{\pm 0.02}$ & 5.21$^{\pm 0.06}$ & 0.83$^{\pm 0.03}$ & 4.99$^{\pm 0.10}$ \\
\cmark & \cmark & \cmark & 0.94$^{\pm 0.01}$ & 5.35$^{\pm 0.01}$ & 0.82$^{\pm 0.02}$ & 4.96$^{\pm 0.08}$ & 0.69$^{\pm 0.07}$ & 4.50$^{\pm 0.23}$ \\
\bottomrule
\end{tabular}

  \end{minipage}
  \hfill
  \begin{minipage}[c]{0.26\textwidth}
    \raggedright\captionof{table}{\textbf{Influence of random initialization.} Mean$^{\pm\text{std}}$ over 3 seeds.}
    \label{tab:inits}
  \end{minipage}
\end{table}

\paragraph{Influence of training configuration.}
\reftab{tab:unified} separates two choices: unified model across tasks (\emph{Per-task}), and parameter sharing across agents~\citep{MAPPO} (\emph{Independent}, with separate networks for each agent). 
One unified policy achieves $94\%$, $82\%$, and $69\%$ success across the three task groups, compared with $97\%$, $92\%$, and $87\%$ for task-specific policies. While the unified policy shows a small decrease in performance compared to the task-specific policies, it has the advantage of covering all nine interactions with a single policy. It is also more training-efficient, as only one model needs to be trained instead of a separate model for each task.
The unified policy achieves comparable or better performance than the independent policy, with similar success on 1-contact tasks ($0.94$ vs. $0.95$) and higher success on 2-contact ($0.82$ vs. $0.80$) and 4-contact tasks ($0.69$ vs. $0.36$). 
This suggests that parameter sharing is beneficial, as the shared network can learn from samples across all task groups, effectively providing roughly twice as much training data per network compared to the independently trained policies.

\paragraph{Influence of partial visibility.}
\reftab{tab:sensors} compares full and partial visibility of partner markers, with success rates of $97\%$, $87\%$, and $74\%$ for full observations versus $94\%$, $82\%$, and $69\%$ for partial observations on 1-, 2-, and 4-contact tasks, respectively. 
This small performance drop under partial visibility suggests that the agent can infer the locations of unseen markers from the visible ones, remaining robust to random variations in partner shape.

\paragraph{Influence of environment random initialization.}
To analyze sensitivity to the initialization factors described in \refsec{sec:method}, we selectively enable arm, orientation, and body-shape variation and report results in \reftab{tab:inits}. 
Comparing deterministic initialization with the fully varying setting (row 1 vs. row 5), success decreases from $99\%$ to $94\%$ for 1-contact tasks  and from $96\%$ to $69\%$ for 4-contact tasks. The larger drop for multi-contact tasks shows that coordinating several contacts becomes more challenging when the starting configurations vary.
The individual factors have different effects on performance. On 2-contact tasks, arm variation alone gives $95\%$ success, orientation variation gives $95\%$, and shape variation gives $89\%$. It shows that orientation and shape variations have a larger impact, while arm variation has a smaller effect. 
When all factors are enabled, the policy achieves $82\%$ success on 2-contact tasks, showing that the effects are not additive and that combining all variations leads to an even larger performance drop.

\paragraph{Influence of penetration tolerance \(\delta\) and distance threshold \(\tau\).}
\reffig{fig:margin} and \reffig{fig:threshold} show averaged success on 2- and 4-contact tasks as the penetration and contact-distance tolerances vary, respectively, while keeping the other criterion fixed at its default ($10$~cm and $2.6$~cm, dashed lines). These results illustrate the sensitivity of success to the two contact criteria.
As the penetration tolerance is tightened, success decreases gradually. 
At $1$~mm, BC+PPO retains $31\%$ and $14\%$ success on 2- and 4-contact tasks, compared with $6\%$ and $2\%$ for PPO. 
With a relaxed tolerance, BC+PPO saturates at about $95\%$ and $92\%$ beyond ${\sim}5$~cm, while PPO plateaus at $81\%$ and $64\%$. BC never succeeds and therefore remains at $0\%$ across the tested penetration tolerances. 
For all methods, once the success rate plateaus as the penetration tolerance is relaxed, the remaining failures are due to missed contacts rather than penetration.
Varying the contact-distance threshold has a stronger effect on BC+PPO. Its success increases sharply between $5$ and $10$~cm and exceeds $95\%$ at $20$~cm, suggesting that many failures at the default threshold correspond to near misses. 
PPO requires approximately $50$~cm to reach a similar success level, while BC remains below $5\%$ up to $20$~cm and reaches $50\%$ only around $40$--$50$~cm. The advantage of BC+PPO over BC is therefore maintained across all tested thresholds below $1$~m, reaching $90$ and $93$ percentage points at $20$~cm.

\section{Limitations}
Our setting isolates geometric contact coordination with kinematic bodies and structured marker observations. It does not model contact forces, balance, or image-based perception. Connecting these policies to physics-based control~\citep{shibata2026learning}, visual sensing~\citep{wu2026perceptivehumanoidparkourchaining}, and robot embodiments~\citep{chen2026rhythm} is an important next step. The present tasks also focus on individual touches and embraces; longer assistive routines require composing such behaviors with higher-level goals~\citep{sferrazza2024humanoidbench}. Remaining failures include missed contacts and interpenetration. Our current policy is unimodal, and constructing the demonstration dataset requires rejection of unsuccessful planner trajectories. More expressive policies~\citep{chi2023diffusionpolicy} and methods that use imperfect demonstrations~\citep{yang2023hypo,wagenmaker2025posterior,zhou2025efficient} could broaden the behaviors learned from our currently curated planner dataset.

\section{Conclusion}
We study close-contact interaction as cooperative control from partial egocentric observations. A shared motion latent space connects centralized planning to a single contact-conditioned policy used by both agents across nine tasks. Synthetic demonstrations provide an initialization, and online RL substantially improves success over behavior cloning. This setting isolates coordination requirements relevant to agents interacting with independently moving partners, including robots assisting people, while enabling controlled study of contact geometry, perception, and body variation.

\section*{Acknowledgments}

This work was supported by Hi! PARIS and the ANR/France 2030 program (ANR-23-IACL-0005, \url{https://doi.org/10.67599/ANR-23-IACL-0005}).

This project was granted access to the IDRIS High-Performance Computing (HPC) resources under the allocation 2025-AD011013951R3 made by GENCI.

We sincerely thank Nicolas Dufour and Ilija Radosavovic for their meticulous proofreading and Binglun Wang for the insightful discussions that contributed to this work.

\clearpage

\bibliographystyle{iclr2027_conference}
\bibliography{main,references}

\newpage
\appendix

\startcontents[sections]
\printcontents[sections]{l}{1}{\setcounter{tocdepth}{3}}

\setcounter{section}{0}
\renewcommand{\thesection}{\Alph{section}}
\section{AI use statement}
In this work, we used generative AI tools to assist with coding, writing, and the review of related work. These tools were used to support the research process, including code development and debugging, language editing, and identifying and organizing relevant literature. All AI-assisted outputs were reviewed and verified by the authors, who remain fully responsible for the content, correctness, and originality of the paper.
\section{Detailed method}
\subsection{Detailed rewards}

For each agent $i$ , we decompose the reward into an \emph{interaction} component $r^c$, and a \emph{per-agent} component $r^i$:
\begin{equation}
r
=
\underbrace{
\lambda_{\mathrm{goal}} r_{\mathrm{goal}}
+ \lambda_{\mathrm{pen}} r_{\mathrm{pen}}
+ \lambda_{\mathrm{dist}} r_{\mathrm{dist}}
+ \lambda_{\mathrm{face}} r^i_{\mathrm{face} }
}_{r^c}
+ \underbrace{
\lambda_{\mathrm{floor}} r^i_{\mathrm{floor}}
+ \lambda_{\mathrm{skate}} r^i_{\mathrm{skate}}
+ \lambda_{\mathrm{up}} r^i_{\mathrm{up} }
}_{r^i} ,
\label{supp:eq:rewards}
\end{equation}
where each $\lambda$ denotes a scalar weight, as detailed in \reftab{tab:rewards}.

\paragraph{Interaction rewards.}
To encourage agents to orient toward each other and avoid turning away, we define a facing reward based on their body orientations. Let $\mathbf{R}^i_z \in \mathbb{R}^2$ denote the normalized horizontal body orientation of agent $i$, computed from torso joints and projected onto the ground plane. The facing reward is defined as
\begin{equation}
r_{\text{face}} =
\frac{1}{2}
\left(
1 - \mathbf{R}_z^1{}^\top \mathbf{R}_z^2
\right),
\end{equation}

To encourage agents to reach their respective targets, we define a distance-based shaping reward. Let $\mathbf{X}^i_t \in \mathbb{R}^{M\times3}$ denote the target markers of agent $i$ at time $t$. The distance reward is defined as:
\begin{equation}
r_{\text{dist}} =
\left\| \mathbf{X}^1_{t-1} - \mathbf{X}^2_{t-1} \right\|_2 -
\left\| \mathbf{X}^1_t - \mathbf{X}^2_t \right\|_2.
\end{equation}

To discourage interpenetration between agents, we use a signed distance field (SDF) formulation. 
Let $\phi^i$ be the SDF of the body of agent $i$, and $m^j_k$ a marker of the partner agent $j$. We define the penetration penalty given a penetration margin $\delta$ as:
\begin{equation}
r_{\text{pen}} =
- \sum_{i \neq j \in {1, 2}} \sum_{k=1}^{M}
\mathrm{softplus}\!\left(\alpha (\delta - \phi^i(m^j_k) )\right).
\end{equation}
where $\alpha$ controls the penalty sharpness.

Finally, we define a success indicator that captures task completion, requiring all $N$ target pairs to be simultaneously within $\tau$ and the absence of interpenetration deeper than $\delta$ at any time since the start of the episode:
\begin{equation}
r_{\text{goal}} =
\mathbb{I}\left[
\max_{n \le N} \left\| m^1_{n,t} - m^2_{n,t} \right\|_2 < \tau
\;\land\;
\min_{1 \le k \le V} \mathbf{P}_k > \delta
\right],
\end{equation}
with $\mathbf{P}_k = \min_{t' \le t} \min \left( \phi^1\!\left(v^2_{k,t'}\right), \phi^2\!\left(v^1_{k,t'}\right) \right)$ the running minimum signed distance of vertex $k$ of either agent's mesh to the partner body, and $V$ the number of mesh vertices.

\paragraph{Per-agent rewards.}
To discourage unrealistic foot motion, we define a foot-skating penalty using a velocity threshold $\tau_{\text{skate}}$. Let $F$ denote the set of foot markers. For a marker $\mathbf{x} \in F$, we denote its height by $\mathbf{x}_z \in \mathbb{R}$ and its velocity by $\mathbf{v} \in \mathbb{R}$. The skating reward is defined as:
\begin{equation}
r_{\text{skate}} = \exp\left(-\max\left(0, \min_{\mathbf{v} \in F} \mathbf{v} - \tau_{\text{skate}}\right)\right).
\end{equation}
We further penalize floor contact violations, including both penetration and floating, based on a height threshold $\tau_{\text{floor}}$:
\begin{equation}
r_{\text{floor}} = \exp\left(-\max\left(0, \min_{\mathbf{x} \in F} \mathbf{x}_z - \tau_{\text{floor}}\right)\right).
\end{equation}

To encourage agents to stand upright and avoid bending to reach a target, we define a upright reward based on their spine orientation. Let $\mathbf{e}_z \in \mathbb{R}^3$ be the world up-axis. Let $\mathbf{j}_{\text{pelvis}}, \mathbf{j}_{\text{head}} \in \mathbb{R}^3$ denote the pelvis and head joints of the agent. The upright reward is defined as
\begin{equation}
\mathbf{r}_{\text{up}}
= \frac{\mathbf{j}_{\text{head}} - \mathbf{j}_{\text{pelvis}}}
{\left\|\mathbf{j}_{\text{head}} - \mathbf{j}_{\text{pelvis}}\right\|_2}
\cdot
\mathbf{e}_z
\end{equation}

We detail all values of each reward parameter in Table~\ref{tab:rewards}.

\begin{table}[ht]
  \centering
    \begin{tabular}{llr}
    \toprule
    \textbf{Parameter} & \textbf{Symbol} & \textbf{Value} \\
    \midrule
    Foot skating reward coefficient & $\lambda_{\text{skate}}$ & 0.20 \\
    Floor reward coefficient        & $\lambda_{\text{floor}}$ & 0.20 \\
    Facing reward coefficient       & $\lambda_{\text{face}}$  & 0.10 \\
    Upright reward coefficient      & $\lambda_{\text{up}}$    & 0.50 \\
    Distance reward coefficient     & $\lambda_{\text{dist}}$  & 6.00 \\
    Penetration reward coefficient  & $\lambda_{\text{pen}}$   & 0.30 \\
    Goal reward coefficient         & $\lambda_{\text{goal}}$  & 3.00 \\
    \\
    Foot skating velocity threshold & $\tau_{\text{skate}}$    & 0.075 \\
    Floor height threshold          & $\tau_{\text{floor}}$    & 0.050 \\
    Penetration threshold           & $\delta$      & -0.026 \\
    Goal distance threshold         & $\tau$     & 0.100 \\
    Penetration sensitivity         & $\alpha$                 & 40 \\
    \bottomrule
    \end{tabular}
  \caption{\textbf{Reward parameters}.}
  \label{tab:rewards}
\end{table}

\paragraph{Differentiable formulation.}
The geometric contact and penetration costs support differentiation through the motion decoder and mesh construction. In practice, we replace $\max$ and $\min$ operators with smooth softmax variants, and compute signed distances using \textit{Kaolin}~\citep{jatavallabhula2019kaolin}. The binary success indicator is distinct from these smooth costs. 

\subsection{SDF calculation}

We compute SDFs between the two meshes using \textit{kaolin}~\citep{jatavallabhula2019kaolin}. Since SMPL meshes contain 6,890 vertices~\citep{loper2015smpl} and SDF computation is required at every timestep for both agents, this operation is computationally expensive. To reduce overhead, we compute SDFs on a decimated SMPL mesh provided by MeshTransformer~\citep{lin2021end}, reducing the vertex count to 431 while maintaining a good trade-off between efficiency and accuracy.
\section{Detailed experiments}
\subsection{Detailed architecture.}

\begin{figure}[t]
  \centering
  \begin{minipage}[c]{0.55\linewidth}
    \centering
    \begin{subfigure}{\linewidth}
      \centering
      \includegraphics[width=\linewidth]{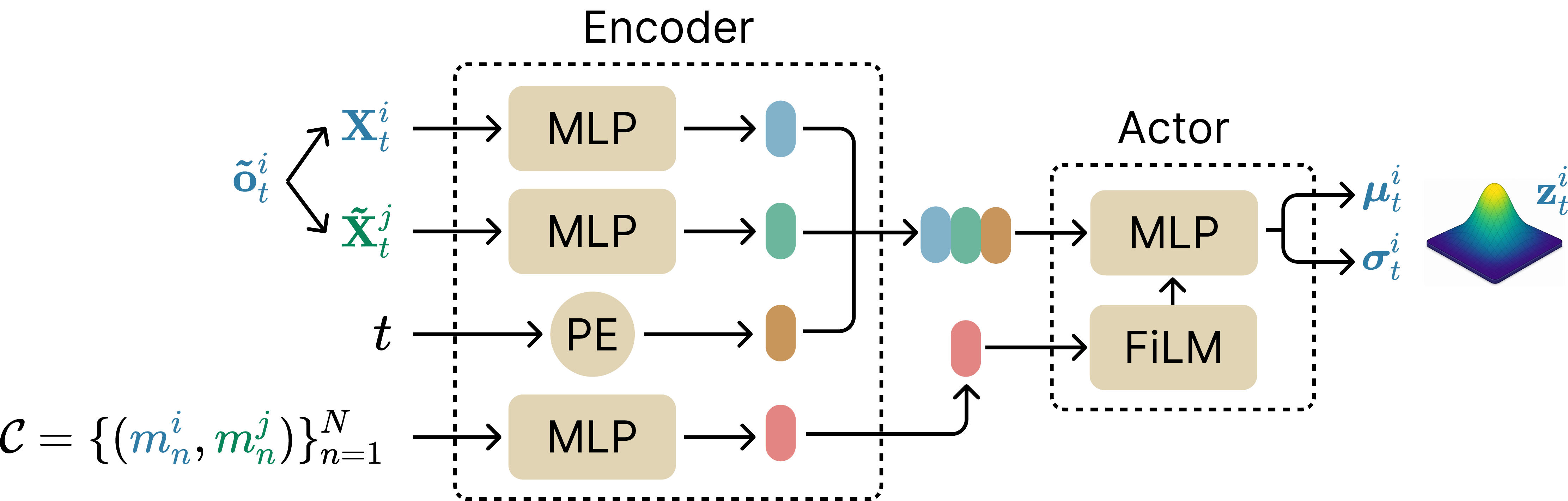}
      \caption{Actor architecture.}
      \label{fig:actor}
    \end{subfigure}

    \vspace{1em} 

    \begin{subfigure}{\linewidth}
      \centering
      \includegraphics[width=\linewidth]{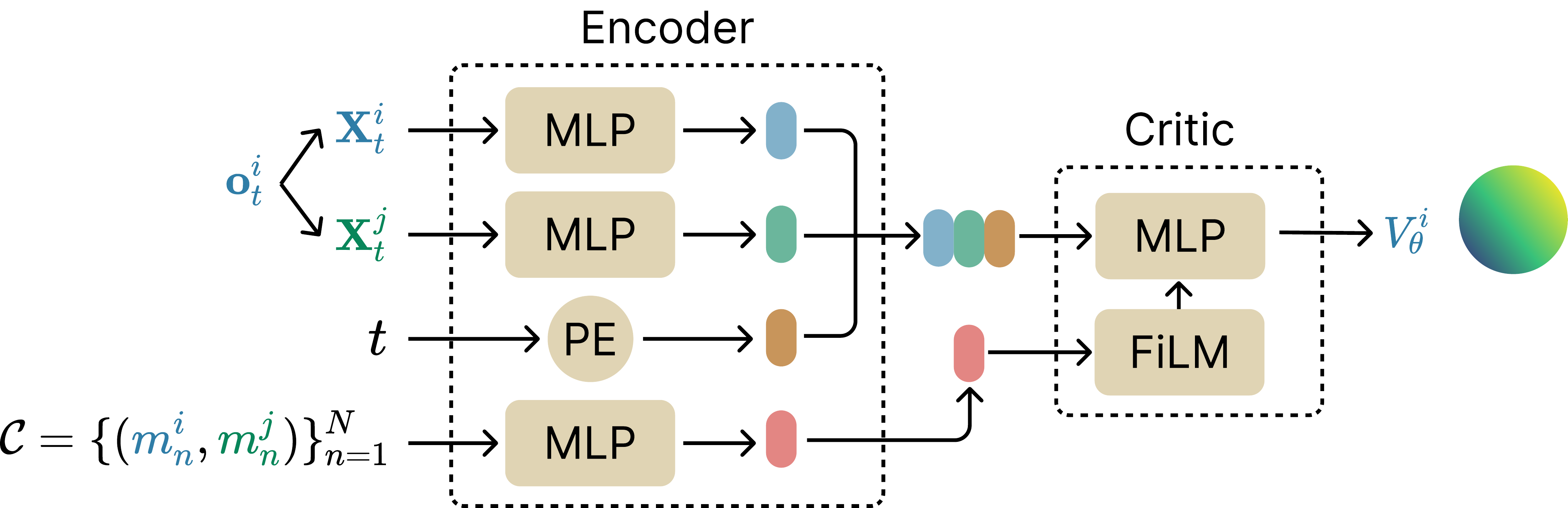}
      \caption{Critic architecture.}
      \label{fig:critic}
    \end{subfigure}
  \end{minipage}\hfill
  \begin{minipage}[c]{0.40\linewidth}
    \centering
      \resizebox{\linewidth}{!}{
  \begin{tabular}{lr}
    \toprule
    \textbf{Parameter} & \textbf{Value} \\
    \midrule
    \multicolumn{2}{l}{\textit{PPO}} \\
    Learning rate                  & $1 \times 10^{-4}$ \\
    Batch size                     & 2048 \\
    Buffer size                    & 8208 \\
    Step per collect               & 8208 \\
    Repeat per collect             &  10 \\
    Discount factor                & 0.99 \\
    GAE coefficient                & 0.95 \\
    PPO clipping range             & 0.20 \\
    Value function coefficient     & 1.0 \\
    Entropy coefficient            & 0.0 \\
    Max gradient norm              & 10 \\
    KL early-stopping threshold    & 0.004 \\
    Environment steps              & 16.4M \\
    \midrule
    \multicolumn{2}{l}{\textit{Behavior cloning}} \\
    Demonstrations                 & $9 \times 500$ \\
    Held-out episodes              & 100 \\
    Epochs                         & 30 \\
    Batch size                     & 128 \\
    \bottomrule
  \end{tabular}}
  \captionof{table}{\textbf{Training hyperparameters.}}
  \label{tab:ppo_hparams}

  \end{minipage}
\end{figure}

\textbf{Parameter sharing and asymmetric critic.} A single network is shared by both agents and all tasks following MAPPO~\citep{MAPPO}; agents differ only through their own observations and goals (their own target markers and those of their partner). Execution remains decentralized, as each agent acts from its own egocentric observation.
The critic, used only during training, has its own encoder that receives the partner's full marker set instead of the visible subset~\citep{pinto2018asymmetric}.

\paragraph{Actor-critic network.}
\reffig{fig:actor} and \reffig{fig:critic} show the actor and critic. They have separate observation encoders: each encodes the agent's own markers and partner markers using MLPs, together with a positional encoding of timestep $t$. The actor receives visible partner markers, while the critic receives the full partner marker set during training~\citep{pinto2018asymmetric}. Each network's parameters are shared across agents and tasks~\cite{MAPPO}. The resulting features and contact-goal code feed the corresponding prediction head.

The actor predicts the mean and standard deviation $(\boldsymbol{\mu}_t^i, \boldsymbol{\sigma}_t^i)$ of a Gaussian distribution, from which a latent action vector $\mathbf{z}_t^i$ is sampled. The sampled latent is then passed through a $\tanh$ to constrain the action range.

\textbf{Goal encoder.} The policy is conditioned on the target contacts $\mathcal{C}$ of the current task, given only as marker identities. Each target pair $(m_n^i, m_n^j)$ is turned into a token by concatenating learned $32$-dimensional embeddings of its two marker indices, taken from a single embedding table shared by both sides. Tokens are encoded by a shared MLP, mean-pooled and linearly projected into a $512$-dimensional goal code. Tasks with fewer than $N=4$ pairs are padded by repeating their pairs, which leaves the pooled code and the reward unchanged. The goal code modulates every residual block of the actor and critic heads with FiLM~\citep{perez2018film}.

\paragraph{Multi-task training.} We train a single model on the nine tasks of~\reffig{fig:envs}. At every episode, a task $k$ is drawn with probability proportional to $(1-\hat{s}_k)+0.1$, where $\hat{s}_k$ is an exponential moving average of its success rate (decay $0.98$), and the share of any task is capped at $15\%$. This focuses training on the tasks that still fail, while solved tasks are still sampled often enough to detect regressions. Behavior cloning uses $500$ demonstrations per task ($4{,}500$ in total), pretraining for $30$ epochs; $100$ held-out episodes are used to select the pretrained checkpoint.

\paragraph{Causal VAE decoder.}
We decode predicted latent actions into SMPL parameters using a causal VAE decoder pretrained on the HumanML3D motion dataset~\citep{guo2022humanml3d}. We build on the 1D convolutional VQ-VAE architecture of MotionGPT~\citep{jiang2023motiongpt} and T2M-GPT~\citep{zhang2023t2mgpt}, adapting it in two ways: (i) we replace vector quantization with a continuous VAE to enable a fully differentiable pipeline (notably for the trajectory-optimization pipeline), and (ii) we enforce causality in the decoder to ensure that, during rollout, predictions depend only on past and current latent actions. This is achieved by using left padding only in temporal convolutions, preventing access to future timesteps. The latent action dimension is $128$.

We use the SMPL $199$-dimensional feature representation of~\citet{petrovich2024stmc,courant2025pulpmotion}, which includes the pelvis $Z$ (up) coordinate, pelvis linear velocities, angular velocity around the $Z$ axis, the first 22 SMPL~\citep{loper2015smpl} joint rotations (in 6D representation~\citep{zhou2019continuity}), and the corresponding 22 joint positions (excluding the pelvis).

\paragraph{PPO traing hyperparameters.}
For online policy training, we use PPO~\citep{schulman2017ppo}, we provide training hyperparameters in~\reftab{tab:ppo_hparams}.

\subsection{Detailed environments}

\begin{figure}[!t]
  \centering
  \setlength{\textfloatsep}{1pt}
  
  \begin{subfigure}[b]{0.30\linewidth}
    \centering
    \includegraphics[width=\linewidth]{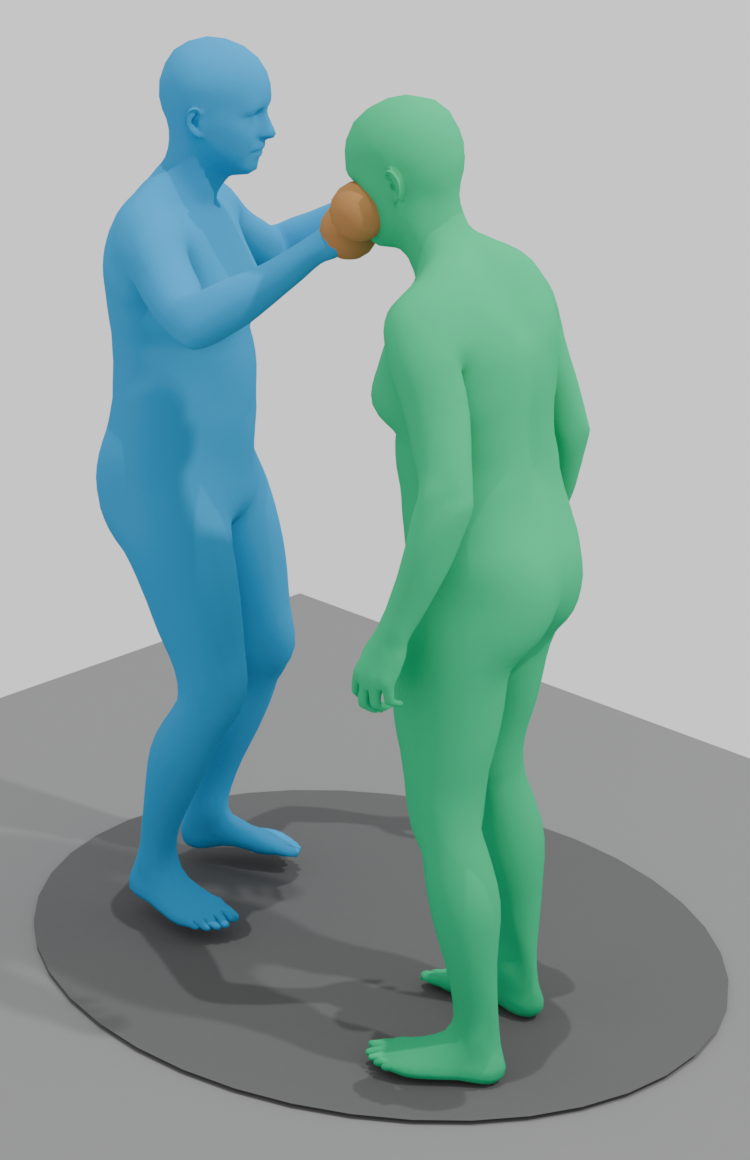}
    \vspace{-4.5mm}
    \caption{H2H} \label{subfig:env_h2h}
  \end{subfigure}\hspace{0.5mm}
  \begin{subfigure}[b]{0.30\linewidth}
    \centering
    \includegraphics[width=\linewidth]{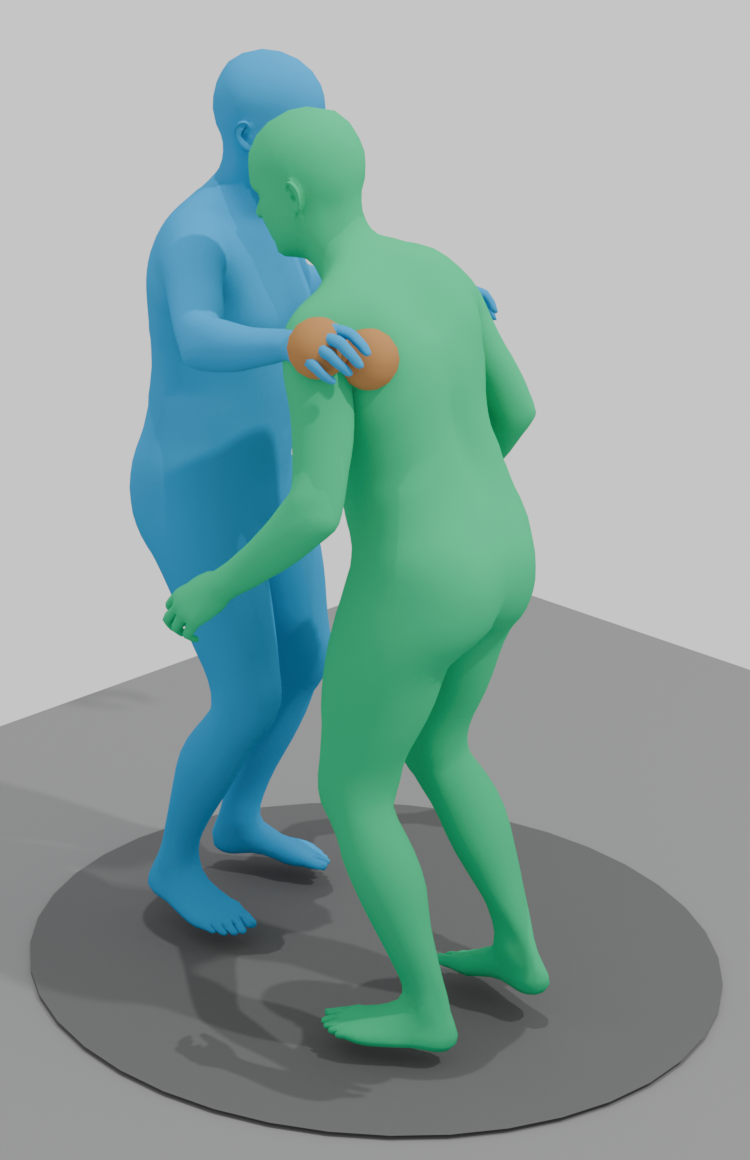}
    \vspace{-4.5mm}
    \caption{H2B} \label{subfig:env_h2b}
  \end{subfigure}\hspace{0.5mm}
  \begin{subfigure}[b]{0.30\linewidth}
    \centering
    \includegraphics[width=\linewidth]{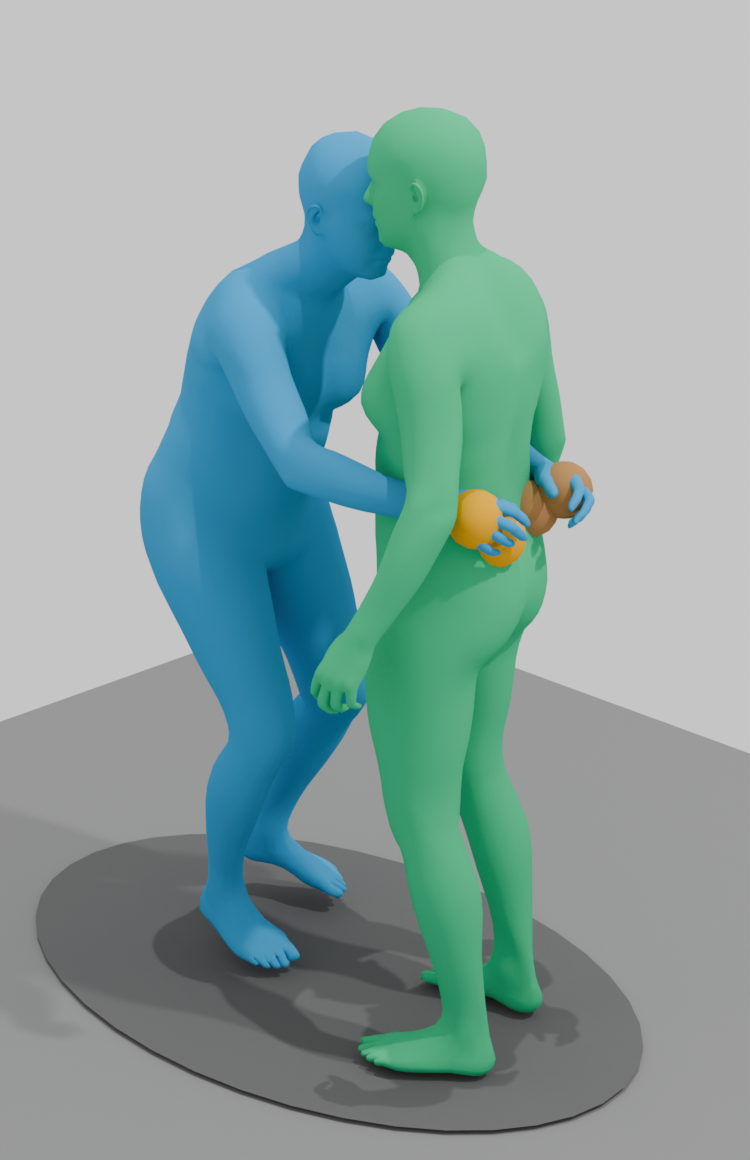}
    \vspace{-4.5mm}
    \caption{2-contact low} \label{subfig:env_hug2_low}
  \end{subfigure}
  \vfill 

  \begin{subfigure}[b]{0.30\linewidth}
    \centering
    \includegraphics[width=\linewidth]{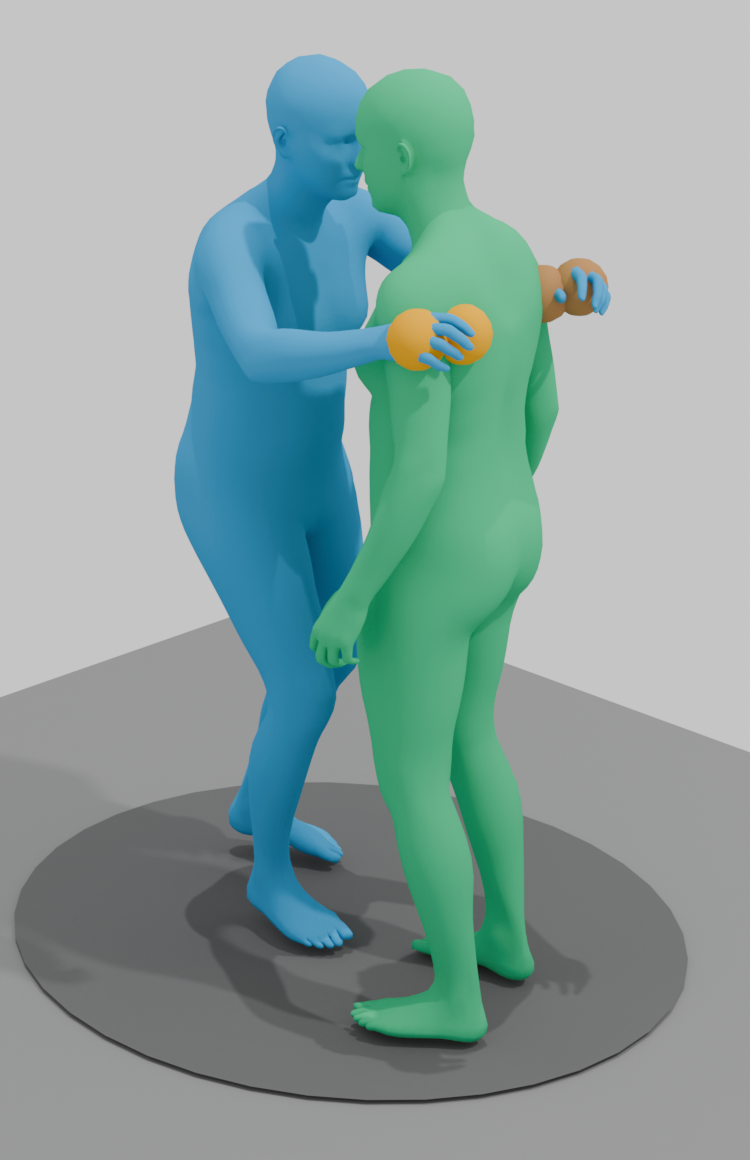}
    \vspace{-4.5mm}
    \caption{2-contact mid} \label{subfig:env_hug2_mid}
  \end{subfigure}\hspace{0.5mm}
  \begin{subfigure}[b]{0.30\linewidth}
    \centering
    \includegraphics[width=\linewidth]{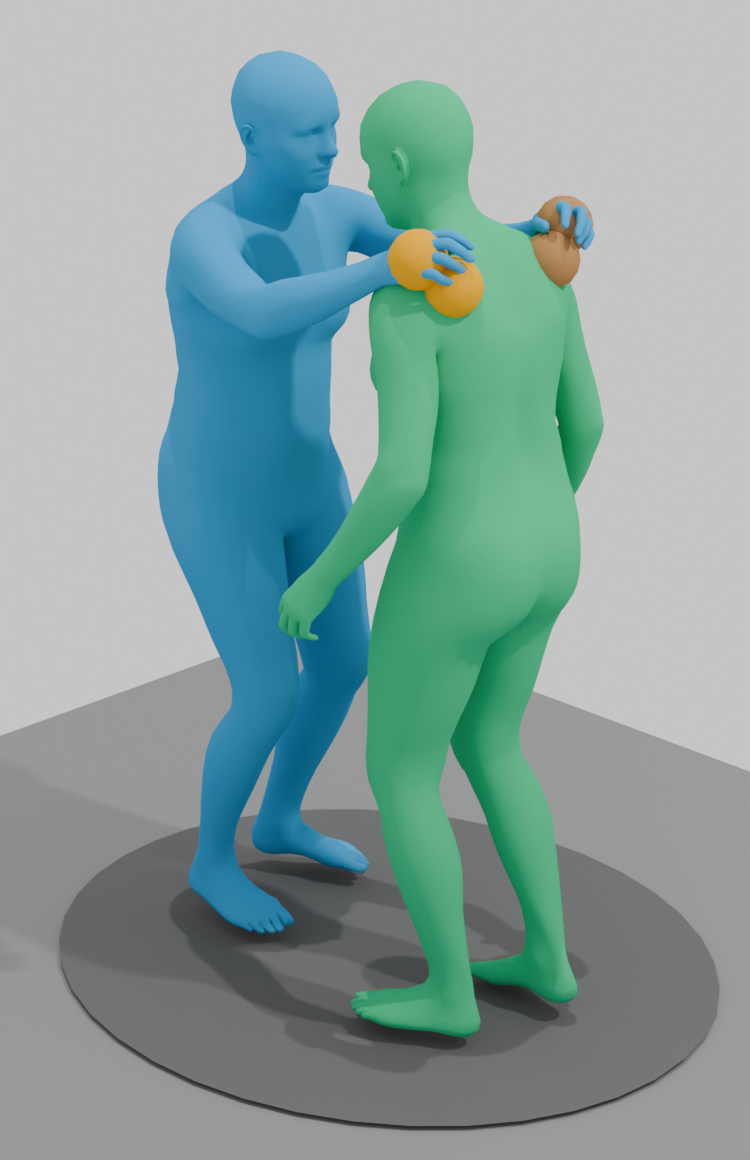}
    \vspace{-4.5mm}
    \caption{2-contact up} \label{subfig:env_hug2_up}
  \end{subfigure}\hspace{0.5mm}
  \begin{subfigure}[b]{0.30\linewidth}
    \centering
    \includegraphics[width=\linewidth]{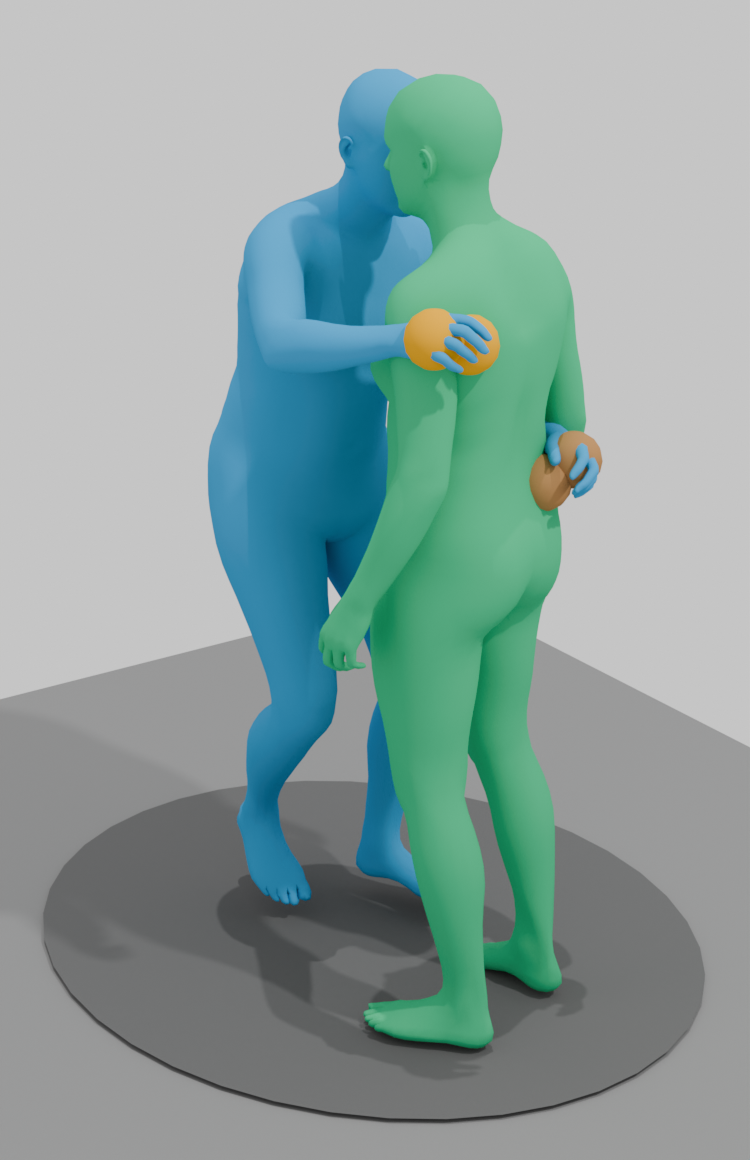}
    \vspace{-4.5mm}
    \caption{2-contact cross} \label{subfig:env_hug2_cross}
  \end{subfigure}
  \vfill 

  \begin{subfigure}[b]{0.30\linewidth}
    \centering
    \includegraphics[width=\linewidth]{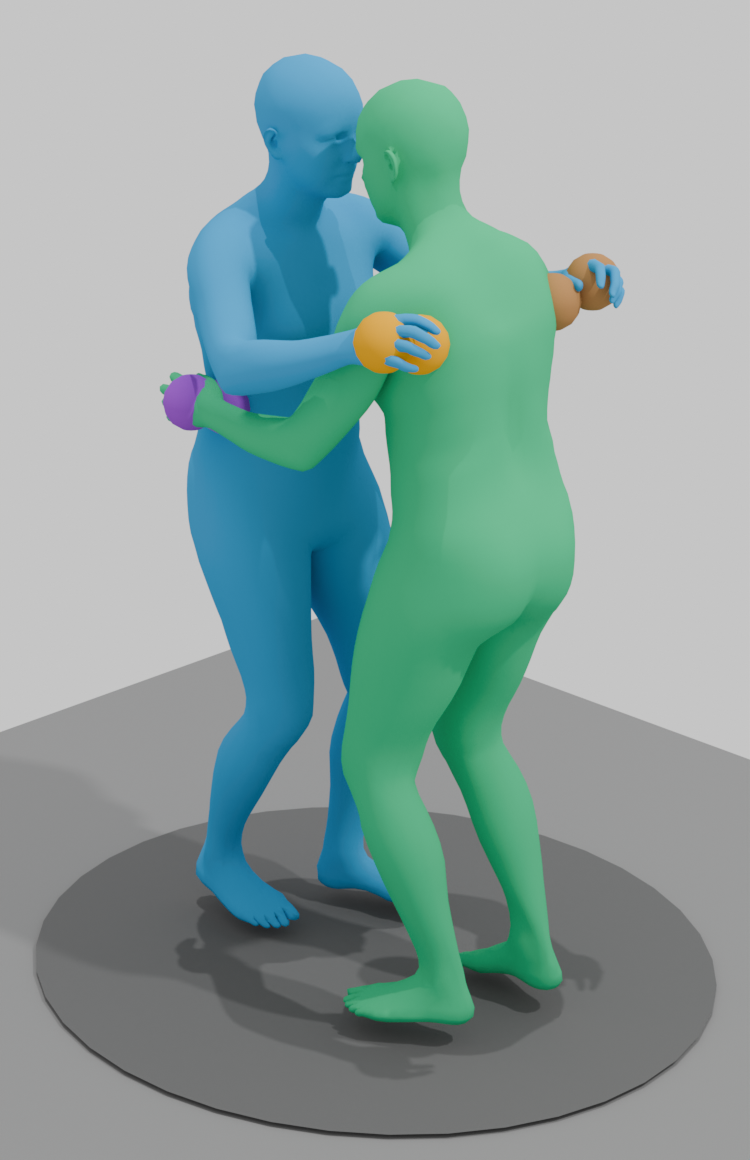}
    \vspace{-4.5mm}
    \caption{4-contact low} \label{subfig:env_hug4_lowmid}
  \end{subfigure}\hspace{0.5mm}
  \begin{subfigure}[b]{0.30\linewidth}
    \centering
    \includegraphics[width=\linewidth]{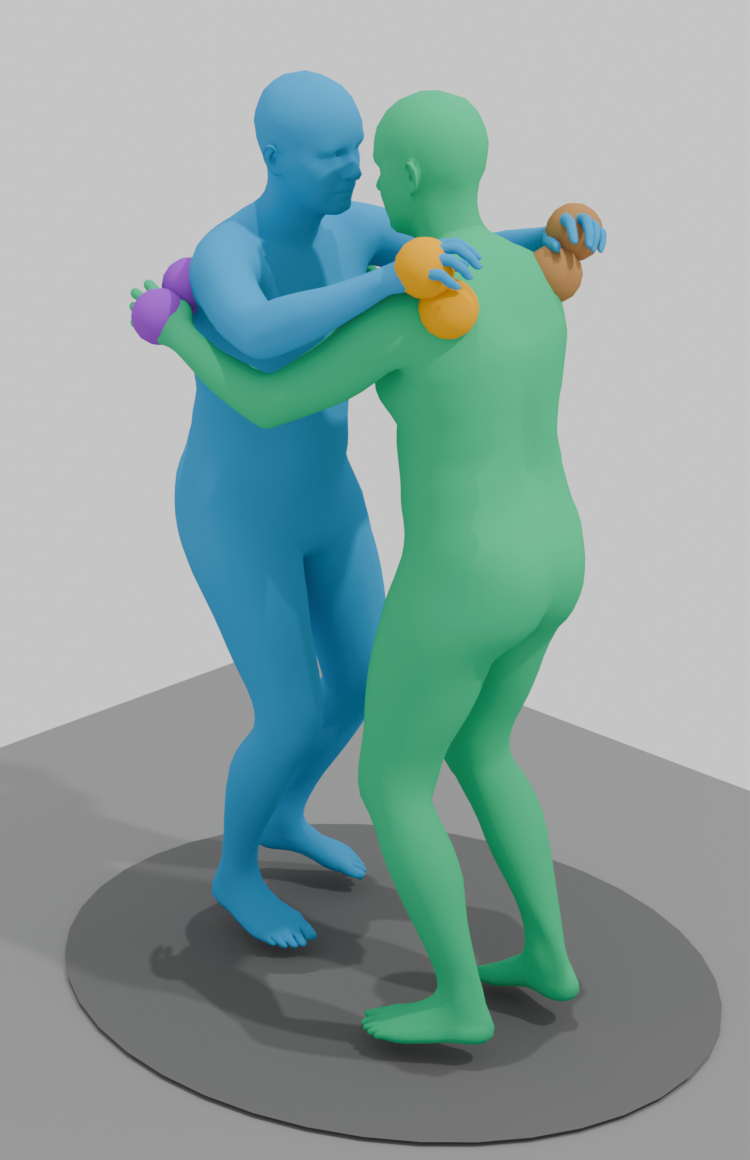}
    \vspace{-4.5mm}
    \caption{4-contact up} \label{subfig:env_hug4_upmid}
  \end{subfigure}\hspace{0.5mm}
  \begin{subfigure}[b]{0.30\linewidth}
    \centering
    \includegraphics[width=\linewidth]{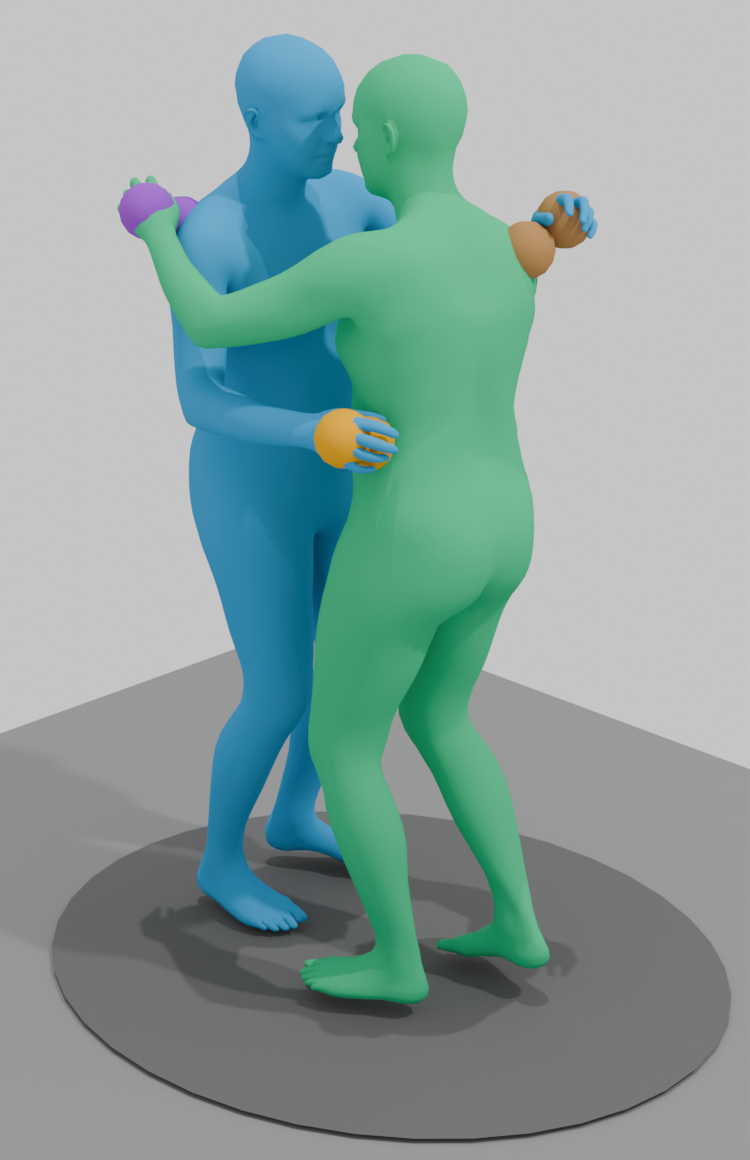}
    \vspace{-4.5mm}
    \caption{4-contact cross} \label{subfig:env_hug4_cross}
  \end{subfigure}

  \caption{\textbf{Overview of evaluation environments.} The nine tasks used to test our framework.}
  \label{fig:envs}
\end{figure}

\paragraph{Environments.}
Figure~\reffig{fig:envs} illustrates the nine interaction tasks considered in this work:
\begin{itemize}
    \item \textbf{Two 1-contact tasks} (Figs.\ref{subfig:env_h2h},~\ref{subfig:env_h2h}): hand-to-head (H2H) and hand-to-back (H2B). These are relatively simple tasks involving a single target contact; H2H requires a direct approach, while H2B is slightly more challenging as the agent must move around its partner to reach the back.
    \item \textbf{Four 2-contact tasks} (Figs.\ref{subfig:env_hug2_low},~\ref{subfig:env_hug2_mid},~\ref{subfig:env_hug2_up},~\ref{subfig:env_hug2_cross}): low, mid, up, and cross. These tasks involve a designated actor and receiver, highlighting the need for coordinated motion.
    \item \textbf{Three 4-contact tasks} (Figs.\ref{subfig:env_hug4_lowmid},~\ref{subfig:env_hug4_upmid},~\ref{subfig:env_hug4_cross}): low, up, and cross. In these settings, both agents act symmetrically, making them the most challenging scenarios and requiring tight coordination.
\end{itemize}

\begin{figure}[htbp]
  \centering
  
  \begin{subfigure}{\linewidth}
    \centering
    \includegraphics[width=0.23\linewidth]{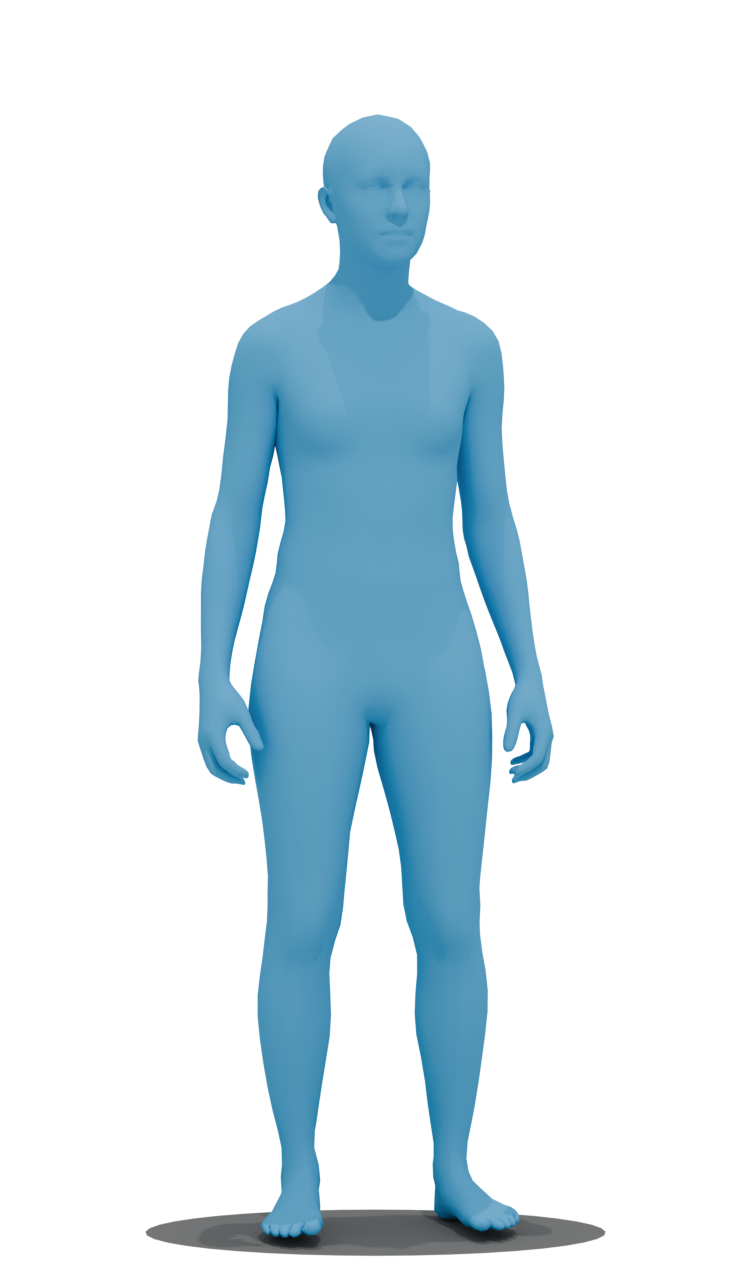}\hfill
    \includegraphics[width=0.23\linewidth]{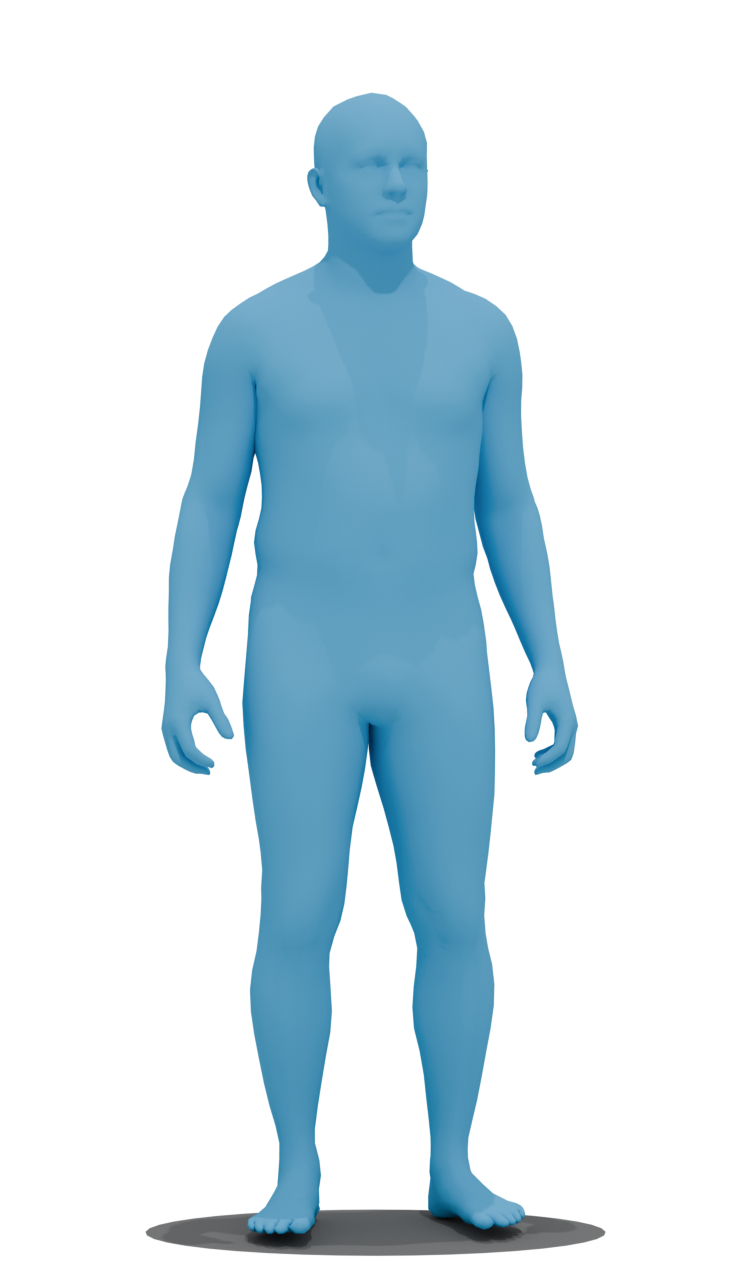}\hfill
    \includegraphics[width=0.23\linewidth]{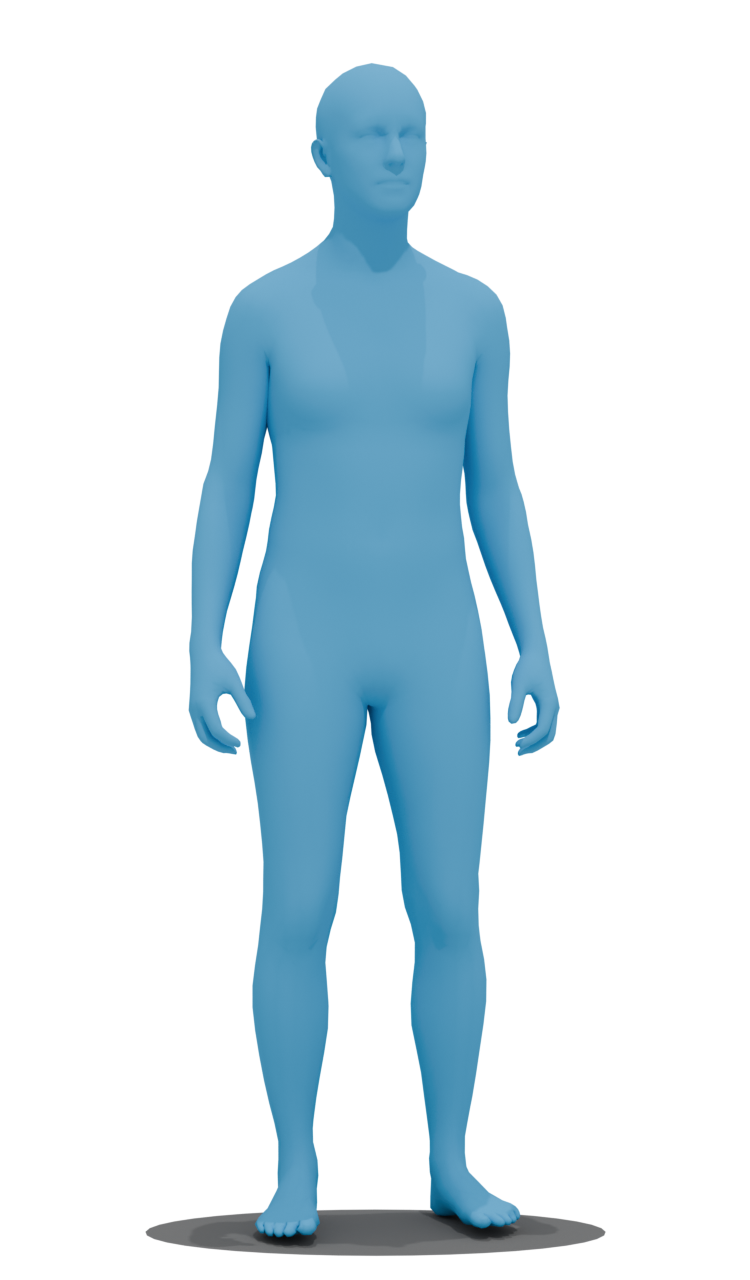}\hfill
    \includegraphics[width=0.23\linewidth]{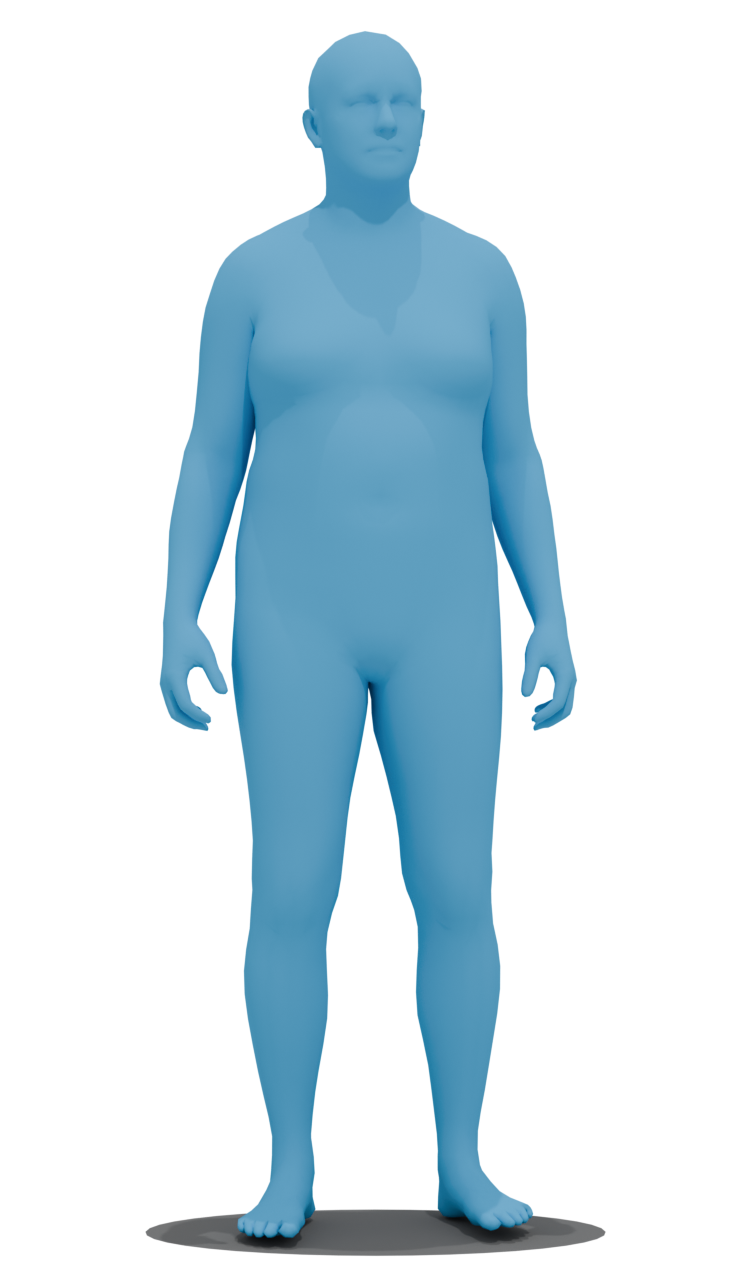}
    \caption{Examples of shape initializations}
    \label{subfig:shapes}
  \end{subfigure}

  \vspace{6mm} 

  \begin{subfigure}{\linewidth}
    \centering
    \includegraphics[width=0.23\linewidth]{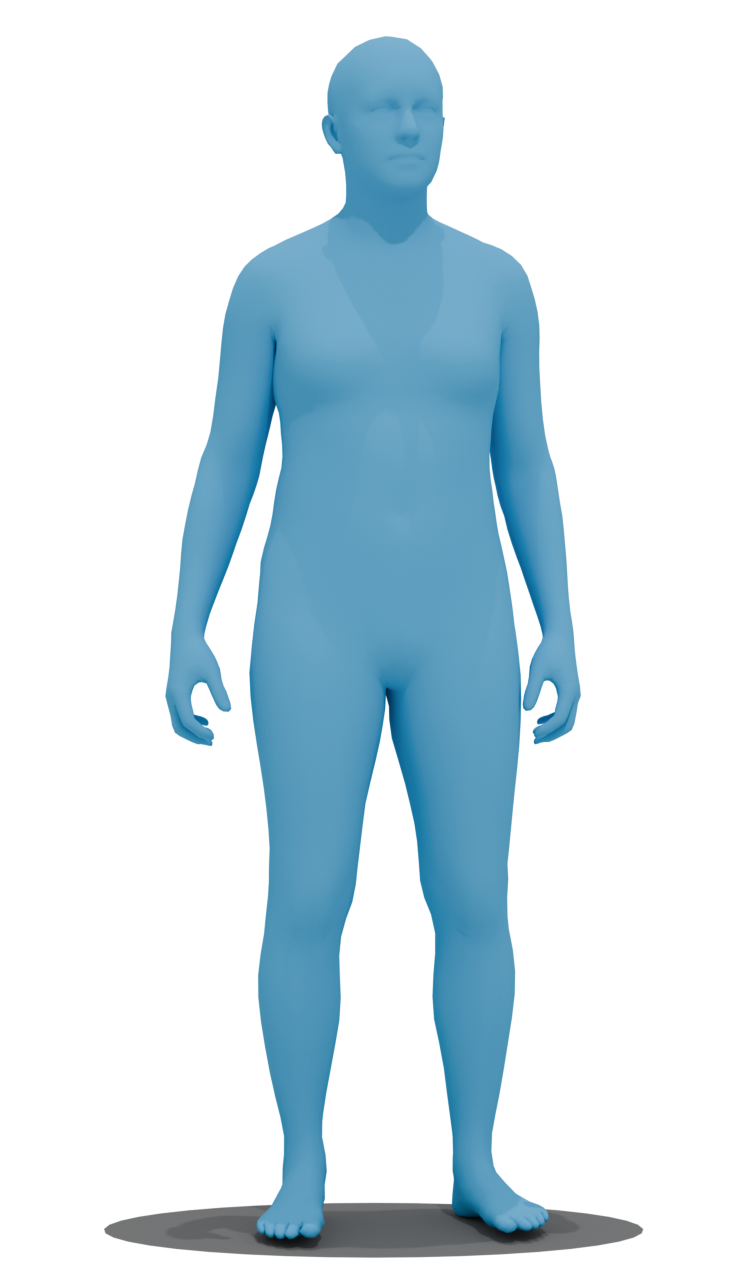}\hfill
    \includegraphics[width=0.23\linewidth]{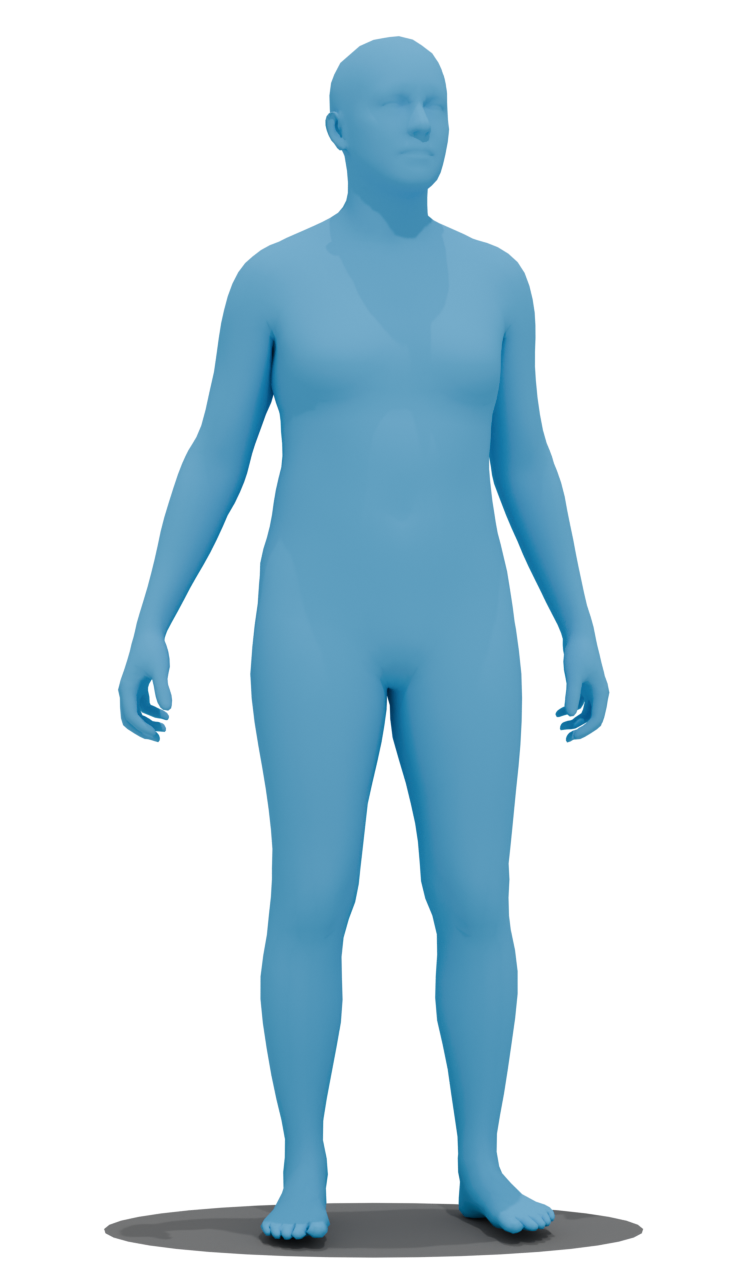}\hfill
    \includegraphics[width=0.23\linewidth]{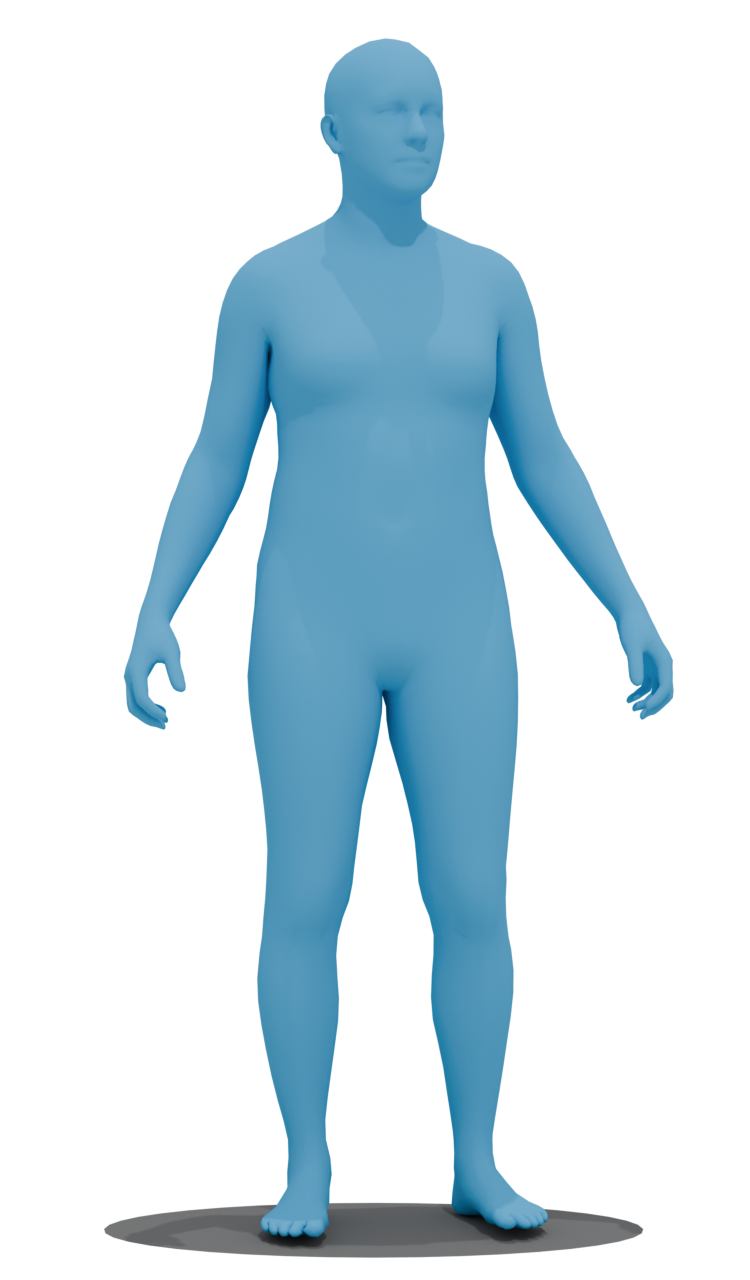}\hfill
    \includegraphics[width=0.23\linewidth]{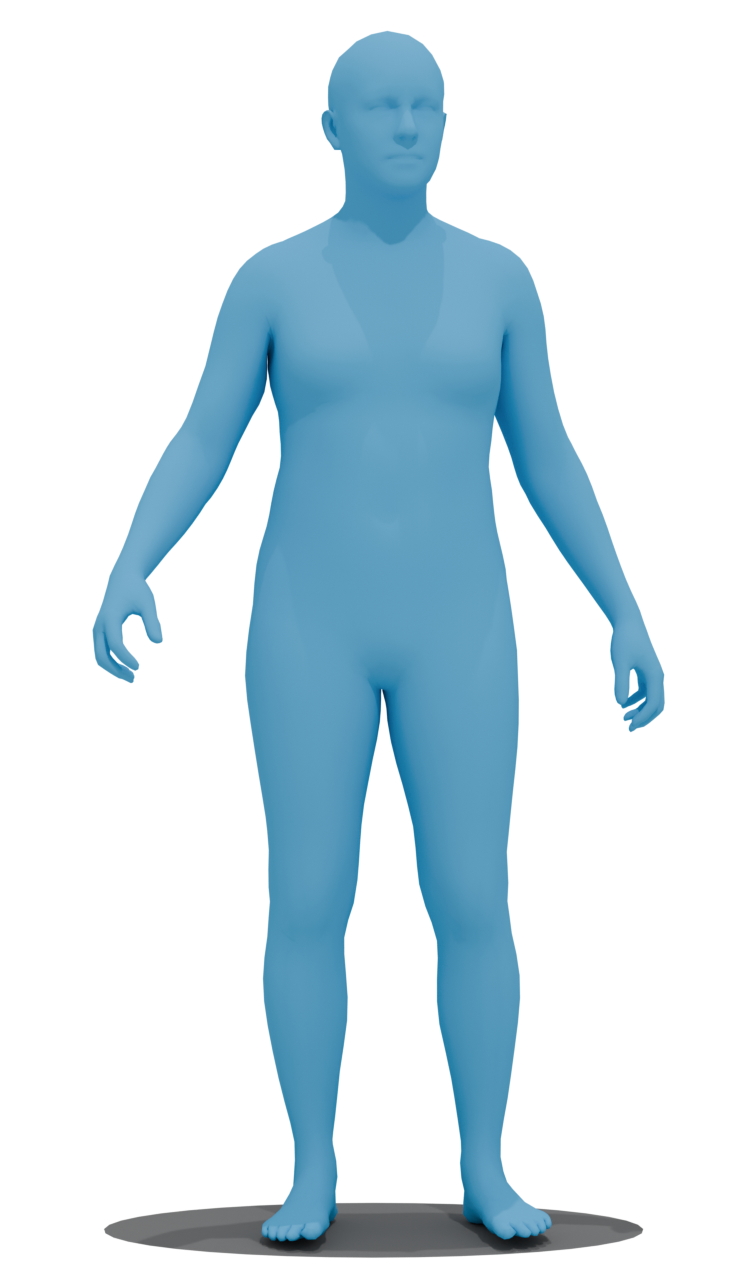}
    \caption{Examples of arm initializations}
    \label{subfig:arms}
  \end{subfigure}

  \vspace{6mm}

  \begin{subfigure}{\linewidth}
    \centering
    \includegraphics[width=0.23\linewidth]{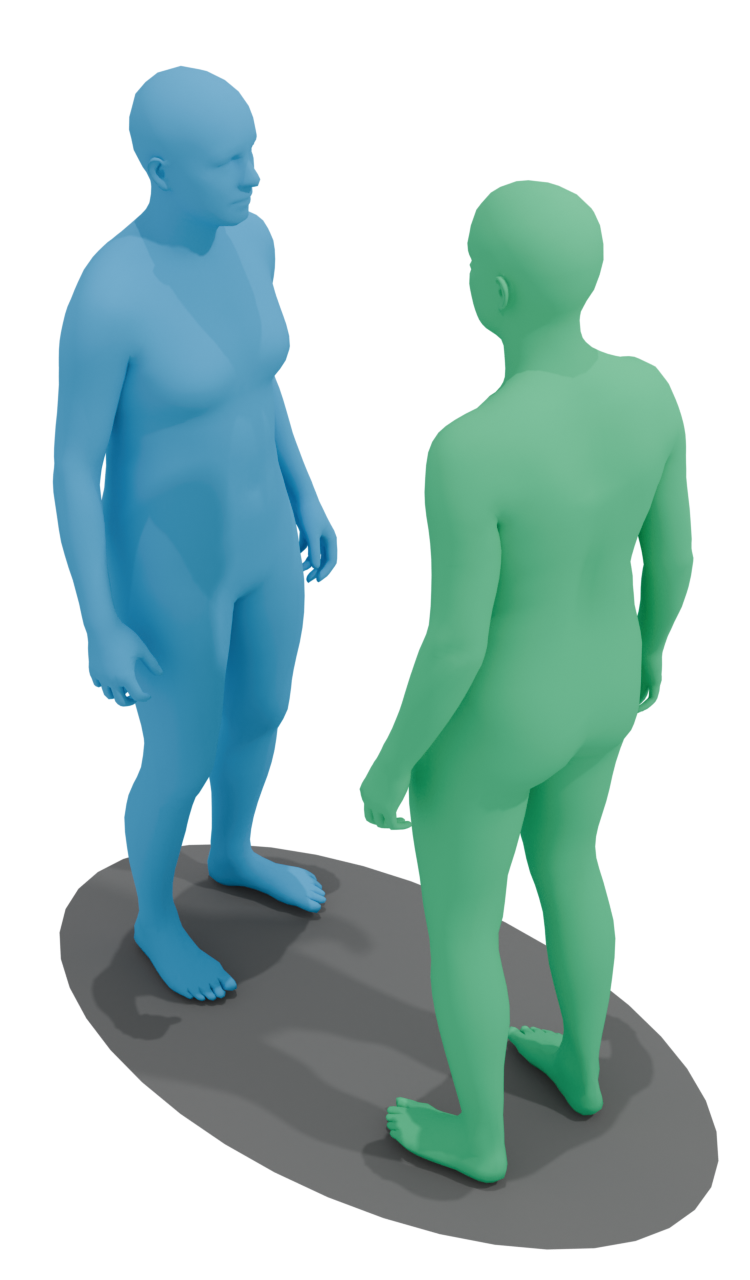}\hfill
    \includegraphics[width=0.23\linewidth]{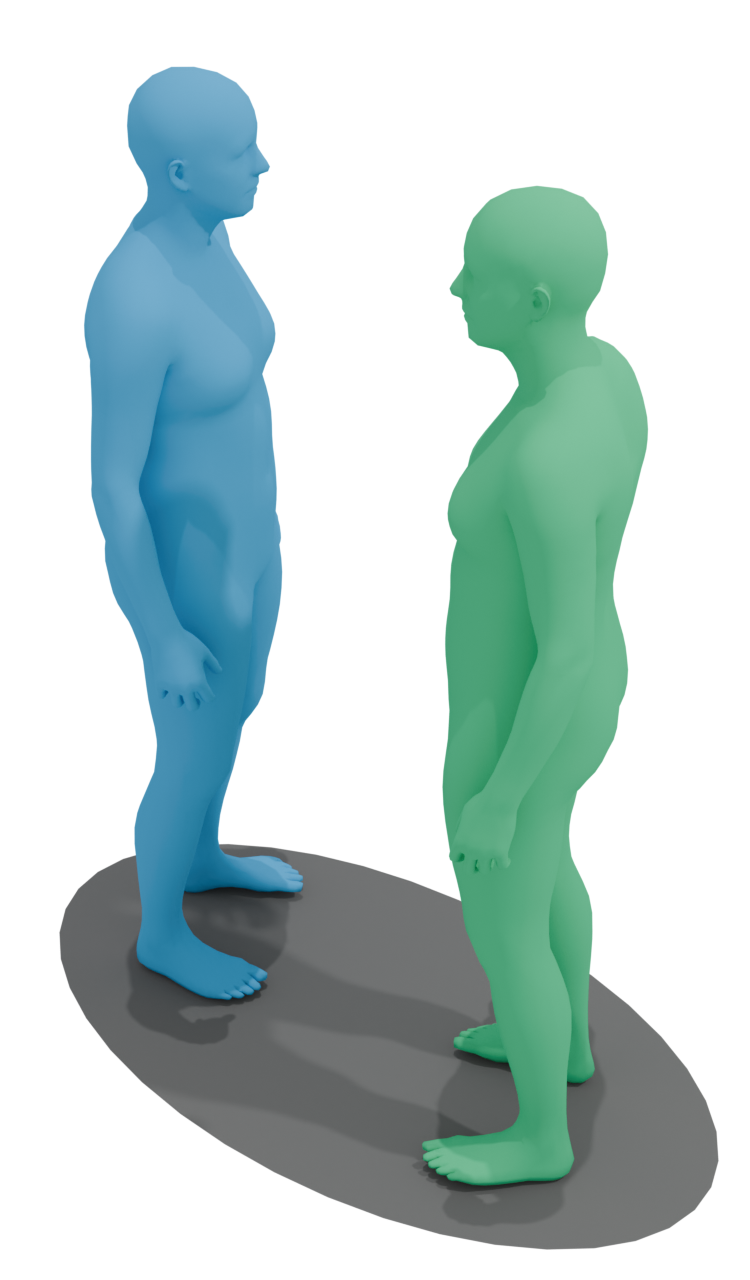}\hfill
    \includegraphics[width=0.23\linewidth]{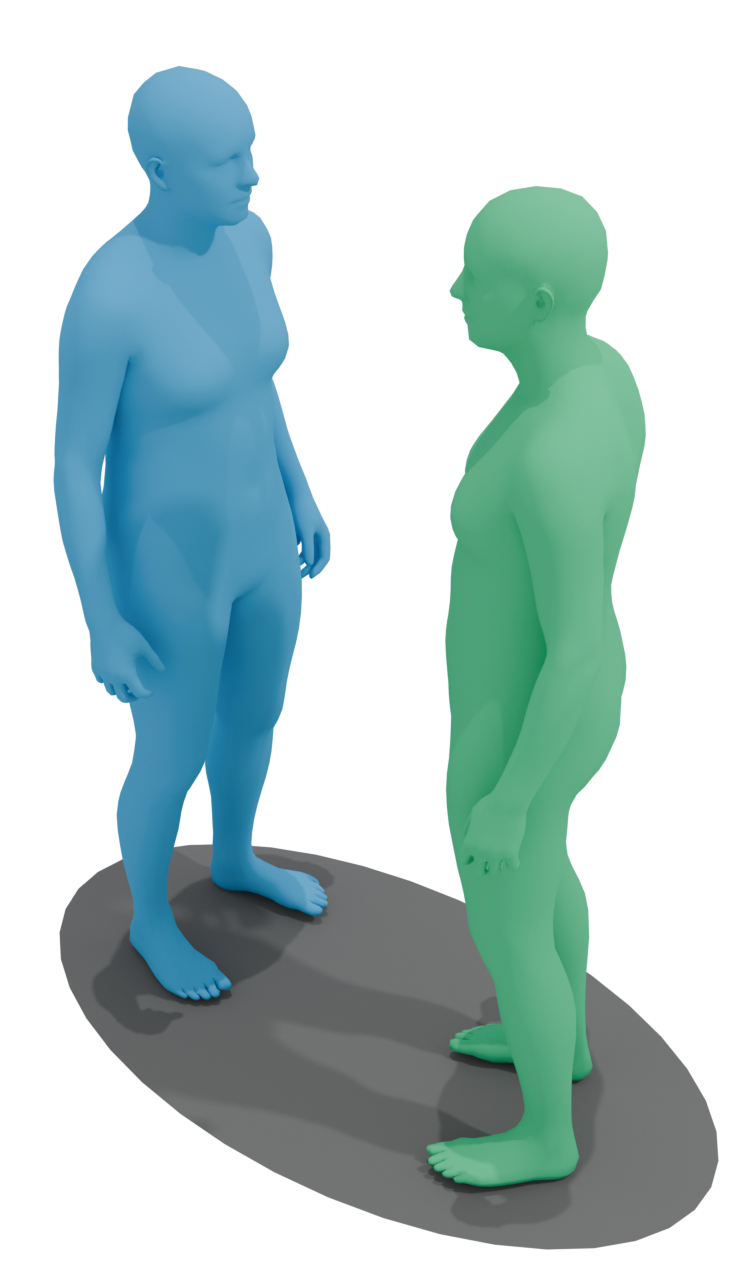}\hfill
    \includegraphics[width=0.23\linewidth]{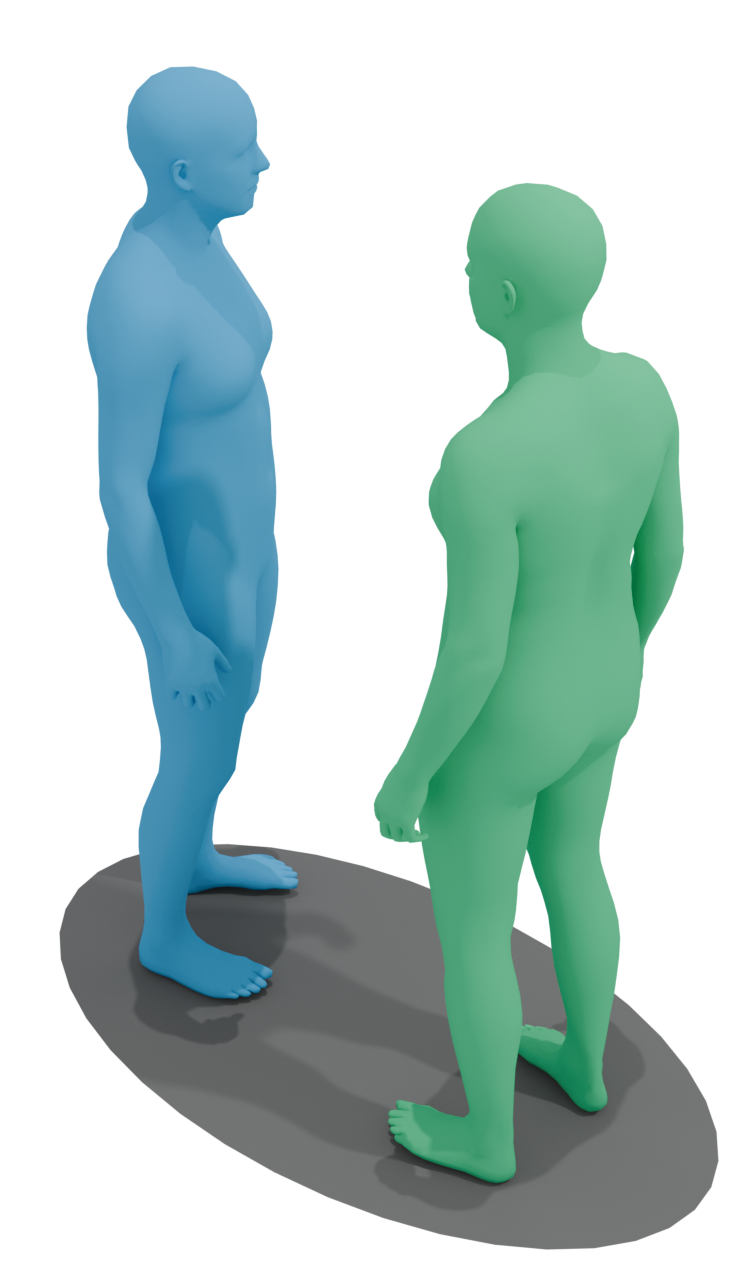}
    \caption{Examples of orientation initializations}
    \label{subfig:orientations}
  \end{subfigure}

  \vspace{3mm}
  
  \caption{\textbf{Overview of the various sources of randomness for initialization.}}
  \label{fig:inits}
\end{figure}

\paragraph{Initialization.}
We show in~\reffig{fig:inits} the three sources of randomness used at initialization:

\begin{itemize}
    \item \textbf{Random shapes} (\reffig{subfig:shapes}): SMPL shape parameters~\citep{loper2015smpl} $\boldsymbol{\beta}$ are sampled from a standard normal distribution and clipped to $[-1,1]$.

    \item \textbf{Random arm poses} (\reffig{subfig:arms}): Gaussian noise with scale $0.2$ is added to the axis-angle representation of the six arm joints $\boldsymbol{\theta}$, while keeping the rest of the body unchanged.

    \item \textbf{Random orientations} (\reffig{subfig:orientations}): random yaw angles are uniformly sampled in $[-30^{\circ}, 30^{\circ}]$ and applied independently to the global orientation of each agent around the vertical axis, preserving the relative body configuration.
\end{itemize}

\subsection{Additional quantitative results}

\paragraph{VAE motion reconstruction quality.}
We check how well our causal VAE reconstructs human motions, and we compare it with the VQ-VAE of T2M-GPT~\citep{zhang2023t2mgpt}. We use the HumanML3D test set~\citep{guo2022humanml3d} and its standard metrics (FID, R-precision, matching score and diversity), and we also report joint errors (MPJPE, PA-MPJPE and acceleration error). For T2M-GPT, we use the checkpoint and code released by the authors.
\newline
Note that the two models do not solve exactly the same problem. T2M-GPT uses the standard HumanML3D features, which include the root height, so it must also reconstruct it. In our setting, the root height is not needed, so our features do not encode it: this makes the reconstruction simpler for our model. Also, we use a continuous VAE instead of a vector-quantized one, which avoids the quantization error. For a fair comparison, we remove the root height from the ground truth and from the outputs of both models, but these two points still favor our model.
\newline
\reftab{tab:recons_no_root_height} shows that our VAE has better scores than T2M-GPT on all metrics, except diversity where both models are close to real motions. The gap is large for joint errors ($58.5$ vs.\ $170.6$\,mm MPJPE), which is partly due to the two points above. Our goal here is not to claim a better motion model, but to check that motions decoded from our latent space have high quality and stay close to real human motions.
\newline
This is important for our policy: it acts only in the latent space of the VAE, and every action is decoded by the VAE into a full-body motion. So the policy can only sample motions from this high-quality motion space, which avoids unnatural poses even when the reward does not penalize them.

\begin{table}[t]
  \centering
  \small
  \resizebox{\linewidth}{!}{%
  \setlength{\tabcolsep}{4pt}
  \begin{tabular}{l c ccc cc ccc}
    \toprule
    \multirow{2}{*}{\textbf{Method}}
    & \multirow{2}{*}{\textbf{FID} $\downarrow$}
    & \multicolumn{3}{c}{\textbf{R-precision} $\uparrow$}
    & \multirow{2}{*}{\textbf{Matching} $\downarrow$}
    & \multirow{2}{*}{\textbf{Diversity} $\rightarrow$}
    & \multirow{2}{*}{\textbf{MPJPE} $\downarrow$}
    & \multirow{2}{*}{\textbf{PA-MPJPE} $\downarrow$}
    & \multirow{2}{*}{\textbf{Accel} $\downarrow$} \\
    \cmidrule(lr){3-5}
    & & Top-1 & Top-2 & Top-3 & & & & & \\
    \midrule
    \rowcolor{gray!20}Real
      & --
      & 0.468$^{\pm 0.003}$ & 0.668$^{\pm 0.002}$ & 0.773$^{\pm 0.002}$
      & 3.279$^{\pm 0.008}$ & 8.982$^{\pm 0.091}$
      & -- & -- & -- \\
    T2M-GPT VQ-VAE
      & 0.068$^{\pm 0.001}$
      & 0.447$^{\pm 0.003}$ & 0.645$^{\pm 0.003}$ & 0.752$^{\pm 0.002}$
      & 3.403$^{\pm 0.008}$ & \textbf{9.105}$^{\pm 0.095}$
      & 170.6$^{\pm 0.3}$ & 37.72$^{\pm 0.02}$ & 6.153$^{\pm 0.003}$ \\
    Ours (VAE)
      & \textbf{0.041}$^{\pm 0.000}$
      & \textbf{0.456}$^{\pm 0.003}$ & \textbf{0.653}$^{\pm 0.003}$ & \textbf{0.760}$^{\pm 0.002}$
      & \textbf{3.363}$^{\pm 0.008}$ & 9.118$^{\pm 0.092}$
      & \textbf{58.5}$^{\pm 0.1}$ & \textbf{18.91}$^{\pm 0.00}$ & \textbf{5.836}$^{\pm 0.003}$ \\
    \bottomrule
  \end{tabular}}
  \caption{\textbf{VAE motion reconstruction on the HumanML3D test set.}
  The root height is removed from all motions, since our features do not encode it; for this reason, scores are better than in the T2M-GPT paper.
  MPJPE and PA-MPJPE are in mm, Accel in mm/frame$^2$.
  $\rightarrow$: closer to Real is better.
  Mean$^{\pm\text{95\% CI}}$ over 20 runs.}
  \label{tab:recons_no_root_height}
\end{table}

\paragraph{Policy motion quality.}
We measure the quality of the motions produced by our policy with two standard metrics: \emph{jitter}, the mean jerk of all body joints~\citep{yi2021transpose}, and the \emph{foot skating} ratio~\citep{karunratanakul2023gmd,xie2024omnicontrol}, i.e., the fraction of frames where a foot within 5\,cm of the ground slides faster than 0.5\,m/s. Both are computed at 20\,fps on the SMPL joints of both agents. As a reference, we apply the same metrics to floor-aligned, 35-frame windows (the average length of our episodes) of HumanML3D~\citep{guo2022humanml3d}, InterHuman~\citep{liang2024intergen} and Inter-X~\citep{interx}.
\newline
\reftab{tab:motion_quality} shows that our feet slide in only $1.9\%$ of the frames. This is lower than the real data ($4.4$--$12.0\%$) and than OmniControl ($5.5$--$6.1\%$), which is expected since our reward penalizes foot skating. Note that OmniControl is evaluated on full generated sequences, so this comparison is only indicative.
\newline
Our jitter ($63.9$\,m/s$^3$) lies within the range of real data: it is much lower than the one of InterHuman ($117.1$), the dataset closest to our close-contact interactions, but higher than the one of HumanML3D ($39.0$) and Inter-X ($32.1$). Hugs are slightly less smooth than hand contacts ($61.0$--$68.1$ vs.\ $55.3$--$60.4$\,m/s$^3$), as they need more coordinated motion of both agents.

\begin{table}[t]
  \centering
  \small
  \begin{tabular}{l cc}
    \toprule
    \textbf{Motions}
      & \textbf{Jitter} (m/s$^3$) $\downarrow$
      & \textbf{Foot skating} (\%) $\downarrow$ \\
    \midrule
    \multicolumn{3}{l}{\textit{Ours}} \\
    \quad H2H               & 55.3$^{\pm 1.4}$ & 1.6$^{\pm 0.3}$ \\
    \quad H2B               & 60.4$^{\pm 0.8}$ & 1.9$^{\pm 0.6}$ \\
    \quad 2-contact low     & 68.1$^{\pm 2.4}$ & 2.5$^{\pm 1.1}$ \\
    \quad 2-contact mid     & 63.4$^{\pm 1.3}$ & 1.8$^{\pm 0.8}$ \\
    \quad 2-contact up      & 61.0$^{\pm 1.9}$ & 2.7$^{\pm 0.6}$ \\
    \quad 2-contact cross   & 66.6$^{\pm 1.3}$ & 2.3$^{\pm 0.6}$ \\
    \quad 4-contact low     & 66.2$^{\pm 2.0}$ & 1.2$^{\pm 0.9}$ \\
    \quad 4-contact up      & 66.7$^{\pm 2.0}$ & 1.8$^{\pm 0.8}$ \\
    \quad 4-contact cross   & 67.5$^{\pm 1.3}$ & 1.1$^{\pm 1.2}$ \\
    \rowcolor{gray!20}
    \quad \textbf{Overall}  & \textbf{63.9}$^{\pm 1.3}$ & \textbf{1.9}$^{\pm 0.6}$ \\
    \midrule
    \multicolumn{3}{l}{\textit{Real data}} \\
    \quad HumanML3D         & 39.0 & 7.9 \\
    \quad InterHuman        & 117.1 & 4.4 \\
    \quad Inter-X           & 32.1 & 12.0 \\
    \midrule
    \multicolumn{3}{l}{\textit{OmniControl}$^\dagger$} \\
    \quad Pelvis control    & -- & 5.5 \\
    \quad All-joint control & -- & 6.1 \\
    \bottomrule
  \end{tabular}
  \caption{\textbf{Motion quality.}
  Real data is evaluated on 35-frame windows at 20\,fps.
  Ours: mean$^{\pm\text{std}}$ over 3 seeds.
  $^\dagger$From~\citet{xie2024omnicontrol}.}
  \label{tab:motion_quality}
\end{table}

\paragraph{Partner adaptation.}
In order to test the partner adaptation, we perform a cross-play evaluation. We train multiple policies with different random seeds, and in each episode, agent 0 and agent 1 are controlled by policies from two different seeds. Each agent therefore interacts with a partner it has never seen during training. We compare them with self-play, where a single policy controls both agents, as during training (our main method).
\newline
\reftab{tab:crossplay} shows that the drop depends on how much coordination the task needs. On 1-contact tasks, cross-play stays close to self-play ($0.84$ vs.\ $0.94$ success). The drop is very small on H2H ($0.90$ vs.\ $0.95$), where the partner is mostly passive, and larger on H2B ($0.78$ vs.\ $0.94$), where the agent must move around its partner. On 2-contact and 4-contact tasks, the success rate is roughly halved ($0.43$ vs.\ $0.82$ and $0.33$ vs.\ $0.69$).
Overall, our policy is robust to a new partner on simple tasks, but tight two-person interactions such as hugs still rely on conventions learned during self-play.

\small{
\resizebox{\textwidth}{!}{%
\setlength{\tabcolsep}{4pt}
\begin{NiceTabular}{ll@{\hspace{5mm}} *{3}{c} c@{\hspace{2mm}} *{5}{c} c@{\hspace{2mm}} *{4}{c}}[colortbl-like]
\toprule
\multicolumn{2}{c}{\multirow{3}{*}{\textbf{Partner}}}
& \multicolumn{3}{c}{\textbf{1-contact}} &
& \multicolumn{5}{c}{\textbf{2-contacts}} &
& \multicolumn{4}{c}{\textbf{4-contacts}} \\
\cmidrule(lr){3-5}
\cmidrule(lr){7-11}
\cmidrule(lr){13-16}
&
& \makebox[20pt]{H2H}
& \makebox[20pt]{H2B}
& \makebox[20pt]{\textbf{Avg.}}
&
& \makebox[20pt]{Low}
& \makebox[20pt]{Mid}
& \makebox[20pt]{Up}
& \makebox[20pt]{Cross}
& \makebox[20pt]{\textbf{Avg.}}
&
& \makebox[20pt]{Low}
& \makebox[20pt]{Up}
& \makebox[20pt]{Cross}
& \makebox[20pt]{\textbf{Avg.}} \\

\midrule
& Self-play
& 0.95$^{\pm 0.01}$ & 0.94$^{\pm 0.01}$ & 0.94$^{\pm 0.01}$ &
& 0.78$^{\pm 0.04}$ & 0.87$^{\pm 0.01}$ & 0.87$^{\pm 0.05}$ & 0.76$^{\pm 0.02}$ & 0.82$^{\pm 0.02}$ &
& 0.71$^{\pm 0.04}$ & 0.60$^{\pm 0.16}$ & 0.76$^{\pm 0.02}$ & 0.69$^{\pm 0.07}$ \\

\multirow{-2}{*}{\textbf{\rotatebox[origin=c]{90}{\small Success}}}
& Cross-play
& 0.90$^{\pm 0.04}$ & 0.78$^{\pm 0.12}$ & 0.84$^{\pm 0.06}$ &
& 0.29$^{\pm 0.20}$ & 0.52$^{\pm 0.19}$ & 0.52$^{\pm 0.21}$ & 0.39$^{\pm 0.14}$ & 0.43$^{\pm 0.17}$ &
& 0.30$^{\pm 0.18}$ & 0.34$^{\pm 0.16}$ & 0.35$^{\pm 0.21}$ & 0.33$^{\pm 0.14}$ \\

\addlinespace
\midrule
\addlinespace

& Self-play
& 5.34$^{\pm 0.03}$ & 5.36$^{\pm 0.04}$ & 5.35$^{\pm 0.01}$ &
& 4.70$^{\pm 0.13}$ & 5.18$^{\pm 0.04}$ & 5.24$^{\pm 0.17}$ & 4.71$^{\pm 0.06}$ & 4.96$^{\pm 0.08}$ &
& 4.49$^{\pm 0.11}$ & 4.32$^{\pm 0.51}$ & 4.69$^{\pm 0.07}$ & 4.50$^{\pm 0.23}$ \\

\multirow{-2}{*}{\textbf{\rotatebox[origin=c]{90}{\small Returns}}}
& Cross-play
& 5.16$^{\pm 0.11}$ & 4.85$^{\pm 0.39}$ & 5.01$^{\pm 0.20}$ &
& 3.10$^{\pm 0.66}$ & 4.02$^{\pm 0.64}$ & 4.10$^{\pm 0.69}$ & 3.52$^{\pm 0.48}$ & 3.69$^{\pm 0.55}$ &
& 3.17$^{\pm 0.59}$ & 3.48$^{\pm 0.53}$ & 3.35$^{\pm 0.69}$ & 3.33$^{\pm 0.47}$ \\

\bottomrule
\end{NiceTabular}}
\captionof{table}{\textbf{Cross-play with separately trained partners.} Self-play: one policy controls both agents (mean$^{\pm\text{std}}$ over 3 training seeds). Cross-play: agents 0 and 1 are controlled by policies from two different training seeds (mean$^{\pm\text{std}}$ over the 6 ordered seed pairs). We report the results over $500$ evaluation episodes.}
\label{tab:crossplay}
}

\begin{figure}[t]
  \centering
  \begin{subfigure}[b]{0.325\linewidth}
    \centering
    \includegraphics[width=\linewidth]{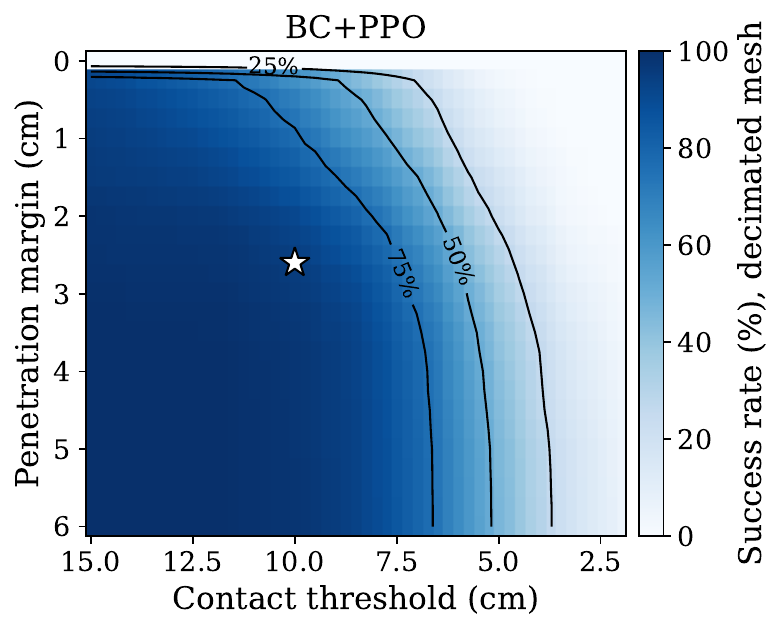}
    \caption{1-contact}
    \label{fig:success_grid_1}
  \end{subfigure}\hfill
  \begin{subfigure}[b]{0.325\linewidth}
    \centering
    \includegraphics[width=\linewidth]{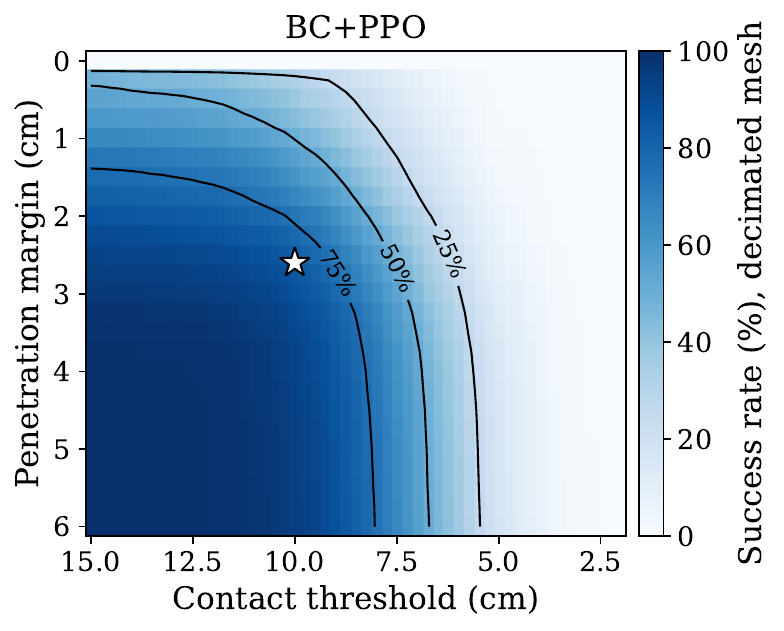}
    \caption{2-contacts}
    \label{fig:success_grid_2}
  \end{subfigure}\hfill
  \begin{subfigure}[b]{0.325\linewidth}
    \centering
    \includegraphics[width=\linewidth]{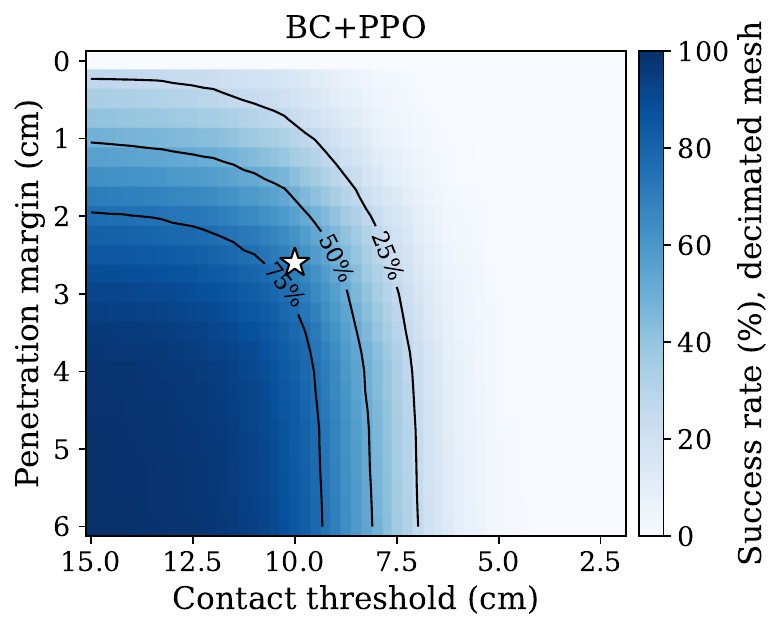}
    \caption{4-contacts}
    \label{fig:success_grid_4}
  \end{subfigure}
  \caption{\textbf{Success with stricter thresholds.} Success rate of \emph{BC+PPO} as a function of the contact threshold $\tau$ and the penetration margin $|\delta|$, on (a) 1-contact, (b) 2-contact and (c) 4-contact tasks. Thresholds are stricter toward the top right. The star marks the training thresholds, and lines are the $25/50/75\%$ iso-success contours. We report the results over $500$ evaluation episodes per task (one seed).}
  \label{fig:success_grid}
\end{figure}

\paragraph{Robustness to stricter success criteria.}
In order to test how our success rate depends on the chosen thresholds, we evaluate \emph{BC+PPO} with looser and stricter success criteria. We jointly vary the contact threshold $\tau$ and the penetration margin $|\delta|$. 
\newline
\reffig{fig:success_grid} shows that success degrades smoothly, without collapsing directly beyond the training thresholds. 
\newline
The two thresholds do not have the same impact: precision is mainly limited by contact distance rather than penetration margin. Once \(|\delta|\geq2\),cm, loosening the penetration margin provides little benefit, likely because training rewards success and terminates the episode as soon as all pairs are within \(\tau=10\),cm. Training with a smaller \(\tau\) should therefore shift the contours accordingly.
\newline
Finally, sensitivity increases with the number of contacts, since all pairs must satisfy both criteria at the same time: at $\tau = 7.5$\,cm and $|\delta| = 1$\,cm, success is $47\%$ with one contact, but only $21\%$ and $6\%$ with two and four contacts.

\subsection{Additional qualitative results}

We provide additional qualitative comparisons in~\reffig{fig:quals_all} (see also the accompanying video for more results).
We show final poses for all baselines across the nine proposed environments.
The observations are consistent with those in the main manuscript: \emph{BC} exhibits frequent inter-agent penetration and inaccurate contacts due to limited generalization, as the $500$ demonstrations do not sufficiently cover random environment initializations, leading to imprecise motions.
\emph{PPO} often fails to establish valid contacts, resulting in penetrations, and produces unnatural poses in more complex tasks even when successful.
In contrast, \emph{BC+PPO} leverages high-quality demonstrations to produce more natural interactions. We also observe emergent coordination in back-target tasks, where the hugged agent raises its arms to allow passage underneath, enabling successful contacts without interpenetration.

We further provide videos of both success and failure cases on our \href{https://www.lix.polytechnique.fr/vista/projects/2026_closeencounters_courant/}{paper webpage}\footnote{\url{https://www.lix.polytechnique.fr/vista/projects/2026_closeencounters_courant/}}.
For each task, we display rollouts from $5$ different random seeds.
Successful episodes exhibit natural human motions, with plausible approach phases and interaction poses.
Failures are mainly due to interpenetration between the agents, and occur notably under extreme initial conditions, such as large body-size differences between the two agents (third column of the gallery).

\ifcsname c@subsubfigure\endcsname\else\newcounter{subsubfigure}[subfigure]\fi

\providecommand{\subsubcaption}{}\renewcommand{\subsubcaption}[1]{%
  \refstepcounter{subsubfigure}%
  \par\vspace{1.5mm}
  {\scriptsize\centering(\roman{subsubfigure}) #1\par}%
}

\makeatletter
\renewcommand{\thesubsubfigure}{\roman{subsubfigure}}

\renewcommand{\p@subsubfigure}{\thefigure.\thesubfigure.}
\makeatother

\begin{figure*}[htbp]
  \centering
  \setlength{\textfloatsep}{1pt}

  \captionsetup[subfigure]{labelformat=parens, font=normalfont}

  \begin{subfigure}[b]{0.48\linewidth}
    \centering
    \begin{minipage}[t]{0.24\linewidth}\centering\includegraphics[width=\linewidth]{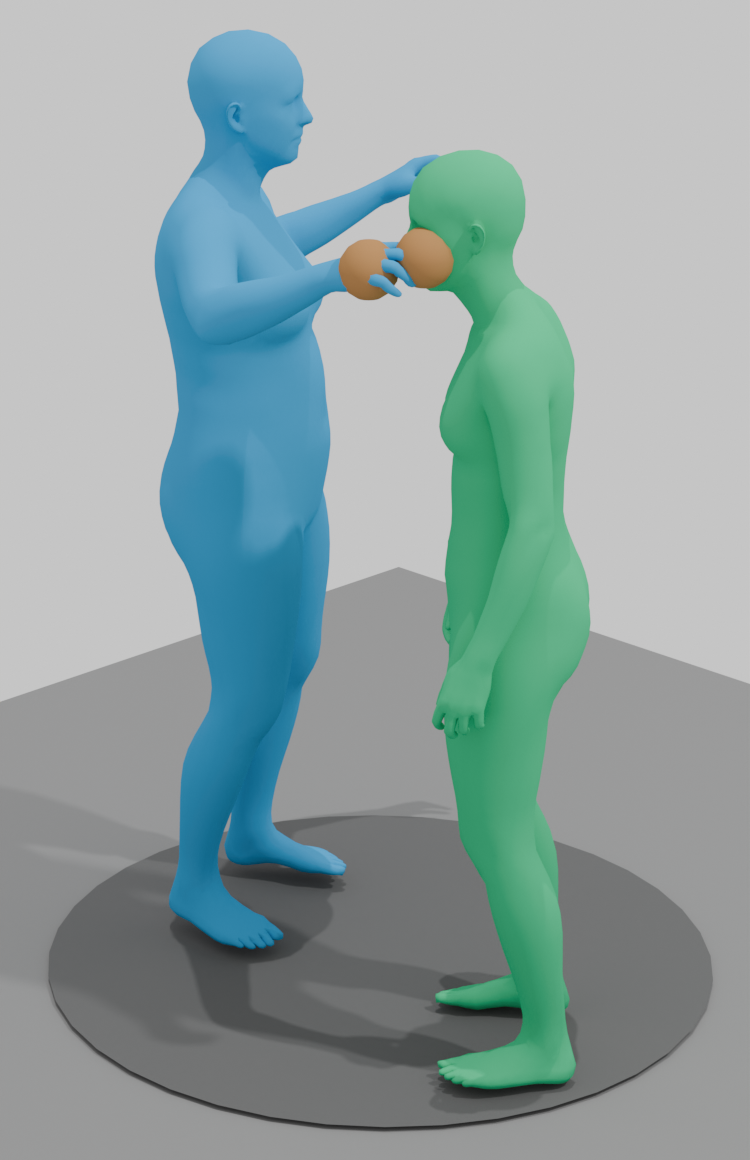}\subsubcaption{Planner}\label{supp:subfig:hand_to_head_planner}\end{minipage}\hfill
    \begin{minipage}[t]{0.24\linewidth}\centering\includegraphics[width=\linewidth]{figs/quals/hand_to_head_bc.png}\subsubcaption{BC}\label{supp:subfig:hand_to_head_bc}\end{minipage}\hfill
    \begin{minipage}[t]{0.24\linewidth}\centering\includegraphics[width=\linewidth]{figs/quals/hand_to_head_ppo.png}\subsubcaption{PPO}\label{supp:subfig:hand_to_head_ppo}\end{minipage}\hfill
    \begin{minipage}[t]{0.24\linewidth}\centering\includegraphics[width=\linewidth]{figs/quals/hand_to_head_bcppo.png}\subsubcaption{BC+PPO}\label{supp:subfig:hand_to_head_bcppo}\end{minipage}
    \vspace{1mm}
    \caption{\handToHead{} environment}\label{supp:fig:env_hand_to_head}
  \end{subfigure}
  \hfill
  \begin{subfigure}[b]{0.48\linewidth}
    \centering
    \begin{minipage}[t]{0.24\linewidth}\centering\includegraphics[width=\linewidth]{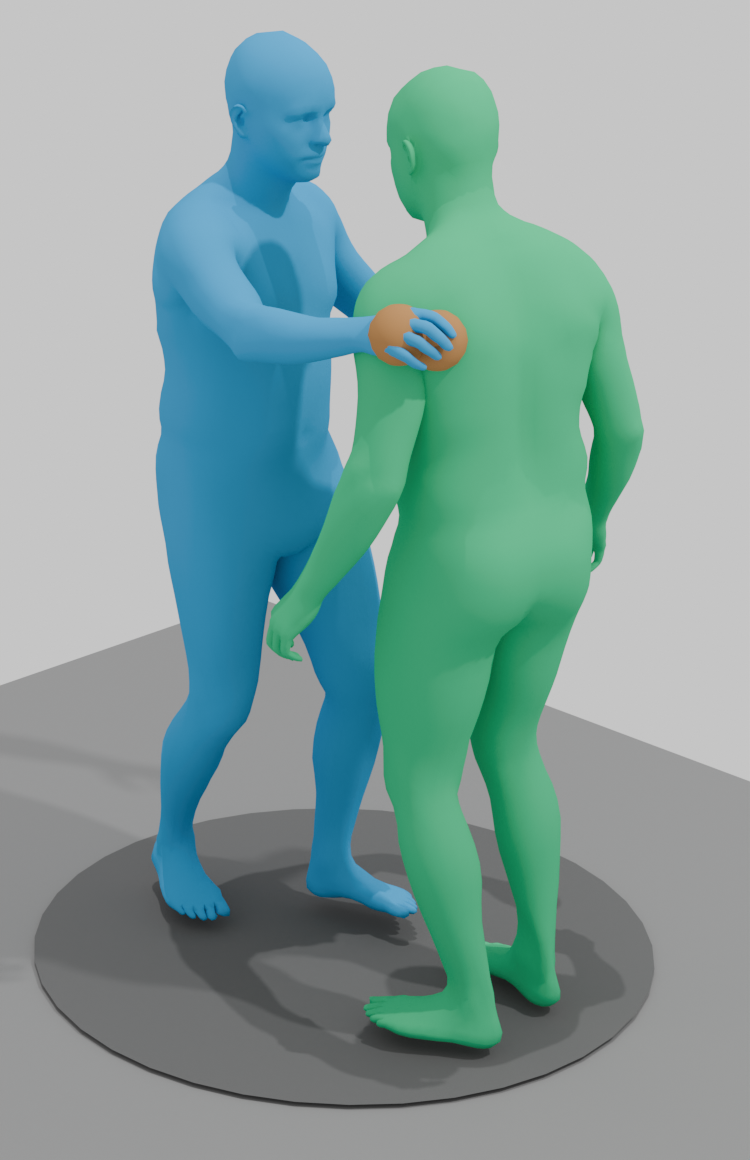}\subsubcaption{Planner}\label{supp:subfig:hand_to_back_planner}\end{minipage}\hfill
    \begin{minipage}[t]{0.24\linewidth}\centering\includegraphics[width=\linewidth]{figs/quals/hand_to_back_bc.png}\subsubcaption{BC}\label{supp:subfig:hand_to_back_bc}\end{minipage}\hfill
    \begin{minipage}[t]{0.24\linewidth}\centering\includegraphics[width=\linewidth]{figs/quals/hand_to_back_ppo.png}\subsubcaption{PPO}\label{supp:subfig:hand_to_back_ppo}\end{minipage}\hfill
    \begin{minipage}[t]{0.24\linewidth}\centering\includegraphics[width=\linewidth]{figs/quals/hand_to_back_bcppo.png}\subsubcaption{BC+PPO}\label{supp:subfig:hand_to_back_bcppo}\end{minipage}
    \vspace{1mm}
    \caption{\handToBack{} environment}\label{supp:fig:env_hand_to_back}
  \end{subfigure}

  \vspace{6mm}

  \begin{subfigure}[b]{0.48\linewidth}
    \centering
    \begin{minipage}[t]{0.24\linewidth}\centering\includegraphics[width=\linewidth]{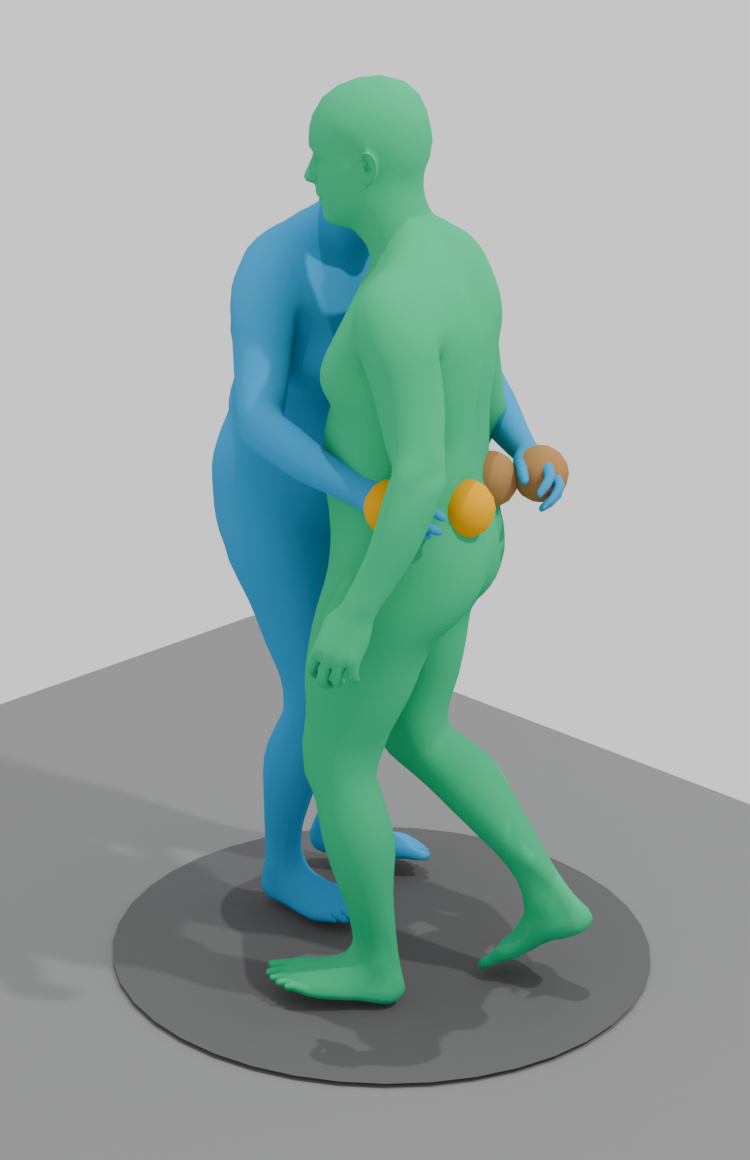}\subsubcaption{Planner}\label{supp:subfig:hug2_low_planner}\end{minipage}\hfill
    \begin{minipage}[t]{0.24\linewidth}\centering\includegraphics[width=\linewidth]{figs/quals/hug2_low_bc.png}\subsubcaption{BC}\label{supp:subfig:hug2_low_bc}\end{minipage}\hfill
    \begin{minipage}[t]{0.24\linewidth}\centering\includegraphics[width=\linewidth]{figs/quals/hug2_low_ppo.png}\subsubcaption{PPO}\label{supp:subfig:hug2_low_ppo}\end{minipage}\hfill
    \begin{minipage}[t]{0.24\linewidth}\centering\includegraphics[width=\linewidth]{figs/quals/hug2_low_bcppo.png}\subsubcaption{BC+PPO}\label{supp:subfig:hug2_low_bcppo}\end{minipage}
    \vspace{1mm}
    \caption{\hugTwoLow{} environment}\label{supp:fig:env_hug2_low}
  \end{subfigure}
  \hfill
  \begin{subfigure}[b]{0.48\linewidth}
    \centering
    \begin{minipage}[t]{0.24\linewidth}\centering\includegraphics[width=\linewidth]{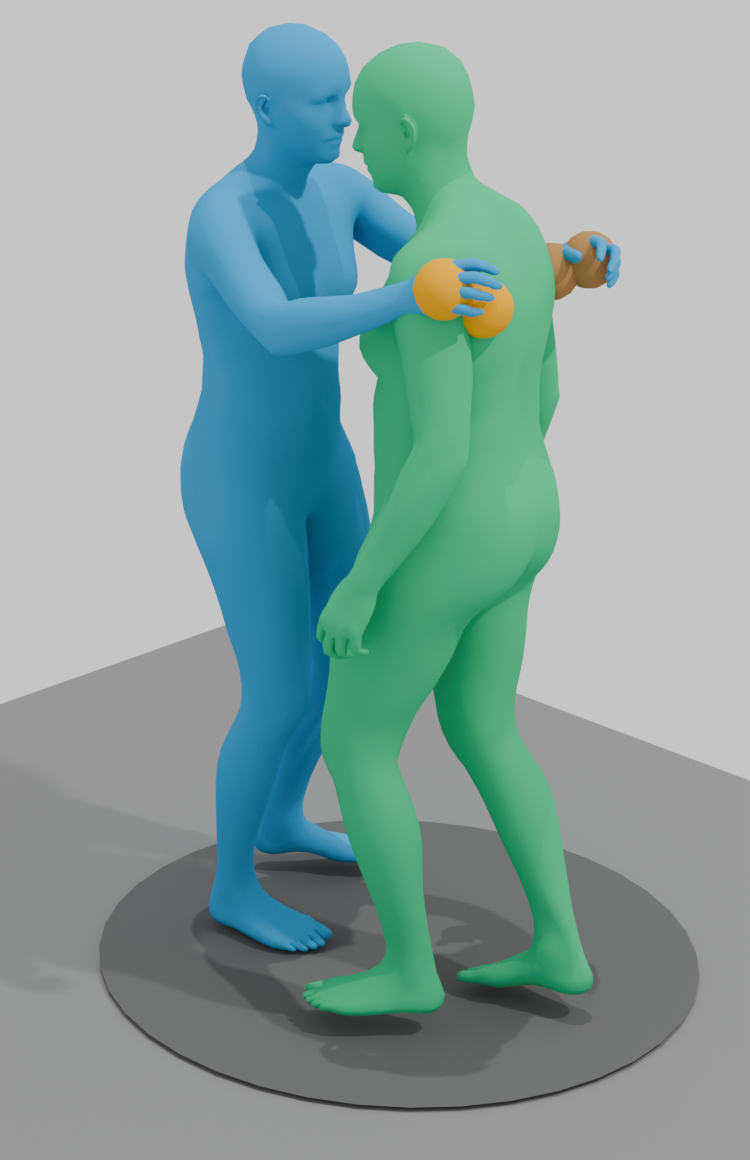}\subsubcaption{Planner}\label{supp:subfig:hug2_mid_planner}\end{minipage}\hfill
    \begin{minipage}[t]{0.24\linewidth}\centering\includegraphics[width=\linewidth]{figs/quals/hug2_mid_bc.png}\subsubcaption{BC}\label{supp:subfig:hug2_mid_bc}\end{minipage}\hfill
    \begin{minipage}[t]{0.24\linewidth}\centering\includegraphics[width=\linewidth]{figs/quals/hug2_mid_ppo.png}\subsubcaption{PPO}\label{supp:subfig:hug2_mid_ppo}\end{minipage}\hfill
    \begin{minipage}[t]{0.24\linewidth}\centering\includegraphics[width=\linewidth]{figs/quals/hug2_mid_bcppo.png}\subsubcaption{BC+PPO}\label{supp:subfig:hug2_mid_bcppo}\end{minipage}
    \vspace{1mm}
    \caption{\hugTwoMid{} environment}\label{supp:fig:env_hug2_mid}
  \end{subfigure}

  \vspace{6mm}

  \begin{subfigure}[b]{0.48\linewidth}
    \centering
    \begin{minipage}[t]{0.24\linewidth}\centering\includegraphics[width=\linewidth]{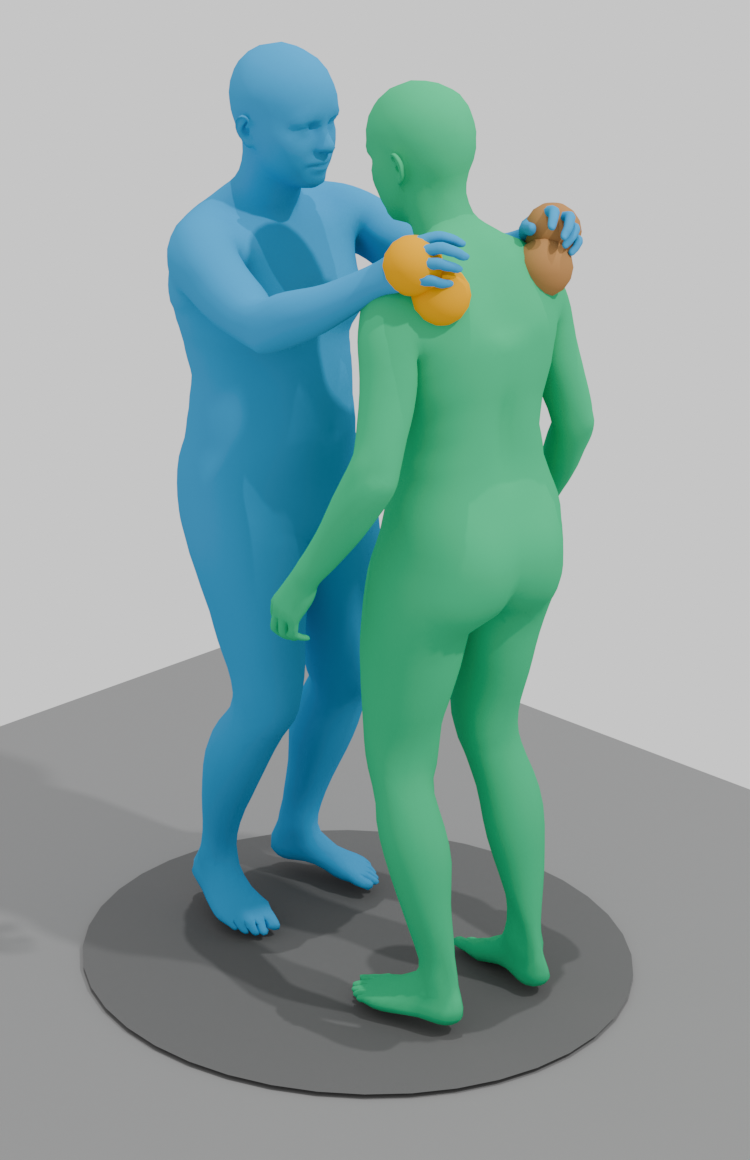}\subsubcaption{Planner}\label{supp:subfig:hug2_up_planner}\end{minipage}\hfill
    \begin{minipage}[t]{0.24\linewidth}\centering\includegraphics[width=\linewidth]{figs/quals/hug2_up_bc.png}\subsubcaption{BC}\label{supp:subfig:hug2_up_bc}\end{minipage}\hfill
    \begin{minipage}[t]{0.24\linewidth}\centering\includegraphics[width=\linewidth]{figs/quals/hug2_up_ppo.png}\subsubcaption{PPO}\label{supp:subfig:hug2_up_ppo}\end{minipage}\hfill
    \begin{minipage}[t]{0.24\linewidth}\centering\includegraphics[width=\linewidth]{figs/quals/hug2_up_bcppo.png}\subsubcaption{BC+PPO}\label{supp:subfig:hug2_up_bcppo}\end{minipage}
    \vspace{1mm}
    \caption{\hugTwoUp{} environment}\label{supp:fig:env_hug2_up}
  \end{subfigure}
  \hfill
  \begin{subfigure}[b]{0.48\linewidth}
    \centering
    \begin{minipage}[t]{0.24\linewidth}\centering\includegraphics[width=\linewidth]{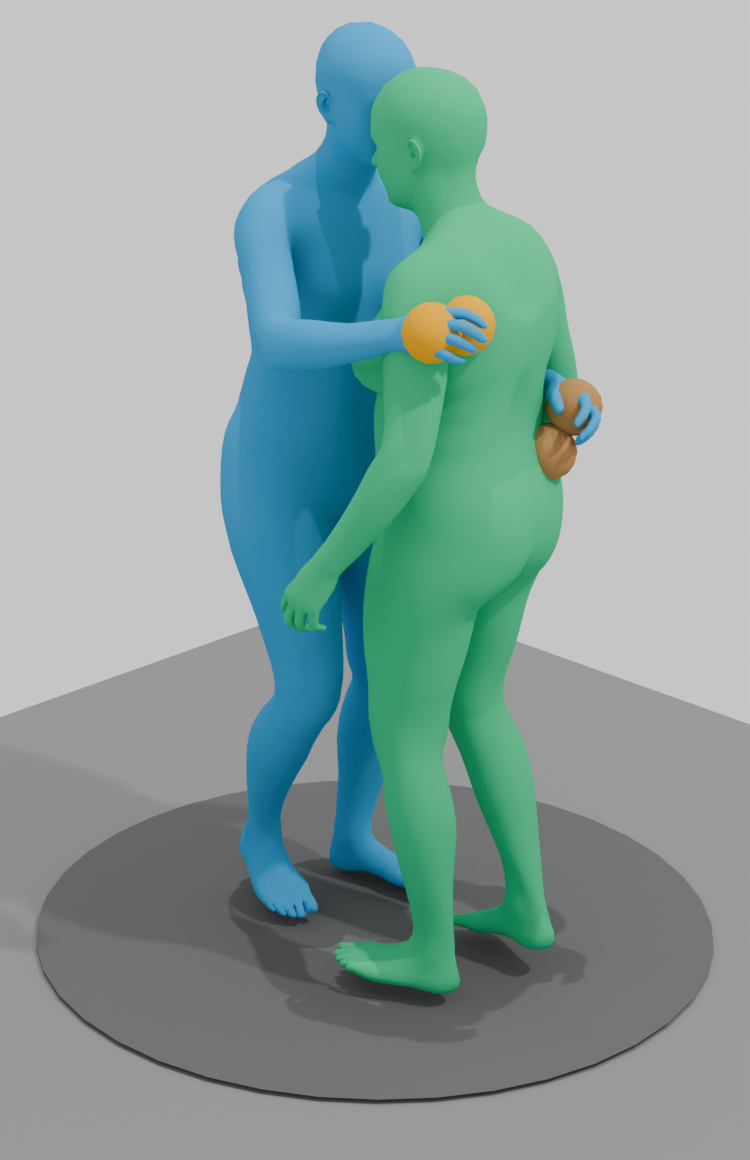}\subsubcaption{Planner}\label{supp:subfig:hug2_lowmid_planner}\end{minipage}\hfill
    \begin{minipage}[t]{0.24\linewidth}\centering\includegraphics[width=\linewidth]{figs/quals/hug2_lowmid_bc.png}\subsubcaption{BC}\label{supp:subfig:hug2_lowmid_bc}\end{minipage}\hfill
    \begin{minipage}[t]{0.24\linewidth}\centering\includegraphics[width=\linewidth]{figs/quals/hug2_lowmid_ppo.png}\subsubcaption{PPO}\label{supp:subfig:hug2_lowmid_ppo}\end{minipage}\hfill
    \begin{minipage}[t]{0.24\linewidth}\centering\includegraphics[width=\linewidth]{figs/quals/hug2_lowmid_bcppo.png}\subsubcaption{BC+PPO}\label{supp:subfig:hug2_lowmid_bcppo}\end{minipage}
    \vspace{1mm}
    \caption{\hugTwoCross{} environment}\label{supp:fig:env_hug2_cross}
  \end{subfigure}

  \vspace{6mm}

  \begin{subfigure}[b]{0.48\linewidth}
    \centering
    \begin{minipage}[t]{0.24\linewidth}\centering\includegraphics[width=\linewidth]{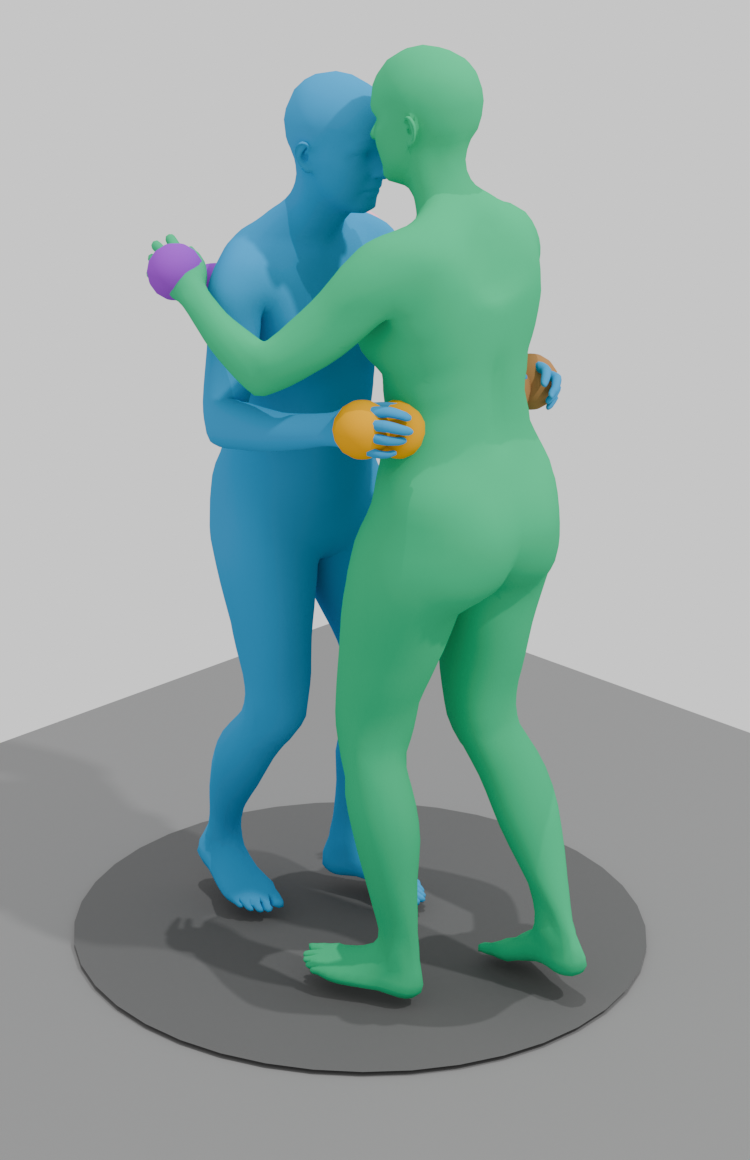}\subsubcaption{Planner}\label{supp:subfig:hug4_low_mid_planner}\end{minipage}\hfill
    \begin{minipage}[t]{0.24\linewidth}\centering\includegraphics[width=\linewidth]{figs/quals/hug4_low_mid_bc.png}\subsubcaption{BC}\label{supp:subfig:hug4_low_mid_bc}\end{minipage}\hfill
    \begin{minipage}[t]{0.24\linewidth}\centering\includegraphics[width=\linewidth]{figs/quals/hug4_low_mid_ppo.png}\subsubcaption{PPO}\label{supp:subfig:hug4_low_mid_ppo}\end{minipage}\hfill
    \begin{minipage}[t]{0.24\linewidth}\centering\includegraphics[width=\linewidth]{figs/quals/hug4_low_mid_bcppo.png}\subsubcaption{BC+PPO}\label{supp:subfig:hug4_low_mid_bcppo}\end{minipage}
    \vspace{1mm}
    \caption{\hugFourLM{} environment}\label{supp:fig:env_hug4_low_mid}
  \end{subfigure}
  \hfill
  \begin{subfigure}[b]{0.48\linewidth}
    \centering
    \begin{minipage}[t]{0.24\linewidth}\centering\includegraphics[width=\linewidth]{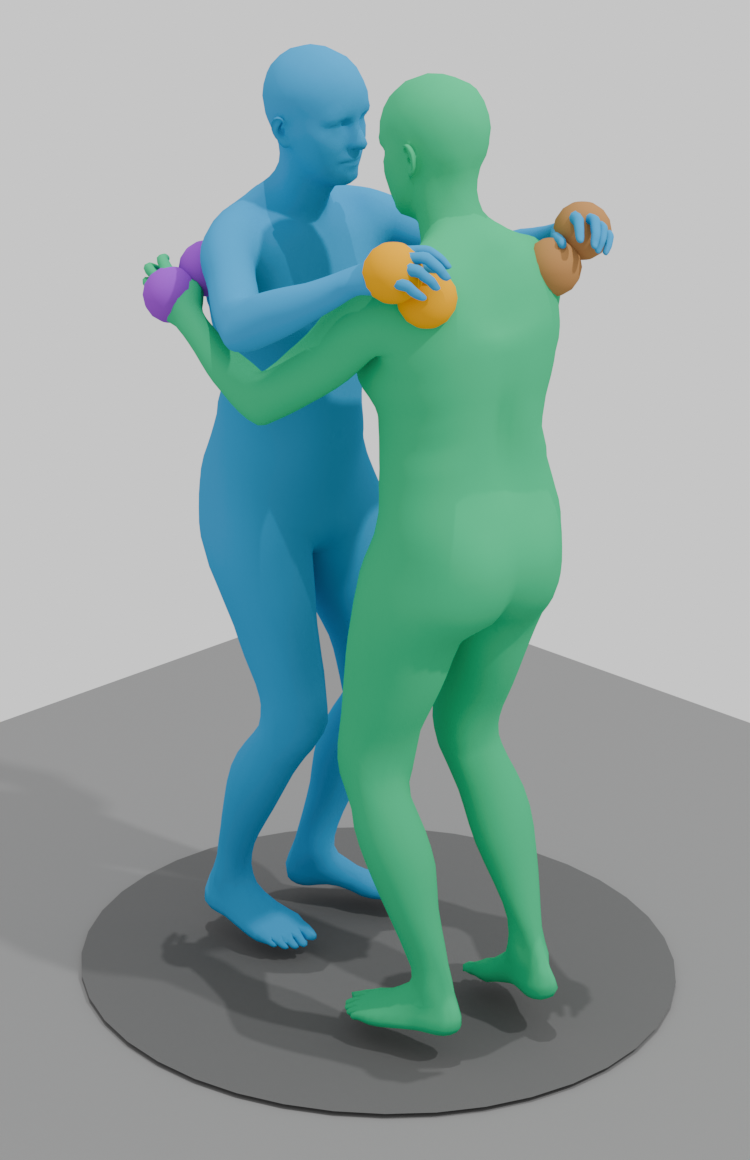}\subsubcaption{Planner}\label{supp:subfig:hug4_up_mid_planner}\end{minipage}\hfill
    \begin{minipage}[t]{0.24\linewidth}\centering\includegraphics[width=\linewidth]{figs/quals/hug4_up_mid_bc.png}\subsubcaption{BC}\label{supp:subfig:hug4_up_mid_bc}\end{minipage}\hfill
    \begin{minipage}[t]{0.24\linewidth}\centering\includegraphics[width=\linewidth]{figs/quals/hug4_up_mid_ppo.png}\subsubcaption{PPO}\label{supp:subfig:hug4_up_mid_ppo}\end{minipage}\hfill
    \begin{minipage}[t]{0.24\linewidth}\centering\includegraphics[width=\linewidth]{figs/quals/hug4_up_mid_bcppo.png}\subsubcaption{BC+PPO}\label{supp:subfig:hug4_up_mid_bcppo}\end{minipage}
    \vspace{1mm}
    \caption{\hugFourUM{} environment}\label{supp:fig:env_hug4_up_mid}
  \end{subfigure}

  \vspace{6mm}

  \begin{subfigure}[b]{0.48\linewidth}
    \centering
    \begin{minipage}[t]{0.24\linewidth}\centering\includegraphics[width=\linewidth]{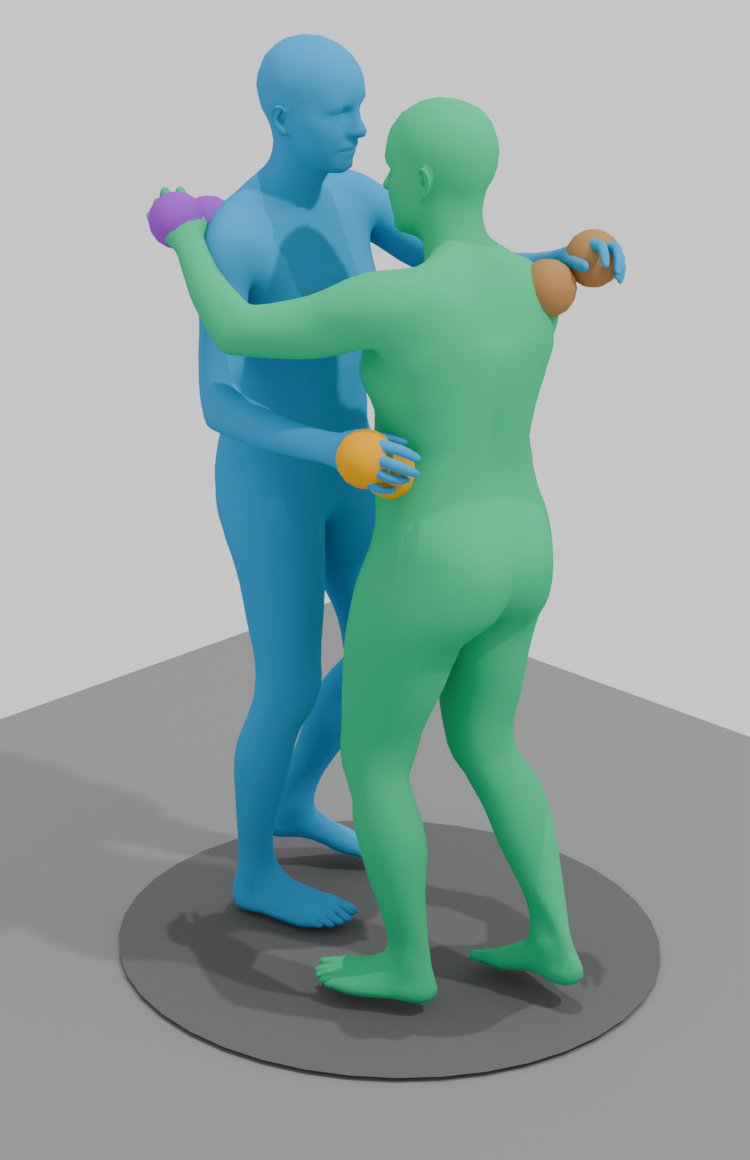}\subsubcaption{Planner}\label{supp:subfig:hug4_cross_planner}\end{minipage}\hfill
    \begin{minipage}[t]{0.24\linewidth}\centering\includegraphics[width=\linewidth]{figs/quals/hug4_uplow_lowup_bc.png}\subsubcaption{BC}\label{supp:subfig:hug4_cross_bc}\end{minipage}\hfill
    \begin{minipage}[t]{0.24\linewidth}\centering\includegraphics[width=\linewidth]{figs/quals/hug4_uplow_lowup_ppo.png}\subsubcaption{PPO}\label{supp:subfig:hug4_cross_ppo}\end{minipage}\hfill
    \begin{minipage}[t]{0.24\linewidth}\centering\includegraphics[width=\linewidth]{figs/quals/hug4_uplow_lowup_bcppo.png}\subsubcaption{BC+PPO}\label{supp:subfig:hug4_cross_bcppo}\end{minipage}
    \vspace{1mm}
    \caption{\hugFourCross{} environment}\label{supp:fig:env_hug4_cross}
  \end{subfigure}

  \vspace{3mm}

  \caption{\textbf{Comprehensive qualitative comparison of baselines.} We compare the final poses for the four baselines (Planner, BC, PPO, and BC+PPO) across all nine environments.}
  \label{fig:quals_all}
\end{figure*}


\end{document}